\documentclass[10pt,twocolumn,letterpaper]{article}
\usepackage[pagenumbers]{cvpr}
\usepackage{longtable,booktabs,needspace,multicol,placeins}
\usepackage{microtype}

\usepackage{multirow}
\usepackage{colortbl}
\definecolor{safespikeblue}{RGB}{225,240,252}
\usepackage{adjustbox}
\definecolor{safespikegreen}{RGB}{100,180,115}
\usepackage{tabularx}
\newcolumntype{Y}{>{\centering\arraybackslash}X}
\usepackage{float}
\usepackage{placeins}

\usepackage{arydshln}

\newcommand{\tableouterrule}{\noalign{\hrule height 0.8pt}}

\newcommand{\revisionparagraph}[1]{%
  \par\smallskip\noindent
  {\setlength{\fboxrule}{0pt}%
   \fbox{\parbox{\dimexpr\linewidth-2\fboxsep\relax}{#1}}}%
  \par\smallskip}
\makeatletter
\newcommand{\supphighlightrow}{%
  \noalign{%
    {\color{safespikeblue}\hrule height \dimexpr\ht\@arstrutbox+\dp\@arstrutbox\relax}%
    \kern-\dimexpr\ht\@arstrutbox+\dp\@arstrutbox\relax
    \nobreak
  }%
}
\makeatother
\newcommand\blfootnote[1]{%
  \begingroup
  \renewcommand\thefootnote{}\footnotetext{#1}%
  \endgroup
}
\definecolor{linkblue}{rgb}{0.21,0.49,0.74}
\usepackage[pagebackref,breaklinks,colorlinks,allcolors=linkblue]{hyperref}

\title{SafeSpike: Watermarking for Unified Spike--Image Provenance}
\author{%
Rui Ma \quad Fangyuan Zhao \quad Peidong Jia \quad Jinchang Xu\\
Shaokang Wang \quad Feihu Jin \quad Yi Hou\\[0.35em]
{\normalsize State Key Laboratory of Multimedia Information Processing, School of Computer Science, Peking University}
}
\hypersetup{%
  pdftitle={SafeSpike: Watermarking for Unified Spike--Image Provenance},
  pdfauthor={Rui Ma, Fangyuan Zhao, Peidong Jia, Jinchang Xu, Shaokang Wang, Feihu Jin, Yi Hou}
}

\begin{document}
\maketitle
\blfootnote{Email: \texttt{ruima@pku.edu.cn}}
\begin{abstract}
Spike cameras capture binary sequences at high temporal resolution for dynamic scene perception. Sharing, distribution, and reuse may dissociate spikes and reconstructed images from their sources, requiring a common, recoverable source identifier. Existing image and video watermarking methods cannot directly handle binary spikes and reconstruction or extract watermarks from both domains. We first introduce adaptation modules for binary spike embedding and dual-domain extraction to establish comparison baselines. We then propose \textbf{SafeSpike}, a unified watermarking framework combining context-adaptive spike embedding, shared watermark extraction, and joint reconstruction-domain supervision. It embeds a common identifier at the spike source for recovery across representations and spike reconstruction methods under constrained reconstruction distortion. With image-domain watermark accuracy calibrated to approximately $95\%$, SafeSpike improves reconstruction PSNR by at least 4.74\,dB over the strongest adapted baseline. Cross-reconstruction, noise-adaptation, and ablation experiments further demonstrate its effectiveness and performance advantages. Code will be publicly available.
\end{abstract}

\section{Introduction}
\label{sec:introduction}
\begin{figure}[t]
\centering
\includegraphics[width=\linewidth]{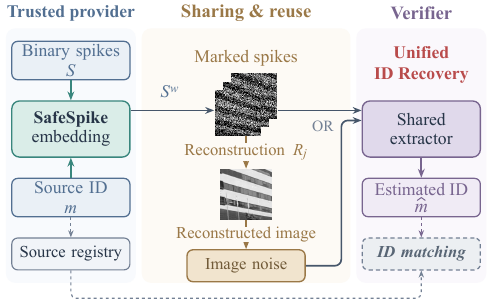}
\caption{\textbf{Threat model for SafeSpike.}}
\label{fig:threat_model}
\end{figure}

Spike cameras record visual information as binary streams with fine temporal resolution~\cite{zhu2019retina,zhu2020retinal}. These streams support direct processing and image reconstruction~\cite{zheng2021stp,zhao2021spk2imgnet,zhao2024bsf}, allowing the same acquisition to circulate as either spike data or conventional images. This creates a provenance requirement across representations: a recipient should be able to recover the source identifier from whichever representation is available. Digital watermarking offers a way to carry such identifiers within visual content~\cite{cox1997spread,zhu2018hidden}. For spike-based acquisition, the identifier should remain recoverable after reconstruction while preserving the usefulness of the reconstructed image. Figure~\ref{fig:threat_model} illustrates the watermark-based workflow for unified spike--image provenance.

Existing image and video watermarking methods operate on pixel representations~\cite{zhu2018hidden,jia2021mbrs,luo2023dvmark,soucek2025pixelseal} and cannot directly accommodate the binary constraints and temporal structure of spike-camera data. Adapting their input and output interfaces also leaves a further challenge: a watermark recoverable from spikes must survive the transformation into an image. Embedding only after reconstruction does not associate the upstream spike stream with the same identifier. Event-data watermarking, including ADVISE~\cite{khant2026advise}, addresses a related setting, but does not directly solve unified provenance for binary spike-camera streams and their reconstructions. The central challenge is therefore to preserve a common identifier across these representations and different reconstruction models under constrained reconstruction distortion.

To the best of our knowledge, this work is the first to study watermark-based unified provenance for binary spike-camera data and their reconstructed images. We introduce SafeSpike, which embeds an identifier at the spike source and recovers the same identifier from either a spike window or a reconstructed image through a shared extractor. Context-adaptive spike embedding combines temporal information with spatial content to produce binary marked streams. Joint supervision of message recovery, reconstruction fidelity, and local artifacts links embedding decisions to their consequences in the image domain. A shared extraction backbone with domain-specific normalization supports both representations, while an image noise layer enables evaluation and adaptation under subsequent image transformations. Together, these designs target source-identifier recovery throughout the spike-to-image processing path.

Experiments on REDS-SCIR~\cite{zhao2024bsf} demonstrate a favorable recovery--quality trade-off against task-adapted watermarking baselines. At image-domain bit accuracy calibrated to approximately $95\%$, SafeSpike achieves 42.44\,dB PSNR for TFP~\cite{zhu2019retina} and 44.47\,dB for BSF~\cite{zhao2024bsf}, exceeding the best baseline PSNR in each domain by 4.74\,dB and 7.48\,dB, respectively. Evaluation with additional reconstruction models demonstrates identifier recovery without retraining, with accuracy depending on the reconstruction method. Noise-specific adaptation experiments examine recovery under image perturbations, and ablations assess the loss functions, encoder components, and decoder inputs. These experiments quantify watermark recoverability and reconstruction quality as the basis for provenance tracing. \textbf{Our contributions are as follows:}
\begin{itemize}
\item \textbf{To our knowledge, we present the first study of unified spike--image watermark provenance.} The same identifier links binary spike-camera data to reconstructed images.
\item \textbf{We propose SafeSpike for recovery across representations and spike reconstruction models.} Context-adaptive binary embedding, shared extraction, and reconstruction-domain supervision enable watermark recovery under constrained reconstruction distortion.
\item \textbf{We provide a comprehensive evaluation.} Baseline comparisons, cross-reconstruction evaluation, image-noise tests, and ablation studies assess watermark recovery and reconstruction quality. SafeSpike achieves strong overall performance and the best reconstruction quality among compared methods.
\end{itemize}

\section{Related Work}
\label{sec:related_work}

\subsection{Spike Vision}
Spike cameras encode light intensity as high-temporal-resolution binary streams~\cite{zhu2019retina}. Reconstruction methods recover visual content through spike statistics or temporal dynamics: TFP~\cite{zhu2019retina} counts spikes within a moving window, while retina-like models~\cite{zhu2020retinal} and short-term plasticity~\cite{zheng2021stp} exploit neuronal mechanisms. Learning-based approaches combine intensity inference with motion alignment~\cite{zhao2021spk2imgnet}, fuse complementary spike and event measurements~\cite{zhu2021neuspike}, or learn temporal-ordered wavelet representations~\cite{zhang2023wgse}. BSF~\cite{zhao2024bsf} suppresses spike fluctuations using multi-order firing-time differences and feature alignment; spatio-temporal interactive learning~\cite{fan2024stir} and state-space modeling~\cite{yin2025mamba} further improve reconstruction efficiency.

Self-supervised methods reduce dependence on paired clean references through joint reconstruction and optical-flow estimation~\cite{chen2023joint}, or motion-guided color reconstruction with masked spike encoding~\cite{dong2025color}. These studies recover scene content, whereas SafeSpike preserves an embedded source identifier across spike and image representations. Different reconstruction operators transform spike edits differently, motivating recovery supervision in both domains.

\subsection{Watermarking}
Image watermarking balances capacity, robustness, and fidelity. Classical methods use spread-spectrum embedding~\cite{cox1997spread}, while HiDDeN~\cite{zhu2018hidden} and ReDMark~\cite{ahmadi2018redmark} jointly learn embedding and recovery. Robustness strategies include adversarial training with channel coding~\cite{luo2020distortion}, mixed JPEG channels~\cite{jia2021mbrs}, and designs for printing and photography~\cite{tancik2020stegastamp}. CIN~\cite{ma2022cin} combines invertible and non-invertible mechanisms; CIN+~\cite{ma2024cinplus} extends training to non-differentiable noise. Further work exploits self-supervised features~\cite{fernandez2022ssl} or frozen autoencoders~\cite{bui2023rosteals}, improves arbitrary-resolution fidelity~\cite{bui2023trustmark}, localizes watermarks~\cite{sander2025wam}, or combines adversarial imperceptibility training with perceptual attenuation~\cite{soucek2025pixelseal}. Generative methods embed identifiers through diffusion decoders~\cite{fernandez2023signature} or initial noise~\cite{wen2023treering}. MaskWM~\mbox{\cite{hu2025mask}} uses masking to support localized watermark embedding and extraction, together with watermark-region localization. Meta-FC~\mbox{\cite{li2026metafc}} combines meta-learning and feature consistency to improve watermark robustness across distortions.

Video methods additionally address temporal structure through attention-based embedding~\cite{zhang2019rivagan}, multiscale spatio-temporal encoding~\cite{luo2023dvmark}, and temporal watermark propagation~\cite{fernandez2024videoseal}. ADVISE~\cite{khant2026advise} watermarks event data while limiting reconstructed scene visibility for privacy. SafeSpike instead preserves reconstruction fidelity and recovers the identifier from either binary spike data or a single reconstructed image. Our comparisons adapt HiDDeN~\cite{zhu2018hidden}, ADVISE~\cite{khant2026advise}, MBRS~\cite{jia2021mbrs}, CIN~\cite{ma2022cin}, Pixel Seal~\cite{soucek2025pixelseal}, MaskWM~\cite{hu2025mask}, and Meta-FC~\cite{li2026metafc} to this task rather than exactly reproducing their original pipelines.

\section{Threat Model}
\label{sec:threat_model}
In Figure~\ref{fig:threat_model}, a trusted provider registers a watermark identifier with its source record and embeds it into spike data using SafeSpike. A verifier recovers the identifier from spike data or reconstructed images for registry matching. We study recovery through reconstruction and evaluated image transformations under constrained reconstruction distortion. Experiments measure bit recovery and reconstruction quality; registry matching remains an application assumption.

\begin{figure*}[htbp]
\centering
\includegraphics[width=\textwidth]{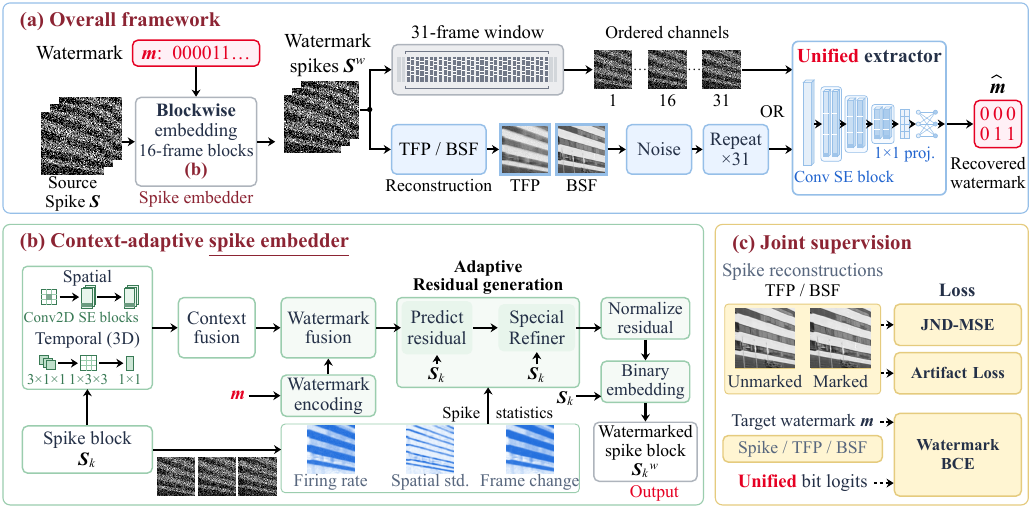}
\caption{\textbf{SafeSpike Framework.} \textbf{(a)} A watermark embedded in spikes can be recovered from either spikes or reconstructed images to identify their common source. \textbf{(b)} Context-adaptive embedding accommodates the binary constraints and spatial-temporal structure of spikes. \textbf{(c)} Joint supervision balances watermark recoverability with reconstruction fidelity and local artifact suppression.}
\label{fig:framework}
\end{figure*}

\section{Method}
\label{sec:method}

\subsection{Overview}
\label{sec:overview}
As shown in Fig.~\ref{fig:framework}, SafeSpike embeds watermarks through context-adaptive binary embedding and recovers them from spikes or reconstructed images using a shared extractor. Image-domain noise simulation supports robustness adaptation, while message recovery, JND-MSE, and Artifact Loss jointly supervise training.

\subsection{Context-Adaptive Spike Embedding}
\label{sec:spike_embedding}
The source stream $\mathbf S\in\{0,1\}^{T\times H\times W}$ carries a watermark $\mathbf m\in\{0,1\}^{K}$. The encoder partitions $T=NB$ frames into $N$ blocks of length $B=16$, embedding the same watermark in each block:
\begin{equation}
 \mathbf S_k^w=E_\theta(\mathbf S_k,\mathbf m;\alpha).
 \label{eq:source_embedding}
\end{equation}
Here $\alpha\geq0$ controls embedding strength. Concatenating the binary marked blocks in temporal order gives $\mathbf S^w=\operatorname{concat}_{t}\{\mathbf S_k^w\}_{k=1}^{N}$.

Spatial encoding produces $\mathbf F_c=C_\theta(\mathbf S_k)$, while Temporal Encoding extracts $\mathbf F_t=T_\theta(\mathbf S_k)$ through spatiotemporal convolutions. Residual fusion combines them into a context representation:
\begin{equation}
 \mathbf F=\mathbf F_c+\Psi_\theta([\mathbf F_c,\mathbf F_t]).
 \label{eq:context_encoding}
\end{equation}
Here $[\cdot]$ denotes channel concatenation, and $\Psi_\theta$ integrates temporal features into the spatial representation.

Message encoding produces a spatial feature $\mathbf F_m=M_\theta(\mathbf m)$ at the source resolution. Fusion with the context gives $\mathbf F_f=\Phi_\theta([\mathbf F,\mathbf F_m])$, from which the output head predicts a continuous residual:
\begin{equation}
 \mathbf R_0=H_\theta([\mathbf F_f,\mathbf S_k]).
 \label{eq:initial_residual}
\end{equation}

Special Refiner $Q_\theta$ adjusts this residual using local source statistics:
\begin{equation}
 \mathbf R=\mathbf R_0+
 Q_\theta([\mathbf R_0,\mathbf F,\mathbf S_k,\mathbf d_k]).
 \label{eq:special_refiner}
\end{equation}
The descriptor $\mathbf d_k$ contains smoothed firing rate, local spatial standard deviation, and mean absolute adjacent-frame change computed from the clean spike block.

A learned threshold $\tau\in(0,1)$ shifts the residual to $\mathbf U=\mathbf R-\operatorname{logit}(\tau)$, followed by blockwise normalization:
\begin{equation}
 \overline{\mathbf R}=
 \frac{\mathbf U}{\sqrt{\langle\mathbf U^2\rangle+\epsilon}}.
 \label{eq:normalized_residual}
\end{equation}
Here $\langle\cdot\rangle$ averages block entries and $\epsilon>0$ ensures numerical stability. The encoder then applies an elementwise hard decision:
\begin{equation}
 \mathbf S_k^w=\mathbf 1[2\mathbf S_k-1+g\alpha\overline{\mathbf R}\geq0].
 \label{eq:binary_embedding}
\end{equation}
Here $g>0$ is a fixed gain. A straight-through estimator enables backpropagation through the binary decision.

\subsection{Noise Simulation}
\label{sec:noise_simulation}
The reconstructor produces $\mathbf I_j^w=\mathcal R_j(\mathbf S^w)$ from a selected window and its required source context, where $\mathcal J=\{\mathrm t,\mathrm b\}$ indexes TFP~\cite{zhu2019retina} and BSF~\cite{zhao2024bsf}. Image-domain noise simulation gives
\begin{equation}
 \widetilde{\mathbf I}_j^w=\mathcal N_\eta(\mathbf I_j^w),\quad j\in\mathcal J.
 \label{eq:noise_channel}
\end{equation}
Here $\eta$ specifies the perturbation type and strength. The perturbed image enters watermark extraction; the base model uses the identity operator.

\subsection{Unified Watermark Extraction}
\label{sec:unified_extraction}
Input adaptation maps both representations to $\mathbf X_d\in\mathbb R^{L\times H\times W}$, with $L=31$. For spikes, $\mathbf X_p=\mathcal W_L(\mathbf S^w)$ selects a contiguous window at any valid offset, retaining all ordered frame channels without temporal pooling. For images, $\mathbf X_j=\mathcal P(\widetilde{\mathbf I}_j^w)$ repeats the grayscale reconstruction along the channel dimension. The shared extractor independently processes each input:
\begin{equation}
 \mathbf z_d=D_\phi(\mathbf X_d;d),\quad d\in\{p\}\cup\mathcal J.
 \label{eq:unified_extraction}
\end{equation}
The input type and reconstruction method determine domain $d$, which selects BatchNorm running means and variances. All extractor weights and BatchNorm affine parameters remain shared. A convolutional feature hierarchy, spatial projection, and shared linear readout produce $K$ watermark logits $\mathbf z_d\in\mathbb R^K$. Bit recovery uses $\widehat m_i=\mathbf 1[z_{d,i}\geq0]$.

\subsection{Loss Functions}
\label{sec:loss_functions}
The message loss supervises watermark recovery across the spike domain and two reconstruction domains:
\begin{equation}
 \mathcal L_{\mathrm{msg}}=\frac13\left[
 \ell_{\mathrm{BCE}}(\mathbf z_p,\mathbf m)
 +\sum_{j\in\mathcal J}\ell_{\mathrm{BCE}}(\mathbf z_j,\mathbf m)\right].
 \label{eq:message_loss}
\end{equation}
Here $\ell_{\mathrm{BCE}}$ is bit-averaged binary cross-entropy applied to logits.

Both quality losses compare clean reconstructions $\mathbf I_j=\mathcal R_j(\mathbf S)$ with marked reconstructions $\mathbf I_j^w$ before noise, using matched windows and reconstruction settings. With $\boldsymbol\Delta_j=\mathbf I_j^w-\mathbf I_j$, JND-MSE is
\begin{equation}
 \mathcal L_{\mathrm{JND\text{-}MSE}}=\frac12\sum_{j\in\mathcal J}
 \left\langle\boldsymbol\omega_j\odot\boldsymbol\Delta_j^2\right\rangle.
 \label{eq:visual_loss}
\end{equation}
The weights $\boldsymbol\omega_j$ encode perceptual sensitivity derived from clean images~\cite{sander2025wam}. Here $\odot$ denotes elementwise multiplication and $\langle\cdot\rangle$ averages image pixels.

Artifact Loss penalizes concentrated errors beyond a texture-dependent tolerance. For a marked image $\mathbf X$ and clean reference $\mathbf Y$, the local texture map $\mathbf t(\mathbf Y)$ defines $\mathbf a=\mathbf t(\mathbf Y)/(\mathbf t(\mathbf Y)+\kappa)$, where $\kappa>0$ sets the texture scale. The excess error is
\begin{equation}
 \mathbf e=\left[|\mathbf X-\mathbf Y|-\delta_j(1+\mathbf a)\right]_+.
 \label{eq:artifact_excess}
\end{equation}
Here $[\cdot]_+$ takes the positive part and $\delta_j$ sets the domain tolerance. Local averaging gives
\begin{equation}
 \mathbf v=\mathcal A\!\left((2-\mathbf a)\odot\mathbf e^2\right).
 \label{eq:artifact_local_energy}
\end{equation}
Here $\mathcal A$ averages over a spatial neighborhood and $2-\mathbf a$ emphasizes smoother regions. The image-level penalty aggregates local error energy:
\begin{equation}
 \ell_{\mathrm{art},j}(\mathbf X,\mathbf Y)
 =\sqrt{\langle\mathbf v^2\rangle+\epsilon_a}-\sqrt{\epsilon_a}.
 \label{eq:local_artifact_definition}
\end{equation}
The constant $\epsilon_a>0$ ensures numerical stability. Averaging across reconstruction domains yields
\begin{equation}
 \mathcal L_{\mathrm{art}}=\frac12\sum_{j\in\mathcal J}
 \ell_{\mathrm{art},j}(\mathbf I_j^w,\mathbf I_j).
 \label{eq:artifact_loss}
\end{equation}
Clean references and their texture and JND maps receive no gradients. The complete objective is
\begin{equation}
 \mathcal L=\lambda_m\mathcal L_{\mathrm{msg}}
 +\lambda_v\mathcal L_{\mathrm{JND\text{-}MSE}}
 +\lambda_a\mathcal L_{\mathrm{art}}.
 \label{eq:total_loss}
\end{equation}
The coefficients $\lambda_m$, $\lambda_v$, and $\lambda_a$ weight the three objectives.

\raggedbottom
\section{Experiments}

\subsection{Experimental Setup}
\label{sec:experimental_setup}

\begin{figure}[htbp]
\centering
\includegraphics[width=\linewidth]{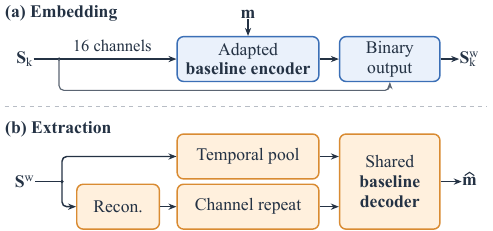}
\caption{\textbf{Baseline adaptation to spike data.} $\mathbf S_k$ and $\mathbf S_k^w$ denote the input and watermarked spike blocks, respectively; $\mathbf S^w$ denotes the watermarked spike stream. $\mathbf m$ and $\widehat{\mathbf m}$ denote the embedded and recovered watermarks.}
\label{fig:baseline_adaptation}
\end{figure}

\begin{figure*}[htbp]
\centering
\includegraphics[width=\textwidth]{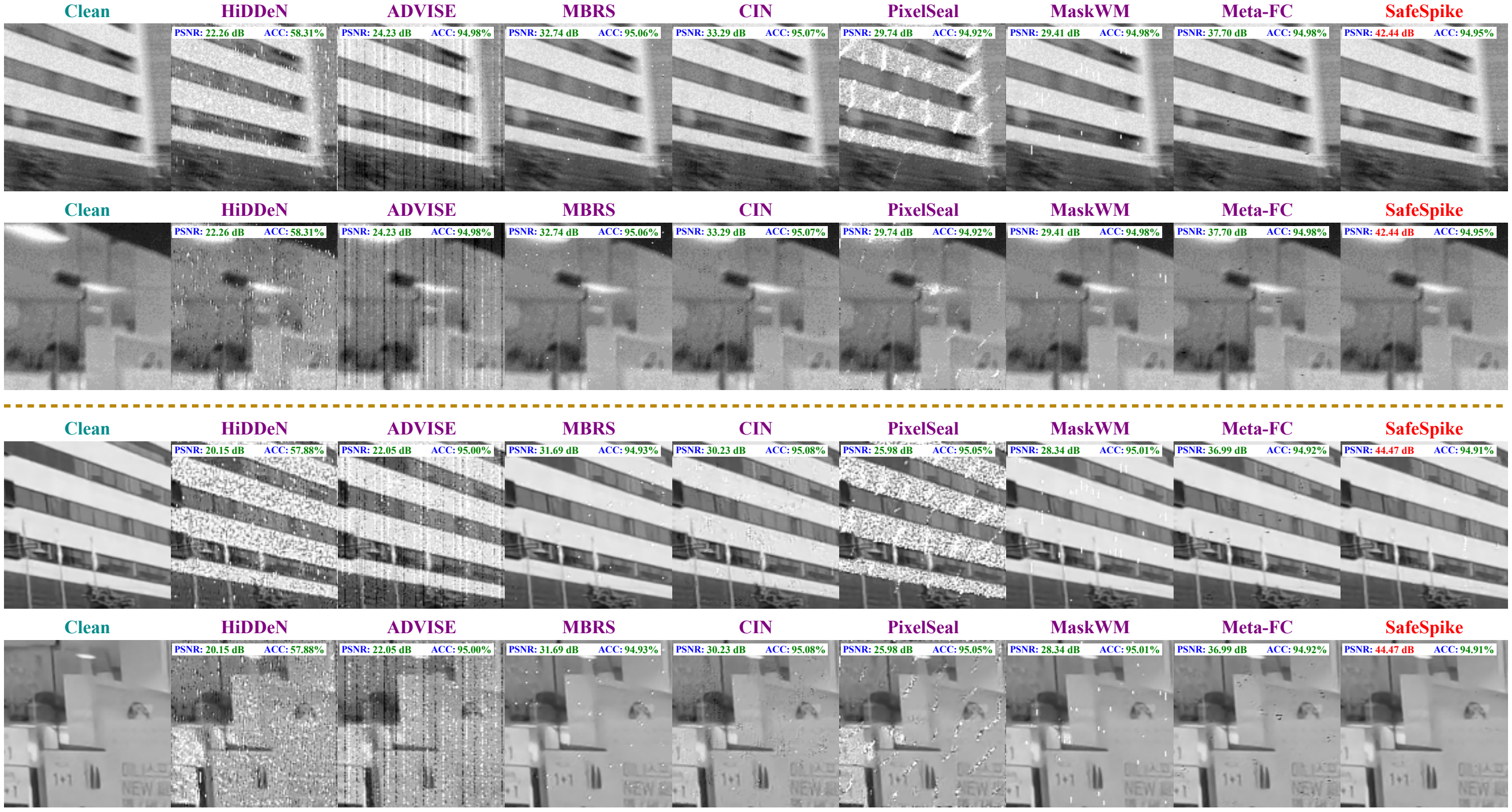}
\caption{\textbf{Reconstruction quality comparison.} The first and last two rows show TFP~\cite{zhu2019retina} and BSF~\cite{zhao2024bsf} results for two qualitative examples. Labels report evaluation-split means at strengths targeting $95\pm0.1\%$ image ACC.}
\label{fig:main_visual_comparison}
\end{figure*}

This section describes the dataset, baselines, evaluation, and implementation. The supplementary material provides additional experimental details.

\paragraph{Dataset.} We use REDS-SCIR~\cite{zhao2024bsf}: 216 scenes with 2592 source crops for training and 24 disjoint scenes with 288 crops for evaluation. The REDS-SCIR experiments use the original validation split for model selection, embedding-strength calibration, and quantitative reporting. We additionally evaluate transfer to PKU-Spike-Recon~\mbox{\cite{zhu2020retinal,zhu2019retina}}, using eight real-captured recordings comprising four normal-speed and four high-speed sequences.

\paragraph{Baselines.} We compare task-adapted HiDDeN~\cite{zhu2018hidden}, ADVISE~\cite{khant2026advise}, MBRS~\cite{jia2021mbrs}, CIN~\cite{ma2022cin}, Pixel Seal~\cite{soucek2025pixelseal}, MaskWM~\cite{hu2025mask}, and Meta-FC~\cite{li2026metafc}. Their encoders process 16-frame spike blocks and produce binary marked streams. Each method shares its decoder between temporally pooled spikes and channel-replicated reconstructed images, following the interface in Fig.~\ref{fig:baseline_adaptation}.

\paragraph{Evaluation.} We measure watermark bit accuracy (ACC) in both domains and reconstruction PSNR, SSIM~\cite{wang2004ssim}, and LPIPS~\cite{zhang2018lpips} against matched clean references. Main comparisons and ablations target $95\pm0.1\%$ image accuracy independently for each reconstruction domain before measuring quality; HiDDeN~\cite{zhu2018hidden} falls short. Spike accuracy uses the calibrated strength in the main table and training strength in Table~\ref{tab:ablation_combined}. Cross-reconstruction evaluation fixes the TFP~\cite{zhu2019retina}-calibrated strength without retraining. Noise evaluation fixes pre-adaptation strengths and measures quality before noise.

\paragraph{Implementation Details.} SafeSpike uses 30-bit messages, $128\times128$ inputs, and Adam with learning rate $10^{-4}$ and batch size 8. Training fixes $\alpha=1$ and freezes the learned reconstructor. Each noise family independently fine-tunes the pretrained encoder and extractor.

\subsection{Unified Spike--Image Provenance}
\label{sec:unified_provenance}
This section evaluates unified provenance through source-identifier recovery from spike data and reconstructed images. It examines reconstruction quality, the quality--recovery trade-off, generalization across reconstruction methods and to real spike data, and robustness to image noise.

\begin{table*}[htbp]
\centering
\caption{\textbf{Main quantitative comparison.} Each reconstruction domain uses its own strength targeting $95\pm0.1\%$ image bit accuracy. ACC is in percent and PSNR in dB; higher is better except LPIPS. ACC (Spike) uses the same strength as its image domain. Green marks the best values except ACC (Image).}
\label{tab:main_results}
\begingroup
\setlength{\tabcolsep}{2pt}
\normalsize
\begin{tabularx}{\textwidth}{@{}l|YYYYY|YYYYY@{}}
\tableouterrule
\multirow{2}{*}{\textbf{Method}} & \multicolumn{5}{c|}{\textbf{TFP~\cite{zhu2019retina}}} & \multicolumn{5}{c}{\textbf{BSF~\cite{zhao2024bsf}}} \\
 & \parbox[c]{\linewidth}{\centering\strut ACC$\uparrow$\\[-2pt](Spike)} & \parbox[c]{\linewidth}{\centering\color{gray}\strut ACC$\uparrow$\\[-2pt](Image)} & \parbox[c]{\linewidth}{\centering\strut PSNR$\uparrow$} & \parbox[c]{\linewidth}{\centering\strut SSIM$\uparrow$} & \parbox[c]{\linewidth}{\centering\strut LPIPS$\downarrow$} & \parbox[c]{\linewidth}{\centering\strut ACC$\uparrow$\\[-2pt](Spike)} & \parbox[c]{\linewidth}{\centering\color{gray}\strut ACC$\uparrow$\\[-2pt](Image)} & \parbox[c]{\linewidth}{\centering\strut PSNR$\uparrow$} & \parbox[c]{\linewidth}{\centering\strut SSIM$\uparrow$} & \parbox[c]{\linewidth}{\centering\strut LPIPS$\downarrow$} \\[0pt]
\hline
HiDDeN~\cite{zhu2018hidden} & 57.06 & \textcolor{gray}{58.31} & 22.26 & 0.600 & 0.361 & 57.06 & \textcolor{gray}{57.86} & 20.15 & 0.513 & 0.564 \\
ADVISE~\cite{khant2026advise} & 89.85 & \textcolor{gray}{94.99} & 24.23 & 0.579 & 0.429 & 91.70 & \textcolor{gray}{95.02} & 22.05 & 0.476 & 0.588 \\
MBRS~\cite{jia2021mbrs} & 94.07 & \textcolor{gray}{95.05} & 32.74 & 0.946 & 0.130 & 94.55 & \textcolor{gray}{94.93} & 31.69 & 0.929 & 0.184 \\
CIN~\cite{ma2022cin} & 87.13 & \textcolor{gray}{95.08} & 33.29 & 0.894 & 0.072 & 91.28 & \textcolor{gray}{95.07} & 30.23 & 0.809 & 0.258 \\
Pixel Seal~\cite{soucek2025pixelseal} & 89.59 & \textcolor{gray}{94.93} & 29.74 & 0.873 & 0.157 & 91.98 & \textcolor{gray}{95.05} & 25.98 & 0.814 & 0.315 \\
MaskWM~\cite{hu2025mask} & \textcolor{safespikegreen}{96.15} & \textcolor{gray}{94.98} & 29.41 & 0.938 & 0.279 & \textcolor{safespikegreen}{96.94} & \textcolor{gray}{95.01} & 28.34 & 0.920 & 0.241 \\
Meta-FC~\cite{li2026metafc} & 90.94 & \textcolor{gray}{94.98} & 37.70 & 0.966 & 0.060 & 93.18 & \textcolor{gray}{94.92} & 36.99 & 0.956 & 0.098 \\
\rowcolor{safespikeblue}
\textbf{SafeSpike} & 95.72 & \textcolor{gray}{94.96} & \textcolor{safespikegreen}{42.44} & \textcolor{safespikegreen}{0.982} & \textcolor{safespikegreen}{0.006} & 94.31 & \textcolor{gray}{94.95} & \textcolor{safespikegreen}{44.47} & \textcolor{safespikegreen}{0.986} & \textcolor{safespikegreen}{0.024} \\
\tableouterrule
\end{tabularx}
\endgroup
\end{table*}

\begin{table*}[htbp]
\centering
\caption{\textbf{Generalization to real spike data.} A frozen REDS-SCIR-trained model uses a source-calibrated strength on PKU-Spike-Recon~\cite{zhu2020retinal,zhu2019retina}.}
\label{tab:pku_generalization}
\begingroup
\normalsize
\setlength{\tabcolsep}{3pt}
\renewcommand{\arraystretch}{1.12}
\begin{tabular*}{\textwidth}{@{\extracolsep{\fill}}lc|ccc|ccc@{}}
\tableouterrule
 & & \multicolumn{3}{c|}{\textbf{TFP~\cite{zhu2019retina}}} & \multicolumn{3}{c}{\textbf{BSF~\cite{zhao2024bsf}}} \\
\multirow{-2}{*}{\textbf{Evaluation set}} & \multirow{-2}{*}{\shortstack{ACC$\uparrow$\\(Spike)}} & ACC $\uparrow$ & PSNR $\uparrow$ & SSIM $\uparrow$ & ACC $\uparrow$ & PSNR $\uparrow$ & SSIM $\uparrow$ \\
\hline
PKU Normal-speed & 97.00 & 97.08 & 41.80 & 0.9716 & 97.98 & 43.37 & 0.9671 \\
PKU High-speed & 97.63 & 97.60 & 40.09 & 0.9643 & 96.92 & 40.90 & 0.9601 \\
\tableouterrule
\end{tabular*}
\endgroup
\end{table*}

\begin{table}[htbp]
\centering
\caption{\textbf{Generalization across spike reconstruction methods.} SafeSpike trained with TFP~\cite{zhu2019retina} and BSF~\cite{zhao2024bsf} directly recovers watermarks from images produced by TFI~\cite{zhu2019retina}, Spk2ImgNet~\cite{zhao2021spk2imgnet}, and WGSE~\cite{zhang2023wgse} without retraining. All methods use the fixed embedding strength calibrated to $95\pm0.1\%$ recovery accuracy with TFP~\cite{zhu2019retina}.}
\label{tab:reconstruction_generalization}
\begingroup
\small
\setlength{\tabcolsep}{1.5pt}
\begin{tabularx}{\linewidth}{@{}llcYYY@{}}
\tableouterrule
 & \textbf{Method} & \textbf{Bit ACC} $\boldsymbol{\uparrow}$ & \textbf{PSNR} $\boldsymbol{\uparrow}$ & \textbf{SSIM} $\boldsymbol{\uparrow}$ & \textbf{LPIPS} $\boldsymbol{\downarrow}$ \\
\hline
\multirow{2}{*}{\textbf{Train}} & TFP~\cite{zhu2019retina} & 94.96 & 42.44 & 0.982 & 0.006 \\
 & BSF~\cite{zhao2024bsf} & 96.41 & 43.26 & 0.982 & 0.030 \\
\hdashline
\multirow{3}{*}{\textbf{Test}} & TFI~\cite{zhu2019retina} & 84.29 & 39.54 & 0.982 & 0.011 \\
 & Spk2Img~\cite{zhao2021spk2imgnet} & 83.89 & 45.35 & 0.991 & 0.013 \\
 & WGSE~\cite{zhang2023wgse} & 91.86 & 43.20 & 0.986 & 0.021 \\
\tableouterrule
\end{tabularx}
\endgroup
\end{table}

\paragraph{Spike--Image Watermark Recovery.} Table~\ref{tab:main_results} compares recovery from both representations at the operating points in Sec.~\ref{sec:experimental_setup}. SafeSpike reaches 94.96\% and 94.95\% image accuracy for TFP~\cite{zhu2019retina} and BSF~\cite{zhao2024bsf}, with corresponding spike accuracies of 95.72\% and 94.31\%. It achieves the best reconstruction quality in both domains; its PSNR exceeds the strongest baseline by 4.74\,dB and 7.48\,dB, respectively. MaskWM~\cite{hu2025mask} achieves higher spike accuracy at the corresponding TFP~\cite{zhu2019retina} and BSF~\cite{zhao2024bsf} operating points, reaching 96.15\% and 96.94\%, respectively. These results support recovering the embedded identifier from either representation while preserving reconstruction quality. HiDDeN~\cite{zhu2018hidden} adapts poorly to this task.

\begin{figure*}[htbp]
\centering
\includegraphics[width=\textwidth]{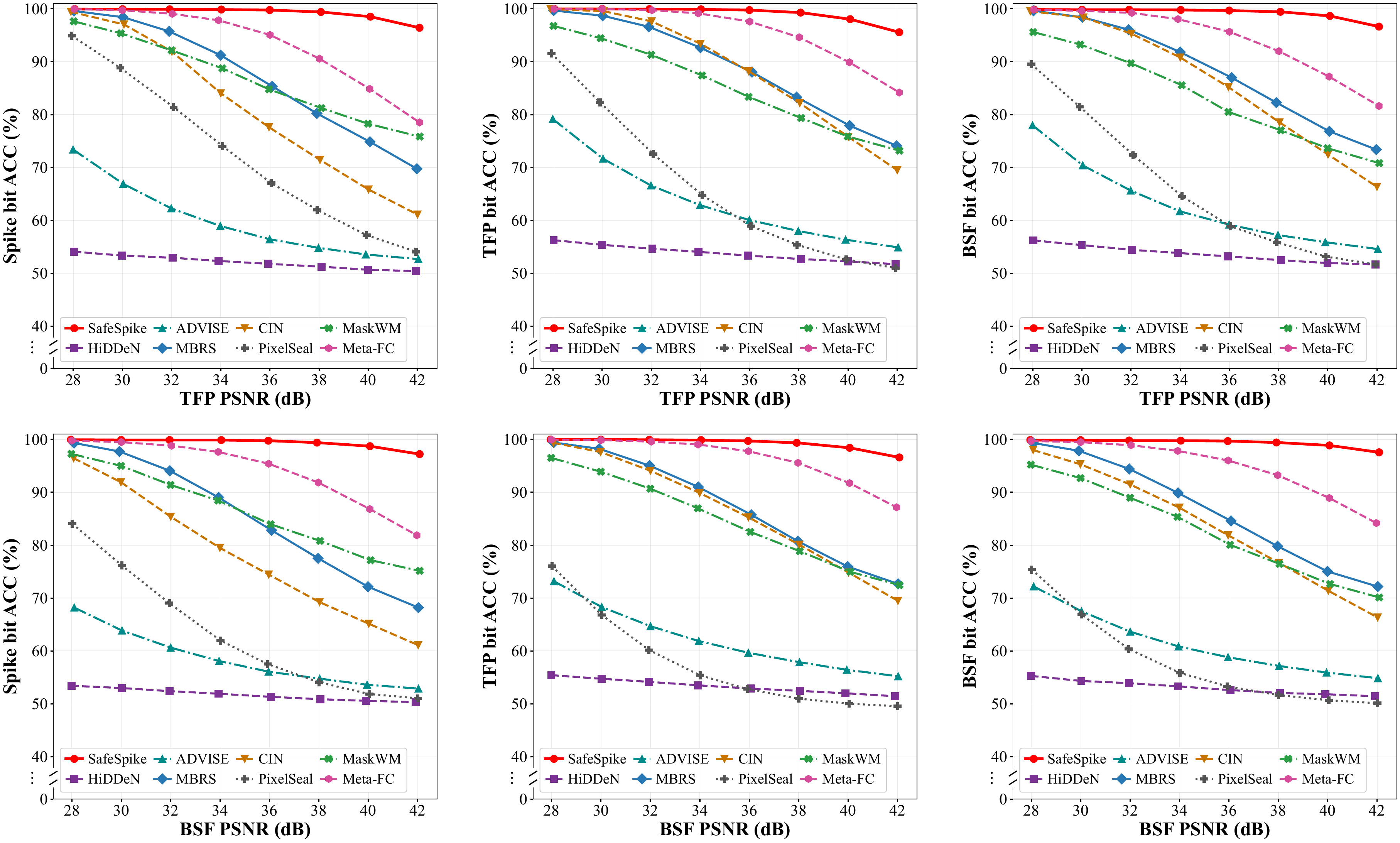}
\caption{\textbf{Trade-off between reconstruction quality and watermark recovery.} Curves report spike and image recovery at strengths calibrated separately for TFP~\cite{zhu2019retina} and BSF~\cite{zhao2024bsf} quality.}
\label{fig:psnr_tradeoff}
\end{figure*}

\paragraph{Reconstruction Quality.} Figure~\ref{fig:main_visual_comparison} compares the same two qualitative examples with aligned clean references, reconstruction windows, and display settings. The examples illustrate visual effects; the labels summarize reporting-set averages.

Figure~\ref{fig:main_visual_comparison} shows that SafeSpike preserves the building edges and indoor structures with fewer visible watermark-induced perturbations than several adapted baselines in these examples. At the calibrated operating points, SafeSpike achieves 42.44\,dB for TFP~\cite{zhu2019retina} and 44.47\,dB for BSF~\cite{zhao2024bsf} while remaining within the image-domain accuracy tolerance.

\paragraph{Quality--Recovery Trade-off.}
\label{sec:psnr_tradeoff}
Figure~\ref{fig:psnr_tradeoff} compares watermark recovery under different reconstruction-quality constraints. Each method calibrates its embedding strength separately to target PSNR values for TFP~\cite{zhu2019retina} and BSF~\cite{zhao2024bsf}, then measures bit accuracy in the spike domain and both image domains at the same strength. The horizontal axis shows measured PSNR, complementing the quality comparison at matched accuracy.

At 28--32\,dB, SafeSpike and Meta-FC~\cite{li2026metafc} achieve near-saturated recovery. Under stricter quality constraints, SafeSpike increasingly outperforms Meta-FC, the strongest baseline in the high-PSNR range. At the TFP~\cite{zhu2019retina}-calibrated 42\,dB point, their spike/TFP~\cite{zhu2019retina}/BSF~\cite{zhao2024bsf} bit accuracies are 96.41/95.56/96.63\% and 78.52/84.17/81.62\%, respectively. MaskWM~\cite{hu2025mask} exceeds MBRS~\cite{jia2021mbrs} in spike accuracy at 38--42\,dB but trails it in both image domains. These results support SafeSpike's favorable recovery--quality trade-off across representations.

\paragraph{Generalization across Reconstruction Methods.}
\label{sec:reconstruction_generalization}
Table~\ref{tab:reconstruction_generalization} evaluates how the reconstruction method affects watermark recovery with a fixed SafeSpike model and embedding strength.

Table~\ref{tab:reconstruction_generalization} shows that WGSE~\cite{zhang2023wgse} achieves the highest bit accuracy among the added reconstructors at 91.86\%, while TFI~\cite{zhu2019retina} and Spk2ImgNet~\cite{zhao2021spk2imgnet} achieve 84.29\% and 83.89\%, respectively. None of the added channels retains the original TFP~\cite{zhu2019retina} recovery level, indicating some dependence on the reconstruction method. Higher reconstruction consistency does not necessarily imply higher extraction accuracy.

\paragraph{Generalization to Real Spike Data.} Table~\ref{tab:pku_generalization} directly tests the complete SafeSpike model trained on REDS-SCIR on real PKU-Spike-Recon data~\cite{zhu2020retinal,zhu2019retina}. SafeSpike achieves 97.32\% spike accuracy, 97.34\% TFP~\cite{zhu2019retina} accuracy, and 97.45\% BSF~\cite{zhao2024bsf} accuracy, with respective reconstruction PSNR values of 40.94 and 42.14\,dB. High-speed recordings yield lower reconstruction PSNR in both image domains and lower BSF~\cite{zhao2024bsf} recovery than normal-speed recordings. These results support applying SafeSpike trained on simulated data to real spike data.

\paragraph{Robustness to Image Noise.}
\label{sec:robustness_results}

\begin{figure*}[htbp]
\centering
\includegraphics[width=\textwidth]{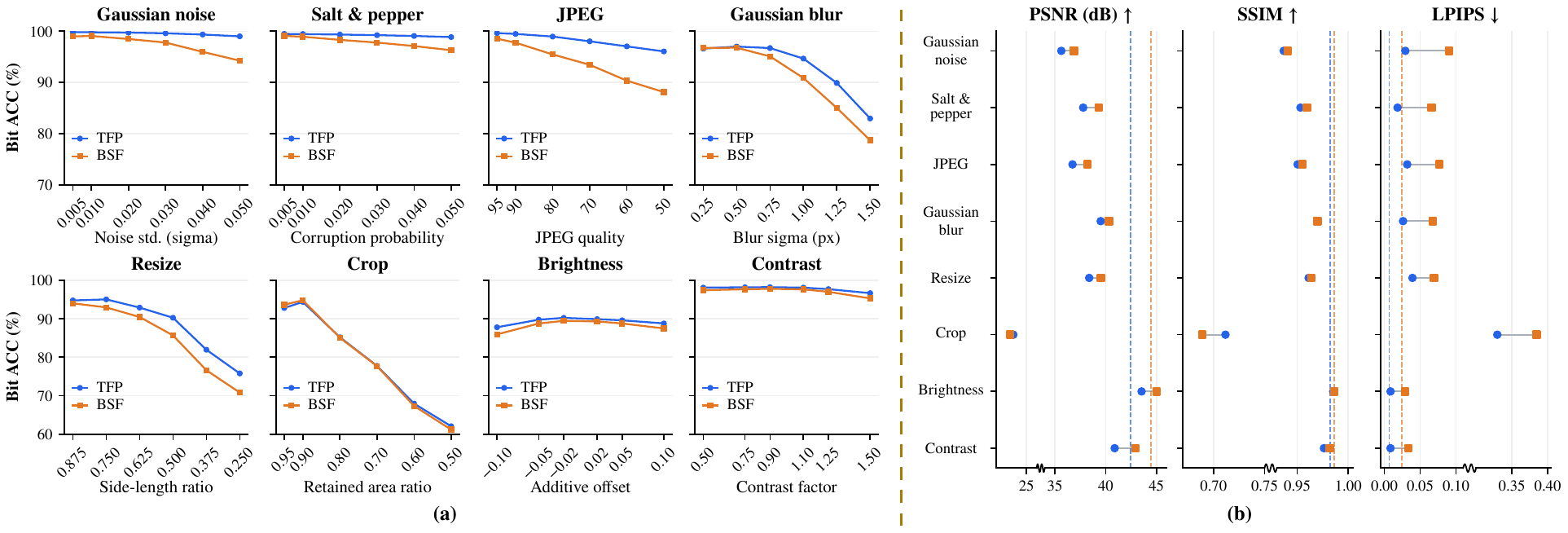}
\caption{\textbf{Watermark robustness under noisy spike reconstructions.} \textbf{Left:} watermark accuracy after image noise. \textbf{Right:} reconstruction quality of the fine-tuned noise-robust models before noise. Each noise type uses an independently adapted model.}
\label{fig:robustness_results}
\end{figure*}

\begin{table*}[!t]
\centering
\caption{\textbf{SafeSpike ablation studies.} Results in (a)--(c) use image-domain watermark accuracy calibrated to $95\pm0.1\%$. \textbf{(a)} \textbf{Loss Ablation}: JND-MSE denotes JND-weighted MSE. The full-model reference is reported in (c). Light green marks the best values except calibrated image ACC. \textbf{(b)} \textbf{Encoder Ablation}: w/o removes a component. \textbf{(c)} \textbf{Decoder Ablation}: D denotes input channels. Dimension Reduction averages 31 frames into one channel; Encoder-Aligned pools them to 16 channels to match the encoder input; Redundant retains all 31 ordered frames.}
\label{tab:ablation_combined}
\newlength{\ablationVariantWidth}
\newlength{\ablationSpikeWidth}
\newlength{\ablationCandidateWidth}
\settowidth{\ablationVariantWidth}{\normalsize w/o Temporal Encoding}
\settowidth{\ablationCandidateWidth}{\normalsize Redundant (31D, \textbf{SafeSpike})}
\ifdim\ablationCandidateWidth>\ablationVariantWidth
  \setlength{\ablationVariantWidth}{\ablationCandidateWidth}
\fi
\settowidth{\ablationCandidateWidth}{\normalsize Dimension Reduction (1D)}
\ifdim\ablationCandidateWidth>\ablationVariantWidth
  \setlength{\ablationVariantWidth}{\ablationCandidateWidth}
\fi
\settowidth{\ablationCandidateWidth}{\normalsize Encoder-Aligned (16D)}
\ifdim\ablationCandidateWidth>\ablationVariantWidth
  \setlength{\ablationVariantWidth}{\ablationCandidateWidth}
\fi
\settowidth{\ablationSpikeWidth}{\normalsize\textbf{(Spike)}$\boldsymbol{\uparrow}$}
\begingroup
\setlength{\tabcolsep}{1pt}
\normalsize
\begin{tabularx}{\textwidth}{@{}>{\centering\arraybackslash}p{0.035\textwidth}p{\dimexpr\ablationVariantWidth+\ablationSpikeWidth+2\tabcolsep\relax}|YYYY|YYYY@{}}
\tableouterrule
 & \multirow{2}{*}{\textbf{Loss Ablation}} & \multicolumn{4}{c|}{\textbf{TFP~\cite{zhu2019retina}}} & \multicolumn{4}{c}{\textbf{BSF~\cite{zhao2024bsf}}} \\
 &  & \textcolor{gray}{ACC$\uparrow$} & PSNR$\uparrow$ & SSIM$\uparrow$ & LPIPS$\downarrow$ & \textcolor{gray}{ACC$\uparrow$} & PSNR$\uparrow$ & SSIM$\uparrow$ & LPIPS$\downarrow$ \\
\cline{2-10}
 & w/o JND-MSE, w/o Artifact Loss & \textcolor{gray}{94.92} & 37.07 & 0.944 & 0.053 & \textcolor{gray}{95.02} & 37.11 & 0.935 & 0.122 \\
\multirow{-2}{*}{\normalsize\textbf{(a)}} & w/o Artifact Loss & \textcolor{gray}{95.08} & 38.92 & 0.957 & 0.023 & \textcolor{gray}{94.94} & 39.67 & 0.954 & 0.075 \\
\tableouterrule
\end{tabularx}
\endgroup
\par\vspace{1.5pt}
\begingroup
\setlength{\tabcolsep}{1pt}
\normalsize
\begin{tabularx}{\textwidth}{@{}>{\centering\arraybackslash}p{0.035\textwidth}p{\ablationVariantWidth}>{\centering\arraybackslash}p{\ablationSpikeWidth}|YYYY|YYYY@{}}
\tableouterrule
 & \multirow{2}{*}{\textbf{Module Ablation}} & \multirow{2}{*}{\shortstack[c]{\textbf{ACC}\\[-2pt]\textbf{(Spike)}$\boldsymbol{\uparrow}$}} & \multicolumn{4}{c|}{\textbf{TFP~\cite{zhu2019retina}}} & \multicolumn{4}{c}{\textbf{BSF~\cite{zhao2024bsf}}} \\
 &  & & \textcolor{gray}{ACC$\uparrow$} & PSNR$\uparrow$ & SSIM$\uparrow$ & LPIPS$\downarrow$ & \textcolor{gray}{ACC$\uparrow$} & PSNR$\uparrow$ & SSIM$\uparrow$ & LPIPS$\downarrow$ \\
\cline{2-11}
 & w/o Temporal Encoding & 91.48 & \textcolor{gray}{95.03} & 36.16 & 0.942 & 0.054 & \textcolor{gray}{94.93} & 35.34 & 0.926 & 0.134 \\
\multirow{-2}{*}{\normalsize\textbf{(b)}} & w/o Special Refiner & 95.78 & \textcolor{gray}{95.08} & 39.31 & 0.954 & 0.020 & \textcolor{gray}{94.92} & 41.15 & 0.956 & 0.069 \\
\cline{2-11}
 & Dimension Reduction (1D) & 96.81 & \textcolor{gray}{95.02} & 39.89 & 0.968 & 0.023 & \textcolor{gray}{94.93} & 39.98 & 0.963 & 0.071 \\
 & Encoder-Aligned (16D) & 97.53 & \textcolor{gray}{95.00} & 38.62 & 0.960 & 0.020 & \textcolor{gray}{94.94} & 37.74 & 0.946 & 0.097 \\
\rowcolor{safespikeblue}
\cellcolor{white}\multirow{-3}{*}{\normalsize\textbf{(c)}} & Redundant (31D, \textbf{SafeSpike}) & \textcolor{safespikegreen}{98.84} & \textcolor{gray}{94.96} & \textcolor{safespikegreen}{42.44} & \textcolor{safespikegreen}{0.982} & \textcolor{safespikegreen}{0.006} & \textcolor{gray}{94.95} & \textcolor{safespikegreen}{44.47} & \textcolor{safespikegreen}{0.986} & \textcolor{safespikegreen}{0.024} \\
\tableouterrule
\end{tabularx}
\endgroup
\end{table*}

Figure~\ref{fig:robustness_results} shows that additive noise and compression preserve more recovery accuracy than severe spatial transformations within the tested ranges. At Gaussian noise standard deviation $0.05$, TFP~\cite{zhu2019retina} and BSF~\cite{zhao2024bsf} achieve 98.96\% and 94.21\% ACC, respectively; at 5\% salt-and-pepper corruption, they achieve 98.81\% and 96.25\%. Real JPEG compression at quality 50 retains 96.01\% and 88.08\%, respectively. Gaussian blur with standard deviation 1.5 pixels reduces accuracy to 82.93\% and 78.69\%, while resizing to one quarter of the original side length yields 75.78\% and 70.81\%. Cropping to half the image area and restoring the original resolution yields 62.05\% and 61.18\%. These results indicate that SafeSpike has some limitations under strong geometric degradation. The figure compares models adapted separately to each noise type.

The right side of Fig.~\ref{fig:robustness_results} evaluates quality before any noise, so each model has one quality value per reconstruction domain rather than a strength-dependent quality curve. The crop-adapted model achieves only 23.71\,dB and 23.36\,dB PSNR for TFP~\cite{zhu2019retina} and BSF~\cite{zhao2024bsf}, compared with 42.44\,dB and 44.47\,dB before adaptation. Its corresponding SSIM values are 0.7117 and 0.6892, and LPIPS values are 0.3297 and 0.3843.

\subsection{Ablation Studies}

\paragraph{Loss Function Ablation.}
\label{sec:loss_ablation}
Table~\ref{tab:ablation_combined}(a) compares loss variants against the full SafeSpike model in Table~\ref{tab:ablation_combined}(c). All configurations use three-domain BCE and the full architecture with 31-channel Redundant input. The variant w/o JND-MSE, w/o Artifact Loss substitutes ordinary MSE for JND-MSE and removes Artifact Loss; we report its calibrated Epoch10 results. The evaluated w/o Artifact Loss variant retains JND-MSE. Compared with this variant, SafeSpike improves PSNR from 38.92 to 42.44\,dB for TFP~\cite{zhu2019retina} and from 39.67 to 44.47\,dB for BSF~\cite{zhao2024bsf}, with higher SSIM and lower LPIPS at matched image-domain accuracy. These results support combining JND-weighted supervision with Artifact Loss to improve reconstruction fidelity at matched image-domain watermark accuracy.

\paragraph{Encoder Ablation.}
\label{sec:encoder_ablation}
Table~\ref{tab:ablation_combined}(b) removes Temporal Encoding or Special Refiner while retaining the decoder architecture, and uses SafeSpike in Table~\ref{tab:ablation_combined}(c) as the full-model reference. Removing Temporal Encoding reduces spike accuracy from 98.84\% to 91.48\%; removing Special Refiner reduces it to 95.78\%. Both variants also degrade reconstruction quality. Relative to w/o Special Refiner, which achieves the higher PSNR among the two variants, SafeSpike gains 3.13\,dB for TFP~\cite{zhu2019retina} and 3.32\,dB for BSF~\cite{zhao2024bsf}. SafeSpike also achieves higher SSIM and lower LPIPS than both variants. Temporal Encoding removal causes the larger degradation in spike recovery and reconstruction quality.

\paragraph{Decoder Ablation.}
\label{sec:decoder_input_ablation}
Table~\ref{tab:ablation_combined}(c) compares three input representations for the decoder, with all encoder components and losses enabled. Redundant preserves all 31 ordered spike frames as channels, Encoder-Aligned pools the same window to 16 channels to match the encoder input, and Dimension Reduction averages it into one channel. SafeSpike with Redundant achieves 98.84\% spike accuracy, compared with 97.53\% for Encoder-Aligned and 96.81\% for Dimension Reduction. Relative to these two variants, its TFP~\cite{zhu2019retina} PSNR increases by 3.82 and 2.55\,dB, respectively, and its BSF~\cite{zhao2024bsf} PSNR increases by 6.73 and 4.49\,dB. Thus, retaining all 31 ordered frames provides the best recovery--quality trade-off among the evaluated decoder inputs.

\section{Conclusion}
Sharing and distributing spike data and their reconstructed images requires source identifiers that persist across representations. We introduce SafeSpike, which embeds a watermark at the spike source and recovers the same identifier from spike data and reconstructed images, providing a foundation for unified spike--image provenance. Experiments demonstrate a favorable trade-off between watermark recovery and reconstruction quality and validate recovery across spike reconstruction methods and the effectiveness of noise adaptation. Future work will explore unified training across more reconstruction methods and complex noise conditions to improve provenance tracing in practical distribution scenarios.

{\small\bibliographystyle{ieeenat_fullname}\bibliography{main}}

\clearpage
\appendix
\renewcommand{\thefigure}{S\arabic{figure}}
\renewcommand{\thetable}{S\arabic{table}}
\renewcommand{\theHfigure}{S\arabic{figure}}
\renewcommand{\theHtable}{S\arabic{table}}
\setcounter{figure}{0}
\setcounter{table}{0}
\maketitlesupplementary
\section*{Overview}
This supplement documents SafeSpike's model settings and evaluation protocols and presents additional experiments and visualizations. We compare watermark recovery and fidelity across spikes and their reconstructions, evaluate recovery on real spike recordings, and test source attribution after image transformations.

\section{Recovery and Reconstruction Fidelity}
\label{sec:supp_key_settings}

\revisionparagraph{\textbf{Reading the comparisons.} The validation main table compares fidelity at separately calibrated TFP and BSF strengths. The paired frozen analysis shares crops, payloads and read centers across methods. The common-strength analysis embeds once and reads the same marked stream in all three domains.}

\paragraph{Domain-specific calibration.}
Main-paper Table~\ref{tab:main_results} compares reconstruction fidelity near 95\% image bit accuracy. It calibrates the TFP and BSF embedding strengths separately on REDS-SCIR validation data. SafeSpike attains 42.44 and 44.47\,dB at those two strengths.

\paragraph{One embedding across representations.}
With the TFP-calibrated reference strength, a single marked stream yields 42.44\,dB with TFP and 43.26\,dB with BSF on validation. To select a higher-recovery strength, we require at least 40\,dB mean PSNR for both reconstructors and maximize the lowest bit accuracy across direct spike readout, TFP images, and BSF images. Table~\ref{tab:supp_common_strength} reports both frozen strengths on held-out scenes.

\noindent\begin{minipage}{\linewidth}
\centering\small
\captionof{table}{\textbf{Compare recovery at matched TFP fidelity.}}
\label{tab:supp_summary_tradeoff}
\setlength{\tabcolsep}{3pt}
\begin{tabular*}{\linewidth}{@{\extracolsep{\fill}}lrrrrr@{}}
\toprule
\multirow{2}{*}{\textbf{Method}} & \multicolumn{2}{c}{\textbf{PSNR\,\ensuremath{\uparrow} (dB)}} & \multicolumn{3}{c}{\textbf{Bit ACC\,\ensuremath{\uparrow} (\%)}}\\
& TFP~\cite{zhu2019retina} & BSF~\cite{zhao2024bsf} & Spike window & TFP & BSF\\
\midrule
Meta-FC~\cite{li2026metafc} & 40.06 & 40.84 & 84.86 & 89.89 & 87.18\\
\supphighlightrow SafeSpike & 40.09 & 40.58 & 98.51 & 98.03 & 98.65\\
\bottomrule
\end{tabular*}
\end{minipage}

Table~\ref{tab:supp_summary_tradeoff} uses a 40\,dB TFP PSNR target on validation. Each method embeds once per crop at the validation-selected strength and follows the original sampling protocol.

This target yields SafeSpike's higher-recovery setting. Meta-FC leads the baselines for each input at this target in Table~\ref{tab:supp_tradeoff_core_en}.

\paragraph{Frozen comparison.}
In main-paper Table~\ref{tab:main_results}, Meta-FC has the highest PSNR among the baselines for both reconstructors.
On 30 held-out scenes, the validation-selected checkpoints and strengths improve PSNR over Meta-FC by 4.12\,dB for TFP and 6.88\,dB for BSF. The 95\% confidence intervals are $[3.73, 4.49]$\,dB for TFP and $[6.40, 7.34]$\,dB for BSF. The corresponding image bit accuracies are 95.40\% and 94.96\% for TFP, and 95.07\% and 95.33\% for BSF, comparing SafeSpike and Meta-FC. Table~\ref{tab:supp_frozen_reds} and Fig.~\ref{fig:supp_heldout_scene_quality} report the native protocols, including the difference in TFP window counts.

\paragraph{Paired crops and time centers.}
We re-evaluate the frozen checkpoints at their original validation-selected strengths. Each of the 360 held-out crops supplies the same random payload to all three methods. We use Meta-FC's original TFP center for each crop, the same 31-frame window for direct spike readout, and the original 61-frame BSF window at a shared center. Each method retains its embedding context. The PSNR gains over Meta-FC are 4.28\,dB for TFP and 7.06\,dB for BSF. The corresponding 95\% confidence intervals are $[3.92, 4.63]$ and $[6.59, 7.54]$\,dB. Image bit ACC differs by 0.01 percentage points for TFP and by $-0.65$ for BSF. The 95\% confidence intervals are $[-0.94, 0.88]$ and $[-1.70, 0.35]$ percentage points, respectively. Intervals use 10,000 paired bootstrap resamples of the 30 scenes.

\noindent\begin{minipage}{\linewidth}
\centering\small
\captionof{table}{\textbf{Compare reconstruction fidelity across methods with aligned read centers.} Each method uses the same crop, payload, and read window per domain. The Spike column uses the strength for the paired reconstruction domain. Bit ACC is shown in percent.}
\label{tab:supp_aligned_frozen}
\begin{tabular*}{\linewidth}{@{\extracolsep{\fill}}llrrr@{}}
\toprule
\textbf{Domain} & \textbf{Method} & \textbf{Spike\,\ensuremath{\uparrow}} & \textbf{Image\,\ensuremath{\uparrow}} & \textbf{PSNR\,\ensuremath{\uparrow} (dB)}\\
\midrule
\multicolumn{1}{@{\extracolsep{\fill}}c}{\multirow{3}{*}{TFP~\cite{zhu2019retina}}} & Meta-FC~\cite{li2026metafc} & 91.22 & 94.96 & 38.09\\
    & MaskWM~\cite{hu2025mask} & 95.95 & 95.82 & 28.98\\
\supphighlightrow & SafeSpike & 95.94 & 94.97 & 42.37\\
\midrule
\multicolumn{1}{@{\extracolsep{\fill}}c}{\multirow{3}{*}{BSF~\cite{zhao2024bsf}}} & Meta-FC~\cite{li2026metafc} & 93.67 & 95.33 & 37.40\\
    & MaskWM~\cite{hu2025mask} & 96.86 & 95.92 & 28.03\\
\supphighlightrow & SafeSpike & 94.02 & 94.69 & 44.46\\
\bottomrule
\end{tabular*}
\end{minipage}

\smallskip
Section~\ref{sec:supp_frozen_reds} reports the validation recalibration check. The held-out gains are 4.05\,dB for TFP and 6.40\,dB for BSF.

\section{Single-Observation Source Lookup}
\label{sec:supp_summary_lookup}
In the trusted registry example from main-paper Sec.~\ref{sec:threat_model}, the provider binds a 10-bit index to a source record and encodes it as a 30-bit codeword using the Bose--Chaudhuri--Hocquenghem code and embeds that codeword. Each of the 30 held-out scenes supplies one index and 12 crops. The verifier queries one spike window or one reconstructed image at a time.

\noindent\begin{minipage}{\linewidth}
\centering\small
\captionof{table}{\textbf{Test whether one embedding per crop supports correct source lookup across all three input types.} Correct counts are out of 360 marked queries per input at radius 5. The All column counts crops for which the three separate queries each return the correct source. PSNR is measured before image transformations.}
\label{tab:supp_summary_lookup}
\setlength{\tabcolsep}{2.5pt}
\begin{tabular*}{\linewidth}{@{\extracolsep{\fill}}lrrrrrr@{}}
\toprule
\multirow{2}{*}{\textbf{Strength}} & \multicolumn{4}{c}{\textbf{Correct\,\ensuremath{\uparrow} (/360)}} & \multicolumn{2}{c}{\textbf{PSNR\,\ensuremath{\uparrow} (dB)}}\\
& Spike & TFP~\cite{zhu2019retina} & BSF~\cite{zhao2024bsf} & All & TFP & BSF\\
\midrule
Reference & 350 & 343 & 351 & 334 & 42.00 & 42.77\\
Higher recovery & 360 & 360 & 359 & 359 & 39.66 & 40.15\\
\bottomrule
\end{tabular*}
\end{minipage}

For either strength, among 360 unmarked queries per input, one spike query and zero TFP or BSF queries return a source. Tables~\ref{tab:supp_registry_outcomes} and~\ref{tab:supp_registry_quality} give the detailed counts and quality measurements. The 40\,dB rule applies when selecting the higher-recovery strength on validation. The registry experiment then freezes that strength and uses BCH payloads and a single time center per crop.

\section{Data and Evaluation Protocols}
\label{sec:supplementary}

\subsection{Dataset and Baseline Adaptation}
\label{sec:supp_data_baselines}
REDS-SCIR~\cite{zhao2024bsf} provides 216 training scenes and 24 disjoint evaluation scenes. Each scene contributes twelve $128\times128$ source crops, giving 2592 training and 288 evaluation sources. Each source contains 390 spike frames, of which 384 participate in embedding. The main comparison, trade-off, ablation, and robustness experiments share the evaluation split. This is the original validation split, used for model selection, embedding-strength calibration, and quantitative reporting. Figure~\ref{fig:main_visual_comparison} of the main paper shows two separate REDS qualitative test examples; its labels report averages over the 288-source evaluation split.

The adapted HiDDeN~\cite{zhu2018hidden}, ADVISE~\cite{khant2026advise}, MBRS~\cite{jia2021mbrs}, CIN~\cite{ma2022cin}, Pixel Seal~\cite{soucek2025pixelseal}, MaskWM~\cite{hu2025mask}, and Meta-FC~\cite{li2026metafc} encoders process 16-frame spike blocks and produce binary marked streams. For direct extraction, temporal pooling maps a 31-frame window to 16 channels; for image extraction, channel replication maps a grayscale reconstruction to the same input width. Each baseline shares its decoder across these inputs.

\paragraph{Adapted components.} We encode the message as spatial stripes in the binary spike adaptation of ADVISE~\cite{khant2026advise}, which originally operates on asynchronous event data. The Pixel Seal~\cite{soucek2025pixelseal} adaptation uses its content encoder, a spike-domain binary decision head, and an MBRS-derived extractor~\cite{jia2021mbrs}. MaskWM~\cite{hu2025mask} retains its encoder, decoder, and mask predictor, with a full-image mask throughout embedding and extraction. We disable its RGB-specific JND attenuation and retain its message-score threshold of 0.5.

Meta-FC~\cite{li2026metafc} is a training strategy. We use the SepMark~\cite{wu2023sepmark} encoder and decoder to supply the backbone modules absent from the public Meta-FC training repository. We adapt their input and output channels for binary spikes and use 30-bit messages. The spike adaptation uses a one-step first-order update with message recovery and cosine consistency across meta-training views, followed by message recovery on a held-out view. The output message-score threshold is 0.5.

\subsection{Evaluation Protocols}
\label{sec:supp_evaluation}
Bit accuracy measures the fraction of correctly recovered message bits in the spike and image domains, quantifying the recoverability of the embedded source identifier. PSNR, SSIM~\cite{wang2004ssim}, and LPIPS~\cite{zhang2018lpips} measure reconstruction fidelity against clean reconstructions from the same source, window, and reconstruction method. Image-quality scores average per-image measurements before noise; PSNR uses an MSE floor of $10^{-12}$, SSIM an $11\times11$ Gaussian window, and LPIPS AlexNet with grayscale images repeated to RGB. ACC is reported in percent and PSNR in dB. Higher values are better except LPIPS.

TFP~\cite{zhu2019retina} uses 31-frame windows; BSF~\cite{zhao2024bsf} uses 61-frame windows with a 100-frame interval margin. For the main comparison and component ablations, each reconstruction domain independently calibrates embedding strength to $95\pm0.1\%$ image bit accuracy on the reporting split, then measures quality at that frozen strength. The main table measures spike accuracy at each corresponding domain strength; the encoder and decoder ablations instead use the training strength for spike accuracy. HiDDeN~\cite{zhu2018hidden} does not reach the image accuracy target within its evaluated strength range. For the quality--recovery curves, embedding strength targets TFP~\cite{zhu2019retina} or BSF~\cite{zhao2024bsf} PSNR from 28 to 42\,dB in 2\,dB steps. A fixed 16-source subset provides coarse calibration, followed by refinement on the full reporting split to within $\pm0.1$\,dB. Each selected strength evaluates all three extraction domains on the same marked stream. Calibration and reporting share the split described above.

The cross-reconstruction evaluation fixes the watermark strength calibrated to $95\pm0.1\%$ image bit accuracy with TFP~\cite{zhu2019retina} and freezes the SafeSpike encoder, extractor, and all BatchNorm statistics. All reconstructors receive the same watermarked spike stream produced with these frozen settings. TFP~\cite{zhu2019retina} retains its image-domain extraction branch and all valid 31-frame windows from the original calibration protocol. BSF~\cite{zhao2024bsf} uses 61 frames, whereas TFI~\cite{zhu2019retina}, Spk2ImgNet~\cite{zhao2021spk2imgnet}, and WGSE~\cite{zhang2023wgse} use 41 frames. These four methods reconstruct the same temporal center per source and use the existing BSF~\cite{zhao2024bsf} image-domain extraction branch. The reconstructions use the existing sensor normalization. For TFI we use Spike-Zoo. For Spk2ImgNet and WGSE we use the REDS\_BASE weights from Spike-Zoo~\cite{chen2025spikezoo}. Quality metrics compare watermarked and clean reconstructions produced by the same method.

Image noise includes additive noise, compression, blur, geometric transformations, and photometric changes. Each noise family has six evaluation strengths, including levels absent from adaptation. Evaluation uses the embedding strengths calibrated before adaptation. Noise acts on grayscale reconstructions before channel replication; the direct spike path receives no image noise. Cropping retains a specified area at a random location and restores $128\times128$ resolution by bilinear interpolation. JPEG evaluation uses real compression. Reconstruction quality is measured before noise, yielding one value per adapted model and reconstruction domain.

\section{Implementation and Architecture}
\subsection{Optimization and Losses}
\label{sec:supp_implementation}
We use 30-bit messages, $128\times128$ inputs, backbone width 32, Adam with learning rate $10^{-4}$, and batch size 8. We freeze the learned reconstruction network and propagate approximate gradients through interval preprocessing. Clean references and content-derived weights receive no gradients. The forward pass applies a hard binary decision. The backward pass uses the sigmoid derivative as a straight-through gradient surrogate.

\revisionparagraph{\textbf{BSF interval gradients.} The forward pass computes exact binary DSFT over the full stream and extracts a 61-frame window with the prescribed interval margins. The surrogate tracks the previous firing time and whether a firing has occurred, then sweeps backward to propagate the next interval, clipping the interval to $[1,255]$. Left and right recurrences on the read window form four soft interval fields. For each field, the input to frozen BSF is $h+(u-\operatorname{stopgrad}(u))$, where $h$ is the exact field and $u$ the corresponding surrogate. The gain for the binary embedding decision is initialized on a training subset and held fixed.}

\revisionparagraph{\textbf{Ablation operating points.} The main comparison reports spike accuracy at the calibrated strength of each image domain. The encoder and decoder ablations report spike accuracy at the training strength and report image recovery and fidelity at the calibrated strengths.}

We compare marked and clean reconstructions before noise simulation to measure embedding distortion. JND weighting emphasizes perceptually sensitive regions, while Artifact Loss constrains concentrated local errors. We compute JND maps from clean reconstructions using a grayscale adaptation of the Watermark Anything JND model~\cite{sander2025wam}. We form inverse-square weights from the maps, normalize them to unit mean, and bound them to $[0.25,4]$. We set artifact tolerances $\delta_{\mathrm t}=\delta_{\mathrm b}=0.03$, texture scale $\kappa=0.05$, and a $7\times7$ local averaging window. The texture map measures local standard deviation after spatial smoothing. The integration-domain artifact term averages 16 temporal phases of the same marked source. For complete-model training, the initial coefficients are $\lambda_m=0.1$, $\lambda_v=1$, and $\lambda_a=0.1$; training reduces the message coefficient tenfold and increases the visual and artifact coefficients tenfold. Robustness adaptation retains the resulting coefficients $0.01$, $10$, and $1$ for all noise types except cropping, which uses $1$, $2$, and $1$. The ablation sections disclose differences in optimization schedules.

Increasing clean-image texture raises the permitted deviation and reduces the weight on excess error. Spatial averaging measures local error concentration, and root-mean-square aggregation emphasizes locations with high local error energy.

Each noise family independently fine-tunes the same pretrained SafeSpike model on training sources, updating its encoder and extractor with fresh Adam state and the learning rate, batch size, and training strength above. Gaussian noise, salt-and-pepper noise, JPEG, Gaussian blur, resizing, and cropping each sample three training strengths; brightness and contrast sample six. JPEG training mixes identity, differentiable simulated compression, and real compression at the mini-batch level following MBRS~\cite{jia2021mbrs}. Encoder-Aligned in the extractor-input ablation uses an accuracy-gated message-loss schedule; optimization schedules differ across the compared variants.

\subsection{Architecture Details}
\label{sec:supp_architecture}
The spatial encoder uses two-dimensional squeeze-and-excitation residual blocks~\cite{jia2021mbrs}. Temporal Encoding applies spatiotemporal convolutions, folds temporal features into channels, and projects them to the spatial-feature width before context fusion. Message encoding maps the watermark to a compact spatial grid and upsamples it to the source resolution. The predicted residual $\mathbf R_0$ has the same dimensions as $\mathbf S_k$, and the source descriptor $\mathbf d_k\in\mathbb R^{3\times H\times W}$ provides three spatial maps to Special Refiner.

The extractor uses a convolutional stem and squeeze-and-excitation residual blocks for spatial downsampling and channel reweighting. A $1\times1$ projection produces a single-channel $16\times16$ map $\mathbf q_d=V_\phi(G_\phi(\mathbf X_d;d))$. The shared linear readout is
\begin{equation}
 \mathbf z_d=\mathbf W_o\operatorname{vec}(\mathbf q_d)+\mathbf b_o.
 \label{eq:extractor_readout}
\end{equation}
Here $\operatorname{vec}$ flattens the map, $\mathbf W_o\in\mathbb R^{K\times256}$, and $\mathbf b_o\in\mathbb R^K$.

Table~\ref{tab:supp_decoder_details} reports decoder cost.
The pool-16 variant used an accuracy-gated loss schedule after resuming training.

\section{Frozen Evaluation on Held-Out REDS Scenes}
\label{sec:supp_frozen_reds}
We re-evaluate the eight methods in Table~\ref{tab:main_results} of the main paper on 360 crops from 30 held-out REDS-SCIR scenes, with 12 crops per scene. These scenes are disjoint from those used for fitting and calibration. Earlier development and the main paper's qualitative examples used samples from this split. For each method and reconstruction domain, we reuse the checkpoint and embedding strength selected for the main comparison. Each method retains its original input and sampling protocol. SafeSpike, HiDDeN, ADVISE, MBRS, CIN, and Pixel Seal use all complete 31-frame TFP windows starting from a deterministic per-crop offset, with a stride of 31 frames, totaling 4,093 reconstructed images per method. MaskWM and Meta-FC use one TFP window per source from their 128-frame context, totaling 360 images per method. All methods read one spike window per source and use one 61-frame window per source for BSF, with spike intervals recomputed from the full stream. The spike flip rate is the fraction of changed spike values, measured within the embedding context for MaskWM and Meta-FC in the TFP protocol and on the full embedded stream otherwise. Validation checks for SafeSpike, MBRS, and Meta-FC reproduced image ACC within 0.06 percentage points and PSNR within 0.01\,dB.

\begin{table*}[!t]
\centering
\caption{\textbf{Check the main comparison on held-out REDS scenes.} ACC and spike flip rate are percentages, and PSNR is in dB. Spike ACC uses the embedding strength of the corresponding reconstruction domain. Each method retains the operating points selected on validation for that method. The checkpoint and embedding strength for each method and reconstruction domain are frozen before evaluation on 360 crops from 30 held-out scenes. ACC is the percentage of correctly recovered bits. Spike flips are the percentage of changed binary spike values.}
\label{tab:supp_frozen_reds}
\begingroup
\small
\setlength{\tabcolsep}{2pt}
\begin{tabularx}{\linewidth}{@{}l|YYYYYY|YYYYYY@{}}
\tableouterrule
\multicolumn{1}{@{}c}{\multirow{2}{*}[-1.15ex]{\textbf{Method}}} & \multicolumn{6}{c|}{\textbf{TFP}~\cite{zhu2019retina}} & \multicolumn{6}{c}{\textbf{BSF}~\cite{zhao2024bsf}} \\
 & \shortstack{Spike\\ACC\,\ensuremath{\uparrow}} & \shortstack{Image\\ACC\,\ensuremath{\uparrow}} & PSNR\,\ensuremath{\uparrow} & SSIM\,\ensuremath{\uparrow} & LPIPS\,\ensuremath{\downarrow} & \shortstack{Spike\\flips\,\ensuremath{\downarrow}} & \shortstack{Spike\\ACC\,\ensuremath{\uparrow}} & \shortstack{Image\\ACC\,\ensuremath{\uparrow}} & PSNR\,\ensuremath{\uparrow} & SSIM\,\ensuremath{\uparrow} & LPIPS\,\ensuremath{\downarrow} & \shortstack{Spike\\flips\,\ensuremath{\downarrow}} \\
\hline
HiDDeN~\cite{zhu2018hidden} & 57.63 & 58.38 & 22.51 & 0.5927 & 0.3706 & 3.003 & 57.63 & 58.07 & 20.33 & 0.5032 & 0.5769 & 3.003 \\
ADVISE~\cite{khant2026advise} & 89.94 & 95.76 & 24.13 & 0.5639 & 0.4528 & 1.573 & 91.83 & 95.96 & 22.05 & 0.4528 & 0.6099 & 1.703 \\
MBRS~\cite{jia2021mbrs} & 93.81 & 95.17 & 32.53 & 0.9437 & 0.1596 & 0.094 & 94.47 & 95.19 & 31.56 & 0.9248 & 0.2130 & 0.101 \\
CIN~\cite{ma2022cin} & 88.97 & 95.68 & 33.22 & 0.8911 & 0.0795 & 0.278 & 92.38 & 95.72 & 30.15 & 0.7993 & 0.2703 & 0.350 \\
Pixel Seal~\cite{soucek2025pixelseal} & 88.54 & 95.03 & 31.18 & 0.8979 & 0.1357 & 3.401 & 91.40 & 95.85 & 27.43 & 0.8400 & 0.2917 & 3.731 \\
MaskWM~\cite{hu2025mask} & 96.05 & 95.81 & 28.98 & 0.9343 & 0.3179 & 0.225 & 96.94 & 95.93 & 28.03 & 0.9143 & 0.2775 & 0.263 \\
Meta-FC~\cite{li2026metafc} & 90.81 & 94.96 & 38.09 & 0.9679 & 0.0550 & 0.068 & 93.31 & 95.33 & 37.40 & 0.9572 & 0.0947 & 0.084 \\
\supphighlightrow
\multicolumn{1}{@{}c}{\textbf{SafeSpike}} & \textbf{96.08} & \textbf{95.40} & \textbf{42.21} & \textbf{0.9807} & \textbf{0.0081} & \textbf{0.040} & \textbf{94.15} & \textbf{95.07} & \textbf{44.28} & \textbf{0.9849} & \textbf{0.0255} & \textbf{0.033} \\
\tableouterrule
\end{tabularx}
\endgroup
\end{table*}

SafeSpike retains approximately 95\% image bit accuracy in both domains and the highest PSNR among the evaluated methods in Table~\ref{tab:supp_frozen_reds}. Figure~\ref{fig:supp_heldout_scene_quality} reports the PSNR gains over Meta-FC and their confidence intervals, estimated from 10,000 paired bootstrap resamples of scenes with all crops and windows kept together.

For the paired-center check in Table~\ref{tab:supp_aligned_frozen}, the TFP and BSF strengths are 0.993359375 and 0.99091796875 for SafeSpike, 0.7334091 and 0.7500000 for Meta-FC, and 0.0708994 and 0.0716833 for MaskWM, respectively. The payload sequence follows the original Meta-FC protocol. The TFP center comes from Meta-FC's original read within its 128-frame context. The Spike read uses the same 31 frames. BSF retains the original per-crop center, with intervals recomputed from each full clean or marked stream.

\paragraph{Validation recalibration with paired centers.}
Under the paired protocol, the original strengths give SafeSpike 94.62\% TFP and 94.03\% BSF image bit ACC on validation. We recalibrate SafeSpike on the 24 validation scenes to 95.03\% for TFP at $\alpha=0.99385$ and 95.00\% for BSF at $\alpha=0.99219$. Meta-FC's original strengths achieve 94.98\% and 94.92\% on validation with the same reads. Freezing those settings on the 30 held-out scenes gives SafeSpike 95.30\% and 95.54\% image bit ACC, with PSNR of 42.14 and 43.80\,dB. The paired PSNR gains over Meta-FC are 4.05\,dB for TFP and 6.40\,dB for BSF. The 95\% confidence intervals are $[3.69, 4.39]$\,dB for TFP and $[5.95, 6.86]$\,dB for BSF.

\Needspace{25\baselineskip}
\section{Checks on Main-Paper Comparisons}
\label{sec:supp_main_comparison_checks}
\Needspace{16\baselineskip}
\revisionparagraph{
{%
\centering\small\setlength{\tabcolsep}{2.5pt}
\captionof{table}{\textbf{Test whether the Meta-FC readout interface affects recovery and reconstruction fidelity.}
Meta-FC~\cite{li2026metafc} variants use the same source weights and one full training pass.
Evaluation uses 360 paired held-out crops, with one image and one spike read per crop and domain.
Spike and image bit ACC are in percent. PSNR is in dB.}
\label{tab:supp_meta_interface_check}
\begin{tabularx}{\linewidth}{llYYY}
\toprule
\multicolumn{1}{c}{\textbf{Domain}} & \multicolumn{1}{c}{\textbf{Method}} & \textbf{Spike}$\uparrow$ & \textbf{Image}$\uparrow$ & \textbf{PSNR}$\uparrow$\\
\midrule
\multicolumn{1}{c}{\multirow{3}{*}{TFP~\cite{zhu2019retina}}} & Meta-FC (pool-16) & 91.99 & 94.79 & 36.29\\
& Meta-FC (ordered-31) & 95.31 & 95.58 & 23.70\\
& \cellcolor{safespikeblue}SafeSpike (Ours) & \cellcolor{safespikeblue}96.30 & \cellcolor{safespikeblue}95.30 & \cellcolor{safespikeblue}42.14\\
\midrule
\multicolumn{1}{c}{\multirow{3}{*}{BSF~\cite{zhao2024bsf}}} & Meta-FC (pool-16) & 93.67 & 95.54 & 35.11\\
& Meta-FC (ordered-31) & 99.59 & 94.96 & 10.36\\
& \cellcolor{safespikeblue}SafeSpike (Ours) & \cellcolor{safespikeblue}94.98 & \cellcolor{safespikeblue}95.54 & \cellcolor{safespikeblue}43.80\\
\bottomrule
\end{tabularx}\par
}
\medskip
Table~\ref{tab:supp_meta_interface_check} revisits the adapted Meta-FC interface used in main-paper Table~\ref{tab:main_results}. Both variants jointly update the encoder and decoder under the same training schedule. All three methods reach $95\pm0.1\%$ image bit ACC on validation before freezing the strengths. In the BSF domain, ordered-31 and pool-16 flip 25.05\% and 0.14\% of the full spike stream, respectively. The corresponding PSNR values are 10.36 and 35.11\,dB. Table~\ref{tab:supp_aligned_frozen} gives the comparison with the original frozen baseline.
}

\Needspace{16\baselineskip}
\revisionparagraph{
{%
\centering\small\setlength{\tabcolsep}{2.5pt}
\captionof{table}{\textbf{Compare image recovery and reconstruction fidelity across ablations at the same training budget.}
TFP~\cite{zhu2019retina} and BSF~\cite{zhao2024bsf} image ACC and PSNR are measured on 360 held-out crops at strengths independently calibrated to approximately 95\% image bit ACC on validation.
ACC is in percent and PSNR in dB.}
\label{tab:supp_equal_budget_ablations}
\begin{tabular*}{\linewidth}{@{\extracolsep{\fill}}lcccc@{}}
\toprule
\multicolumn{1}{@{\extracolsep{\fill}}c}{\multirow{2}{*}[-.5\dimexpr\aboverulesep+\cmidrulewidth+\belowrulesep\relax]{\textbf{Variant}}}
& \multicolumn{2}{c}{\textbf{TFP}} & \multicolumn{2}{c}{\textbf{BSF}}\\
\cmidrule(lr){2-3}\cmidrule(l){4-5}
& ACC$\uparrow$ & PSNR$\uparrow$ & ACC$\uparrow$ & PSNR$\uparrow$\\
\midrule
MSE only & 95.24 & 39.11 & 95.46 & 40.04\\
JND-MSE only & 95.13 & 39.19 & 95.51 & 40.05\\
Pool-16 & 95.00 & 38.38 & 95.78 & 37.54\\
\supphighlightrow SafeSpike (Ours) & 94.93 & 39.53 & 95.00 & 40.45\\
\bottomrule
\end{tabular*}\par
}
\medskip
Table~\ref{tab:supp_equal_budget_ablations} complements the selected checkpoints in main-paper Table~\ref{tab:ablation_combined}. The variants share a training budget, and Pool-16 uses an accuracy-gated schedule. Both loss-only variants omit Artifact Loss. Their 95\% paired scene intervals for the JND-MSE minus MSE PSNR difference are $[-0.49,0.67]$\,dB for TFP and $[-0.66,0.69]$\,dB for BSF. SafeSpike has higher mean PSNR than Pool-16 in both reconstruction domains.
}

\Needspace{16\baselineskip}
\revisionparagraph{
{%
\centering\small\setlength{\tabcolsep}{2.5pt}
\captionof{table}{\textbf{Measure the fidelity cost of adapting SafeSpike for watermark recovery after blur or resizing.}
The original and separately adapted SafeSpike checkpoints use the same 288 validation crops, payloads, windows, and per-domain strengths as in main-paper Fig.~\ref{fig:robustness_results}.
PSNR is measured before transformation in dB, and bit ACC after transformation in percent.
Blur uses $\sigma=1$ pixel and resize uses half the original side length.}
\label{tab:supp_distortion_adaptation_pair}
\begin{tabular*}{\linewidth}{@{\extracolsep{\fill}}llcccc@{}}
\toprule
\multicolumn{1}{@{\extracolsep{\fill}}c}{\multirow{2}{*}[-.5\dimexpr\aboverulesep+\cmidrulewidth+\belowrulesep\relax]{\textbf{Transform}}}
& \multicolumn{1}{c}{\multirow{2}{*}[-.5\dimexpr\aboverulesep+\cmidrulewidth+\belowrulesep\relax]{\textbf{Checkpoint}}}
& \multicolumn{2}{c}{\textbf{TFP}~\cite{zhu2019retina}} & \multicolumn{2}{c}{\textbf{BSF}~\cite{zhao2024bsf}}\\
\cmidrule(lr){3-4}\cmidrule(l){5-6}
& & PSNR$\uparrow$ & ACC$\uparrow$ & PSNR$\uparrow$ & ACC$\uparrow$\\
\midrule
\multicolumn{1}{@{\extracolsep{\fill}}c}{\multirow{2}{*}{Blur}} & Original & 42.44 & 55.14 & 44.47 & 57.15\\
& Adapted & 39.51 & 94.62 & 40.33 & 90.83\\
\hdashline
\multicolumn{1}{@{\extracolsep{\fill}}c}{\multirow{2}{*}{Resize}} & Original & 42.44 & 49.88 & 44.47 & 50.51\\
& Adapted & 38.38 & 90.26 & 39.54 & 85.67\\
\bottomrule
\end{tabular*}\par
}
\medskip
Table~\ref{tab:supp_distortion_adaptation_pair} supplements main-paper Fig.~\ref{fig:robustness_results} with the corresponding original checkpoint. The two tested adaptations increase post-transform ACC with a pre-transform PSNR cost of 2.92--4.93\,dB across the two domains.
}

\begin{table*}[!t]
\centering\small
\caption{\textbf{Robustness of a single SafeSpike (Ours) model jointly trained on all eight image distortions.}}
\label{tab:supp_mixed_shared_jpeg}
\begin{tabular*}{\textwidth}{@{\extracolsep{\fill}}lcccccc@{}}
\toprule
\multicolumn{1}{@{\extracolsep{\fill}}c}{\multirow{2}{*}[-.5\dimexpr\aboverulesep+\cmidrulewidth+\belowrulesep\relax]{\textbf{Transform}}}
& \multicolumn{3}{c}{\textbf{TFP}~\cite{zhu2019retina}} & \multicolumn{3}{c}{\textbf{BSF}~\cite{zhao2024bsf}}\\
\cmidrule(lr){2-4}\cmidrule(l){5-7}
& ACC$\uparrow$ & PSNR$\uparrow$ & SSIM$\uparrow$
& ACC$\uparrow$ & PSNR$\uparrow$ & SSIM$\uparrow$\\
\midrule
No transform & 98.89 & 30.41 & 0.8792 & 98.46 & 29.90 & 0.8623 \\
Noise ($\sigma{=}0.02$) & 98.45 & 30.48 & 0.8911 & 97.88 & 29.97 & 0.8811 \\
Salt--pepper (3\%) & 90.57 & 30.54 & 0.9332 & 86.83 & 30.03 & 0.9278 \\
Blur ($\sigma{=}1$) & 93.13 & 40.44 & 0.9584 & 89.99 & 39.06 & 0.9516 \\
Resize ($0.5\times$) & 86.28 & 41.92 & 0.9687 & 83.09 & 40.65 & 0.9635 \\
Bright. ($+0.05$) & 98.87 & 30.83 & 0.8831 & 98.47 & 30.35 & 0.8670 \\
Contrast ($0.75$) & 99.05 & 32.90 & 0.8911 & 98.51 & 32.39 & 0.8808 \\
JPEG (Q50) & 98.41 & 30.01 & 0.8151 & 97.04 & 29.39 & 0.8234 \\
Crop (70\%) & 69.65 & 32.87 & 0.9074 & 71.74 & 31.76 & 0.8931 \\
\bottomrule
\end{tabular*}\par
\smallskip
{\small\raggedright Table~\ref{tab:supp_mixed_shared_jpeg} evaluates each transformation separately with the same checkpoint and embedding strength. On 288 REDS-SCIR validation crops, we select the shared strength so that paired TFP PSNR reaches at least 30\,dB after applying real JPEG compression at quality 50 to both the marked and unmarked reconstructions. Bit ACC across TFP and BSF ranges from 97.04\% to 99.05\% for Gaussian noise, brightness and contrast changes, and JPEG, and from 69.65\% to 93.13\% for salt-and-pepper noise, blur, resizing, and cropping.\par}
\end{table*}

\section{Common-Strength Operating Points}
\label{sec:supp_common_strength}
The matched-accuracy comparison in Table~\ref{tab:main_results} of the main paper calibrates a separate strength for each reconstruction domain. In distribution, the provider embeds once and recipients can access any of the supported representations of that marked stream. We evaluate this setting on REDS-SCIR with two strengths shared across all three extraction domains. The reference uses the TFP calibration, as do the cross-reconstruction and PKU evaluations. We freeze both strengths defined in Sec.~\ref{sec:supp_key_settings}, the encoder, the extractor, and BatchNorm statistics for evaluation on 360 held-out crops. Both settings use the same sources, payloads, and read windows. Each source supplies one Spike read, all complete non-overlapping TFP windows from the per-crop offset, and one BSF reconstruction.

\begin{table*}[!t]
\centering
\caption{\textbf{Measure the recovery--quality trade-off with one shared strength.}
At each operating point, all three domains read the same marked stream. Bit ACC is in percent and PSNR is in dB. Each split uses the same sources, payloads, and windows for the two strengths. The reference uses the TFP calibration. The higher-recovery point maximizes the minimum bit ACC across the three views among validation points with mean PSNR of at least 40\,dB in both image domains. Images are reconstructed with TFP~\cite{zhu2019retina} and BSF~\cite{zhao2024bsf}.}
\label{tab:supp_common_strength}
\small
\begin{tabularx}{\linewidth}{@{}ll|YYY|YY@{}}
\tableouterrule
\multicolumn{1}{@{}c}{\multirow{2}{*}{\textbf{Split}}} & \multicolumn{1}{c|}{\multirow{2}{*}{\textbf{Operating point}}} &
\multicolumn{3}{c|}{\textbf{Bit ACC\,\ensuremath{\uparrow}}} & \multicolumn{2}{c}{\textbf{PSNR\,\ensuremath{\uparrow}}} \\
 &  & Spike & TFP~\cite{zhu2019retina} & BSF~\cite{zhao2024bsf} & TFP & BSF \\
\hline
Validation (288 sources) & Reference & 95.74 & 94.96 & 96.41 & 42.44 & 43.26\\
Validation (288 sources) & Higher recovery & 98.51 & 98.03 & 98.65 & 40.09 & 40.58\\
\hline
Held-out (360 sources) & Reference & 96.08 & 95.40 & 96.56 & 42.21 & 43.08\\
\supphighlightrow
Held-out (360 sources) & Higher recovery & 98.61 & 98.30 & 98.53 & 39.90 & 40.49\\
\tableouterrule
\end{tabularx}
\end{table*}

\begin{figure*}[!tp]
 \centering
 \includegraphics[width=.88\linewidth]{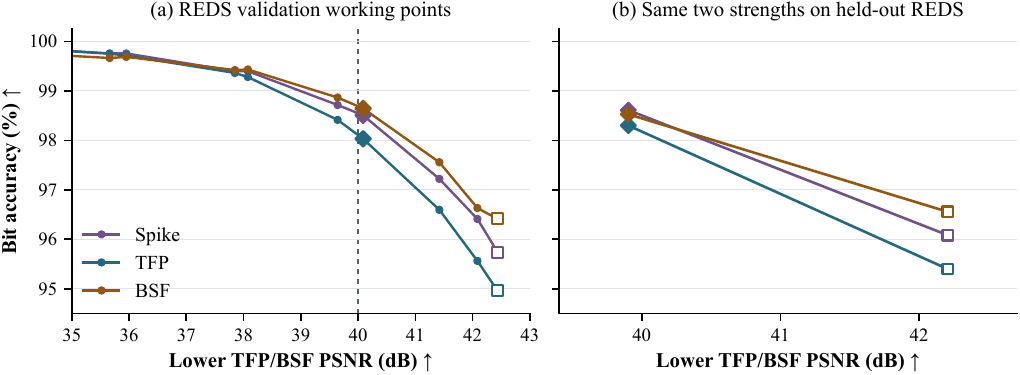}
 \caption{\textbf{Show the quality cost of improving recovery from one marked stream.}
 The horizontal axis is the smaller of the two mean reconstruction PSNRs. Left shows the high-fidelity region of the existing validation sweep, with the illustrative 40\,dB budget dashed. Right shows the two frozen strengths on held-out sources. Open squares and filled diamonds indicate the reference and higher-recovery points.}
 \label{fig:supp_common_strength}
\par\smallskip
{\small\raggedright Fig.~\ref{fig:supp_common_strength}. On held-out data, higher recovery gains 2.53, 2.90, and 1.97 percentage points for Spike, TFP, and BSF. Mean TFP and BSF PSNR decrease by 2.30 and 2.59\,dB, to 39.90 and 40.49\,dB. The 40\,dB budget was applied during validation selection.\par}
\par\medskip
 \includegraphics[width=.80\linewidth]{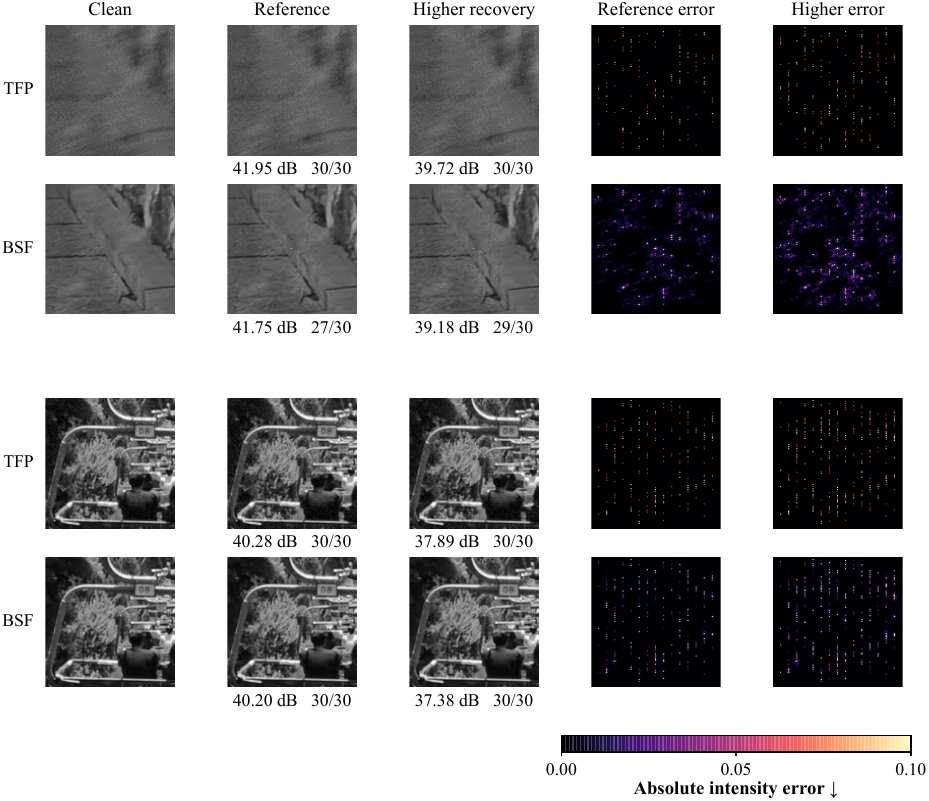}
 \caption{\textbf{Compare reconstruction distortion at two shared embedding strengths.}
 Each row uses the same crop, temporal center, and payload throughout. The labels below marked images report PSNR \ensuremath{\uparrow} and the number of correctly read bits \ensuremath{\uparrow} in that image. Heatmaps show absolute differences from the corresponding clean reconstruction, with a shared display range of $[0,0.10]$. \textcolor{blue!60!black}{\textbf{Higher PSNR and more recovered bits are better. Darker error maps indicate less distortion on the shared scale.}}}
 \label{fig:supp_reds_gallery_a}
\par\smallskip
\end{figure*}

Table~\ref{tab:supp_common_strength} reports the two frozen operating points, with the trade-off shown in Fig.~\ref{fig:supp_common_strength}. The higher-recovery point is a candidate for registry attribution in Sec.~\ref{sec:supp_registry}, where matching and rejection also depend on the registered codewords and verifier threshold.

\section{Cross-Reconstruction Routing}
\label{sec:supp_reconstruction_routes}
\begin{figure*}[!tp]
 \centering
 \includegraphics[width=\linewidth]{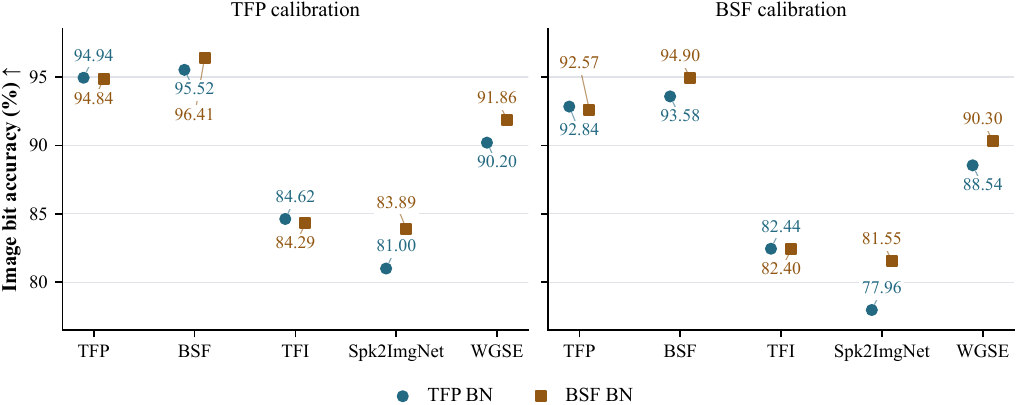}
 \caption{\textbf{Test how normalization affects bit recovery on identical images.}
 Both markers for a given reconstructor are evaluated on the same 288 validation images. Each panel uses a single source strength for all five reconstructors. BN is batch normalization. TFP BN and BSF BN select existing domain-specific extractor statistics. The ordinate is the percentage of correctly recovered watermark bits. \textcolor{blue!60!black}{\textbf{Higher points indicate more correctly recovered watermark bits. Within each reconstructor, the upper point gives the better extraction branch.}}}
 \label{fig:supp_reconstruction_routes}
\par\smallskip
{\small\raggedright Fig.~\ref{fig:supp_reconstruction_routes}. At the TFP calibration, switching Spk2ImgNet from TFP BN to BSF BN raises bit ACC from 81.00\% to 83.89\%. WGSE reaches 91.86\% with BSF BN, illustrating why the reconstruction route matters.\par}
\par\medskip
\includegraphics[width=\linewidth]{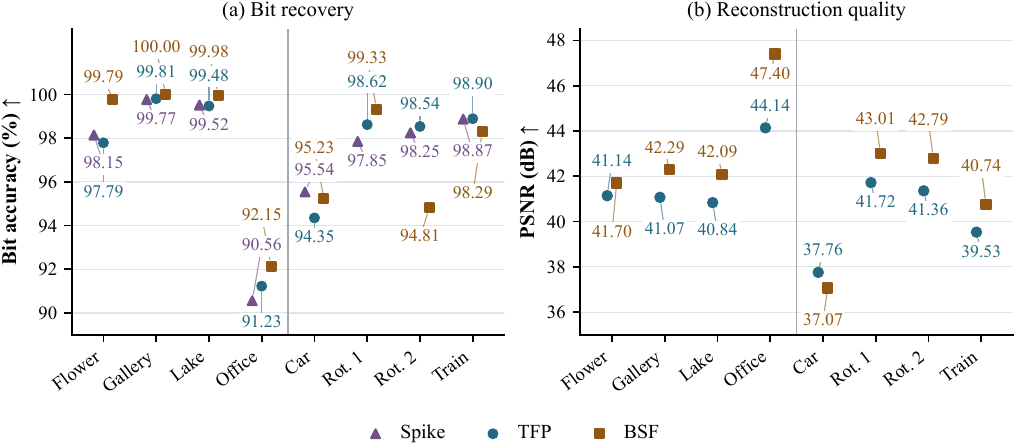}
 \caption{\textbf{Test recovery and fidelity on real spike recordings.}
 Each point summarizes 32 windows and five messages from one recording. The first four recordings are normal-speed and the last four are high-speed. All representations share the same source-selected strength. Spike is direct extraction; TFP and BSF use reconstructed images. PSNR compares each marked reconstruction with the matching clean image. \textcolor{blue!60!black}{\textbf{Higher bit accuracy indicates better recovery. Higher PSNR indicates less watermark-induced distortion.}}}
 \label{fig:supp_pku_recordings}
\par\smallskip
{\small\raggedright Fig.~\ref{fig:supp_pku_recordings}. Office has the lowest recovery in all three domains, while Car has the lowest mean PSNR in both image domains.\par}
\end{figure*}

The main paper's Table~\ref{tab:reconstruction_generalization} uses the existing BSF normalization branch for the three additional reconstructors. A verifier receiving an image may lack the name of its reconstructor. We compare the two pre-existing image branches on the same reconstructions at both frozen calibration strengths. Table~\ref{tab:supp_reconstruction_routes} includes the original TFP aggregate and a separate TFP row with one window aligned to each of the other reconstruction methods. Figure~\ref{fig:supp_reconstruction_routes} shows the branch comparison at these common centers.

\begin{table*}[!t]
\centering
\caption{\textbf{Compare extraction branches on identical reconstructions.}
The TFP BN and BSF BN columns are image bit ACC in percent. Within each cell group the two branches read the same images, so each group has one PSNR in dB. The original TFP evaluation uses the complete non-overlapping windows from the per-crop offset. The other rows use one window per source at the common center. BN means batch normalization. TFP BN and BSF BN select the existing extractor statistics for the indicated domain. PSNR compares marked and clean images from the same reconstructor.}
\label{tab:supp_reconstruction_routes}
\small
\begin{tabularx}{\linewidth}{@{}lY|YYY|YYY@{}}
\tableouterrule
\multicolumn{1}{@{}c}{\multirow{2}{*}{\textbf{Reconstruction}}} & \multirow{2}{*}{\textbf{Images}} &
\multicolumn{3}{c|}{\textbf{TFP-calibrated}} &
\multicolumn{3}{c}{\textbf{BSF-calibrated}} \\
 &  & TFP BN\,\ensuremath{\uparrow} & BSF BN\,\ensuremath{\uparrow} & PSNR\,\ensuremath{\uparrow} & TFP BN\,\ensuremath{\uparrow} & BSF BN\,\ensuremath{\uparrow} & PSNR\,\ensuremath{\uparrow} \\
\hline
TFP~\cite{zhu2019retina} (original) & 3,275 & 94.96 & 94.68 & 42.44 & 92.76 & 92.40 & 43.55 \\
\hline
TFP (aligned) & 288 & 94.94 & 94.84 & 42.45 & 92.84 & 92.57 & 43.53 \\
BSF~\cite{zhao2024bsf} & 288 & 95.52 & 96.41 & 43.26 & 93.58 & 94.90 & 44.47 \\
TFI~\cite{zhu2019retina} & 288 & 84.62 & 84.29 & 39.54 & 82.44 & 82.40 & 40.59 \\
Spk2ImgNet~\cite{zhao2021spk2imgnet} & 288 & 81.00 & 83.89 & 45.35 & 77.96 & 81.55 & 46.48 \\
WGSE~\cite{zhang2023wgse} & 288 & 90.20 & 91.86 & 43.20 & 88.54 & 90.30 & 44.24 \\
\tableouterrule
\end{tabularx}
\end{table*}

\begin{figure*}[!tp]
\subsection{Reconstruction and real spike recordings}
\centering
\includegraphics[width=.95\linewidth]{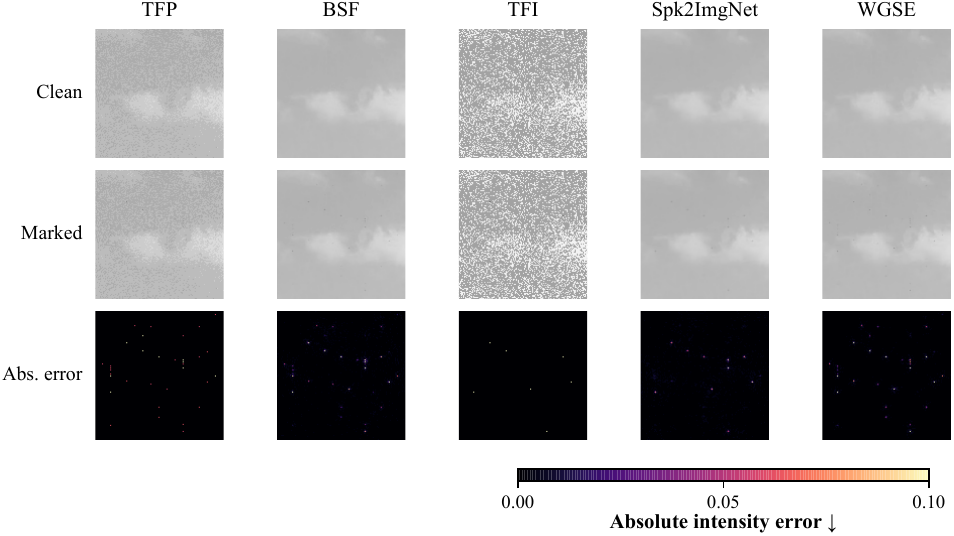}
\caption{\textbf{Check distortion across reconstructors after TFP calibration.} Clean, marked, and absolute-error views use the same validation crop and temporal center. Each reconstructor uses the matching clean output as the reference. The stream uses the TFP calibration. \textcolor{blue!60!black}{\textbf{Darker error maps indicate less watermark-induced distortion on the shared scale. Compare each marked image with the corresponding clean output.}}}
\label{fig:supp_five_reconstructors_tfp}
\par\medskip
\includegraphics[width=.95\linewidth]{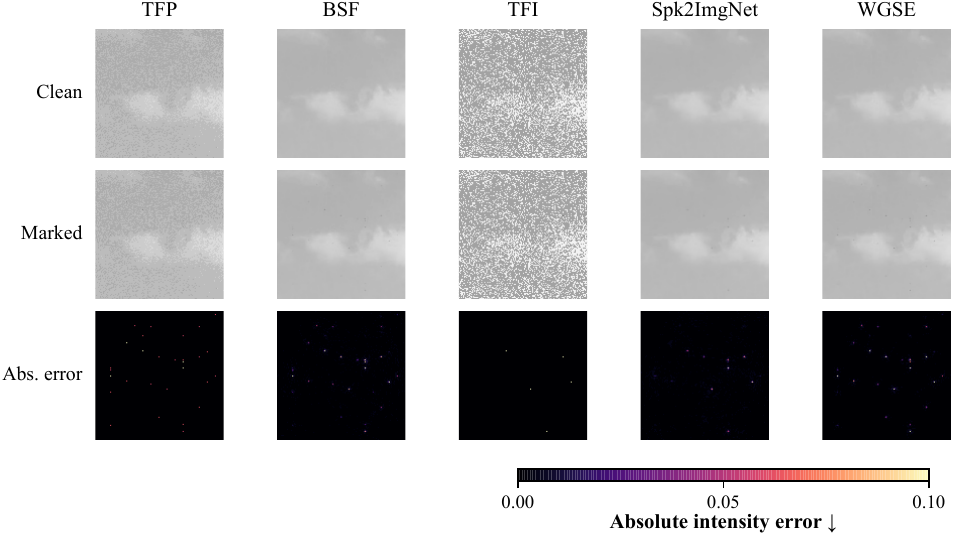}
\caption{\textbf{Check distortion across reconstructors after BSF calibration.} Clean, marked, and absolute-error views use the same validation crop and temporal center. Each reconstructor uses the matching clean output as the reference. The stream uses the BSF calibration. \textcolor{blue!60!black}{\textbf{Darker error maps indicate less watermark-induced distortion on the shared scale. Compare each marked image with the corresponding clean output.}}}
\label{fig:supp_five_reconstructors_bsf}
\end{figure*}

Figures~\ref{fig:supp_five_reconstructors_tfp} and~\ref{fig:supp_five_reconstructors_bsf} show that reconstructor appearance varies on the same crop. The error maps therefore compare each marked image with its own clean reconstruction.

At the TFP-calibrated strength and the shared center, applying only the BSF statistics to TFP, BSF, TFI, Spk2ImgNet, and WGSE images gives bit accuracies of 94.84\%, 96.41\%, 84.29\%, 83.89\%, and 91.86\%, respectively. Figure~\ref{fig:supp_reconstruction_routes} shows that Spk2ImgNet yields higher PSNR than WGSE while recovering fewer bits under this fixed readout. The registry experiments in Sec.~\ref{sec:supp_registry} use TFP and BSF reconstructions.

\section{Real Spike Data Evaluation}
\label{sec:supp_pku_evaluation}
PKU-Spike-Recon~\cite{zhu2020retinal,zhu2019retina} provides eight real recordings with $250\times400$ spatial resolution and 4000 frames each. Evaluation uses one fixed $128\times128$ center crop per recording and embeds the same 30-bit watermark into all 250 non-overlapping 16-frame blocks. We generate five marked versions of each recording using five fixed payloads. Each recording uses 32 reproducible temporally stratified read centers, with the same locations across messages and extraction domains. Spike extraction and TFP~\cite{zhu2019retina} use centered 31-frame windows; BSF~\cite{zhao2024bsf} uses centered 61-frame windows with the existing 100-frame margins. The interval representation is recomputed separately from each complete clean or marked stream.

SafeSpike as selected on REDS, all BatchNorm statistics, and the reconstructor remain frozen. All domains read the same marked stream generated at the TFP~\cite{zhu2019retina}-calibrated source operating point. Reconstruction normalization is unchanged. The normal-speed and high-speed groups each contain four recordings. We average scores over messages and windows within each recording, then weight the recordings equally. Quality metrics measure watermark-induced distortion by comparing clean and marked images from the same reconstructor and window. Earlier model development inspected PKU data.

\begin{figure*}[!tp]
 \centering
 \includegraphics[width=0.86\linewidth]{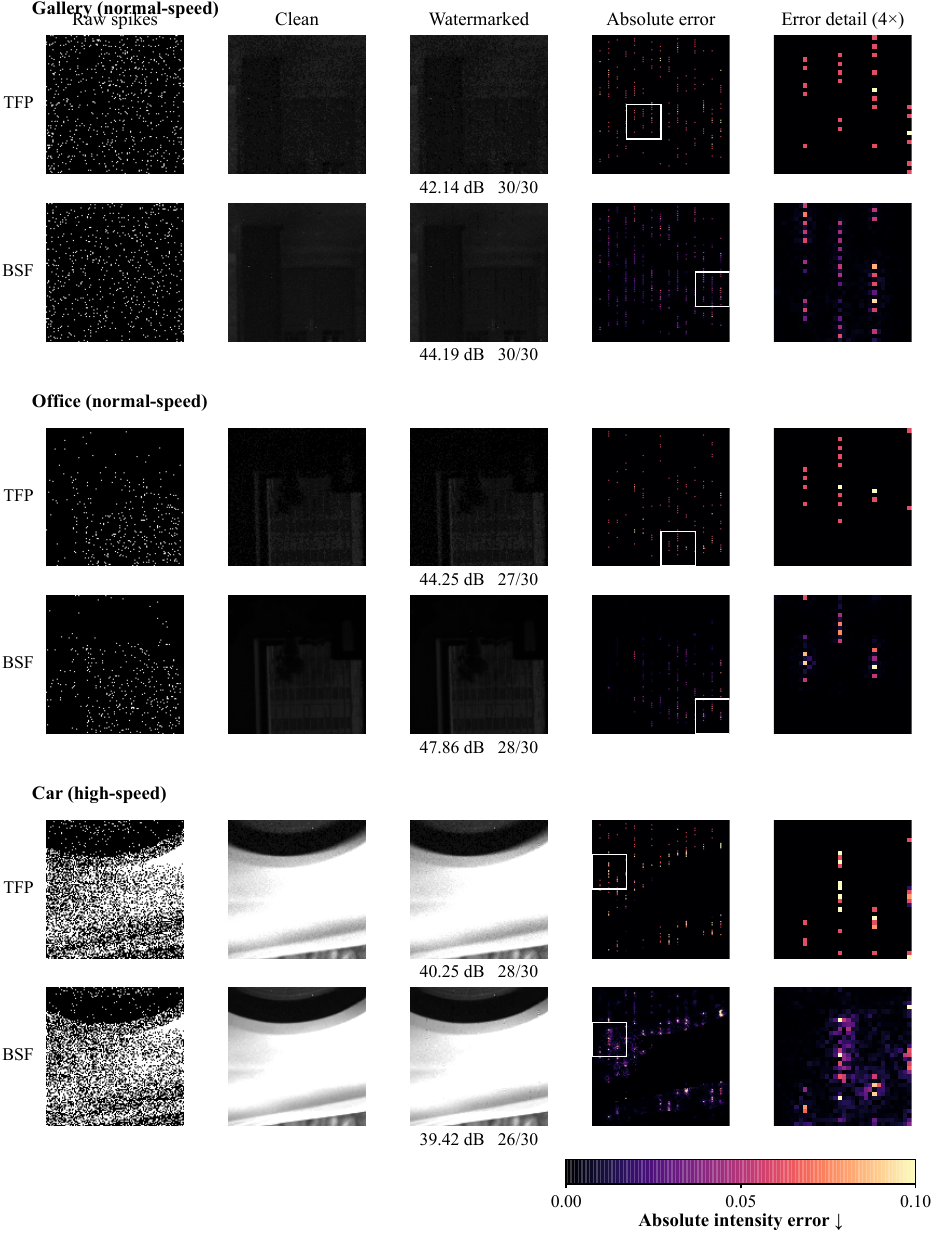}
 \caption{\textbf{Inspect watermark-induced distortion on three real recordings.}
 Gallery illustrates successful recovery in both image domains. Office illustrates lower recovery despite high fidelity, and Car illustrates the lower-fidelity end of the recording set. Labels under marked images give PSNR and correctly recovered bits for the displayed window. Tables~\ref{tab:supp_pku_quality_en} and~\ref{tab:supp_pku_acc_en} report all eight recordings.}
 \label{fig:supp_pku_gallery_compact}
\end{figure*}

Figure~\ref{fig:supp_pku_recordings} compares the eight recordings. Figure~\ref{fig:supp_pku_gallery_compact} shows three representative paired reconstructions.

\section{Registry Matching under the Main Threat Model}
\label{sec:supp_registry}
\begin{figure}[!ht]
\centering
\includegraphics[width=\linewidth]{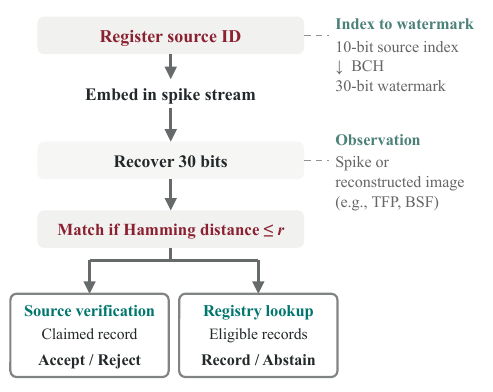}
\caption{\textbf{Watermark matching links a spike window or reconstructed image to a source record.} The trusted registry assigns each source record a 10-bit index and encodes it as a 30-bit BCH codeword. For this code, lookup within Hamming radius $r\leq 5$ yields at most one match. The verifier abstains when no record matches.}
\label{fig:supp_registry_workflow}
\end{figure}

We assign each source a 30-bit BCH codeword to instantiate the trusted registry described in main-paper Sec.~\ref{sec:threat_model}. Figure~\ref{fig:supp_registry_workflow} follows a source ID from registration to matching. The provider binds the ID to the source record before embedding it in the spike stream. The verifier extracts a 30-bit sequence from one spike window or one reconstructed image and compares it with registered codewords using Hamming distance.

\paragraph{Identifier assignment.}
At registration, the provider can use the registry to assign a unique short index to a source record within a trusted namespace and encode that index into the 30-bit watermark identifier $\mathbf m$. The registry binds the identifier to the full source record before embedding. For example, shortening a binary BCH code with parameters $[31,11,11]$~\cite{ogiwara2008bch} by one information coordinate yields a 30-bit codeword carrying a 10-bit index, with minimum distance at least 11. SafeSpike embeds the codeword as its usual 30-bit input and estimates the same codeword from either spikes or a reconstructed image. Error correction and record lookup occur at the verifier using the registry. The SafeSpike model and the spike-to-image path are unchanged by the assignment rule.

\paragraph{Source verification and registry lookup.}
Given a candidate source record, the verifier compares the extracted $\widehat{\mathbf m}$ with its registered identifier using Hamming distance. For lookup within a trusted set of eligible records, it returns the record whose identifier is within a prespecified radius $r$, or abstains if there is no match. Under the example code, $r\leq 5$ gives at most one match within the candidate set because the radius-$r$ balls are disjoint. The verifier can use a smaller radius when incorrect attribution carries greater cost. If a null query produces a uniformly random 30-bit vector, the per-candidate acceptance probability is $2^{-30}\sum_{j=0}^{r}\binom{30}{j}$. At $r=5$ this is about 0.0162\% for one candidate and 1.62\% for 100 eligible codewords. Empirical false acceptance depends on the extractor outputs and candidate set~\cite{fernandez2023signature}. The trusted provider binds each identifier to its source record. We evaluate watermark recovery and source matching after the specified transformations.

\paragraph{Single-observation evaluation protocol.}
\label{sec:supp_registry_protocol}
Each of the 30 held-out REDS scenes represents one registered source. Its 12 crops share one BCH codeword. Each crop yields an unmarked stream and a marked stream at each common strength in Table~\ref{tab:supp_common_strength}. All three observations at a given strength come from that marked stream. The direct spike and TFP reads use aligned 31-frame windows, and BSF uses a 61-frame window at the same center with full-stream intervals. Each query is processed independently.

We fix radii 3 and 5 for both strengths. For positive queries we count correct attribution, incorrect attribution, and abstention. For unmarked queries, an acceptance is any returned source. Known-source verification checks the claimed codeword only, with a deterministic wrong claim as a control. For image inputs we also evaluate the fixed BSF normalization branch on the same untransformed reconstructions. JPEG quality 70 is applied to paired marked and unmarked reconstructions. Random-crop attribution uses the separate validation protocol below. Source-distortion measures use matched reconstructions before transformation.

\paragraph{Operating-point diagnostic.}
The main comparison uses approximately 95\% bit ACC to align raw watermark recovery before comparing distortion. For the held-out SafeSpike outputs in Table~\ref{tab:supp_frozen_reds}, we also measure the fraction of predictions within Hamming distance $r$ of their true random payload. At $r=3$, 3,600 of 4,093 TFP predictions pass, or 87.96\%, and 304 of 360 BSF predictions pass, or 84.44\%. At $r=5$, 3,898 of 4,093 TFP predictions pass, or 95.24\%, and 343 of 360 BSF predictions pass, or 95.28\%. This calculation uses the original random payloads and the two frozen comparison strengths. See Table~\ref{tab:supp_registry_outcomes} for measured attribution with registered codewords.

Table~\ref{tab:supp_registry_outcomes} gives the measured lookup outcomes for unchanged inputs.
\begin{table*}[t]
\centering\small
\caption{\textbf{Measure correct matches, wrong matches, and rejection.} Each row uses 360 marked and 360 unmarked queries. Reconstructors include TFP~\cite{zhu2019retina} and BSF~\cite{zhao2024bsf}. The registry contains one 30-bit BCH codeword per scene. Radius is the maximum accepted Hamming distance in bits. Correct, Wrong and Abstain count marked queries. Clean false accept counts unmarked queries assigned to any source.}\label{tab:supp_registry_outcomes}
\begin{tabular*}{\linewidth}{@{\extracolsep{\fill}}llrrrrrr@{}}
\toprule
\multicolumn{1}{@{\extracolsep{\fill}}c}{\textbf{Operating point}} & \multicolumn{1}{c}{\textbf{Input}} & \multicolumn{1}{c}{\textbf{Radius}} & \multicolumn{1}{c}{\textbf{Bit ACC\,\ensuremath{\uparrow}}} & \multicolumn{1}{c}{\textbf{Correct\,\ensuremath{\uparrow}}} & \multicolumn{1}{c}{\textbf{Wrong\,\ensuremath{\downarrow}}} & \multicolumn{1}{c}{\textbf{Abstain\,\ensuremath{\downarrow}}} & \multicolumn{1}{c@{}}{\textbf{Clean false accept\,\ensuremath{\downarrow}}} \\
\midrule
Reference & BSF~\cite{zhao2024bsf} & 3 & 96.88\% & 333 & 0 & 27 & 0\\
Reference & BSF & 5 & 96.88\% & 351 & 0 & 9 & 0\\
Reference & Spike & 3 & 96.24\% & 329 & 0 & 31 & 1\\
Reference & Spike & 5 & 96.24\% & 350 & 0 & 10 & 1\\
Reference & TFP~\cite{zhu2019retina} & 3 & 95.52\% & 323 & 0 & 37 & 0\\
Reference & TFP & 5 & 95.52\% & 343 & 0 & 17 & 0\\
Higher recovery & BSF & 3 & 98.81\% & 356 & 0 & 4 & 0\\
Higher recovery & BSF & 5 & 98.81\% & 359 & 0 & 1 & 0\\
Higher recovery & Spike & 3 & 98.66\% & 356 & 0 & 4 & 1\\
Higher recovery & Spike & 5 & 98.66\% & 360 & 0 & 0 & 1\\
Higher recovery & TFP & 3 & 98.64\% & 354 & 0 & 6 & 0\\
Higher recovery & TFP & 5 & 98.64\% & 360 & 0 & 0 & 0\\
\bottomrule
\end{tabular*}
\end{table*}

\begin{table}[t]\centering\small
\caption{\textbf{Measure the image-quality cost of higher registry recovery.} BCH registry reconstruction quality against paired unmarked references. Each row uses 360 images. Reconstructors include TFP~\cite{zhu2019retina} and BSF~\cite{zhao2024bsf}. The reference uses TFP calibration, and higher recovery uses the stronger shared operating point. PSNR is peak signal-to-noise ratio, SSIM is structural similarity, and LPIPS is learned perceptual image patch similarity.}\label{tab:supp_registry_quality}
\setlength{\tabcolsep}{4pt}
\begin{tabular*}{\linewidth}{@{\extracolsep{\fill}}llrrr@{}}\toprule
\multicolumn{1}{@{\extracolsep{\fill}}c}{\textbf{Setting}} & \multicolumn{1}{c}{\textbf{Domain}} & \multicolumn{1}{c}{\textbf{PSNR\,\ensuremath{\uparrow} (dB)}} & \multicolumn{1}{c}{\textbf{SSIM\,\ensuremath{\uparrow}}} & \multicolumn{1}{c@{}}{\textbf{LPIPS\,\ensuremath{\downarrow}}} \\
\midrule
Reference & BSF~\cite{zhao2024bsf} & 42.77 & 0.9772 & 0.0407\\
Reference & TFP~\cite{zhu2019retina} & 42.00 & 0.9783 & 0.0105\\
Higher recovery & BSF & 40.15 & 0.9613 & 0.0646\\
Higher recovery & TFP & 39.66 & 0.9657 & 0.0175\\
\bottomrule\end{tabular*}\end{table}

Table~\ref{tab:supp_registry_quality} quantifies the PSNR cost of increasing recovery with BCH payloads.

At radius 5, all three independently queried views return the same correct source for 334/360 crops at the reference strength and 359/360 at the higher strength. At radius 3 the corresponding counts are 301/360 and 348/360. The unmarked condition produces one spike false acceptance at both radii and zero for either untransformed image input. With the aligned BCH payloads, increasing strength changes mean TFP PSNR from 42.00 to 39.66 dB and BSF PSNR from 42.77 to 40.15 dB. These quality measurements apply to the one-center registry protocol. The shared-strength random-payload results in Table~\ref{tab:supp_common_strength} additionally aggregate multiple TFP windows.

For claimed-source verification, the next scene in sorted order is the incorrect claim. None of the 360 wrong claims per strength and domain passes either radius. Table~\ref{tab:supp_registry_gain} uses paired bootstrap intervals over scenes.
The gain in Table~\ref{tab:supp_registry_gain} is positive in every tested input and radius, with intervals above zero.
\begin{table}[t]
\centering\small
\caption{\textbf{Quantify the gain in correct source attribution at the higher-recovery setting.} Gain is the higher-recovery rate minus the reference rate, in percentage points. The 95\% confidence intervals use paired bootstrap resampling over scenes. Radius is the maximum number of allowed bit mismatches. Image inputs use TFP~\cite{zhu2019retina} and BSF~\cite{zhao2024bsf}.}\label{tab:supp_registry_gain}
\begin{tabular*}{\linewidth}{@{\extracolsep{\fill}}lrrr@{}}
\toprule
\multicolumn{1}{@{\extracolsep{\fill}}c}{\textbf{Input}} & \multicolumn{1}{c}{\textbf{Radius}} & \multicolumn{1}{c}{\textbf{Gain\,\ensuremath{\uparrow}}} & \multicolumn{1}{c@{}}{\textbf{95\% CI}} \\
\midrule
Spike & 3 & 7.50 & [4.17, 11.39]\\
Spike & 5 & 2.78 & [1.11, 4.72]\\
TFP~\cite{zhu2019retina} & 3 & 8.61 & [5.00, 12.50]\\
TFP & 5 & 4.72 & [2.22, 7.50]\\
BSF~\cite{zhao2024bsf} & 3 & 6.39 & [3.33, 9.72]\\
BSF & 5 & 2.22 & [0.56, 4.17]\\
\bottomrule
\end{tabular*}
\end{table}

\paragraph{TFP input with a fixed BSF normalization branch.}
The same 360 untransformed TFP images per strength were also read with BSF normalization. At the reference strength, TFP and BSF normalization yield 95.52\% and 95.33\% bit ACC, respectively. Correct attribution changes from 323 to 318 at radius 3 and from 343 to 344 at radius 5. At the higher strength, bit ACC changes from 98.64\% to 98.58\%, and the counts change from 354 to 356 and from 360 to 359, respectively. Among 360 unmarked inputs, the fixed branch accepts one at radius 5 and zero at radius 3. The two normalized readouts use the same marked or unmarked reconstructions.

\section{Attribution after Image Distribution}
\begin{figure*}[!tp]
\centering
\includegraphics[width=\linewidth]{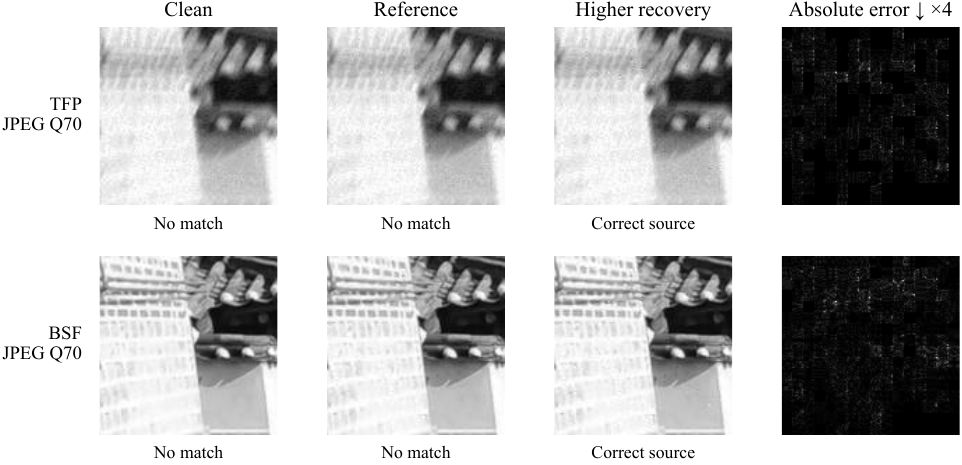}
\caption{\textbf{Test source matching after JPEG compression.} The same registered source is reconstructed with TFP~\cite{zhu2019retina} or BSF~\cite{zhao2024bsf} and compressed at JPEG quality 70. The right column shows four times the absolute difference between the compressed higher-recovery image and its compressed clean reference. A match allows at most five bit mismatches. \textcolor{blue!60!black}{\textbf{Correct source is the desired result for marked inputs. No match is the desired result for clean controls.}}}
\label{fig:supp_distribution_queries}
\par\smallskip
{\small\raggedright Fig.~\ref{fig:supp_distribution_queries}. At radius 5, the higher-recovery setting increases correct JPEG attributions from 201 to 292 for TFP and from 67 to 148 for BSF, out of 360 marked queries per domain.\par}
\par\medskip
\noindent\begin{minipage}{\columnwidth}
\centering
\includegraphics[width=\linewidth]{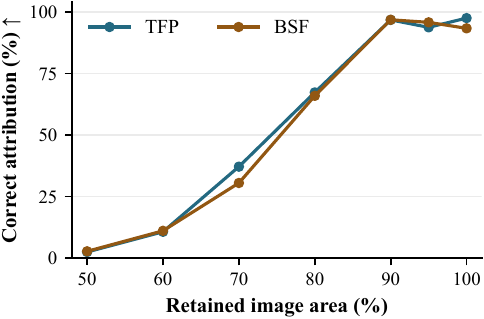}
\caption{\textbf{Measure correct attribution as the retained image area changes.} The crop-adapted model uses BCH payloads and radius 5. The evaluation follows the random-crop protocol in main-paper Fig.~\ref{fig:robustness_results}. At 100\% area, no crop is applied. Higher is better.}
\label{fig:supp_distribution_crop}
\par\smallskip
{\small\raggedright Fig.~\ref{fig:supp_distribution_crop}. With 70\% of the image area retained, the crop-adapted model yields 37.19\% correct attribution for TFP and 30.56\% for BSF.\par}
\end{minipage}\hfill\mbox{}
\end{figure*}

Table~\ref{tab:supp_distribution_outcomes} reports two protocols. Figures~\ref{fig:supp_distribution_queries} and~\ref{fig:supp_distribution_crop} show the JPEG examples and the effect of retained image area, respectively. JPEG Q70 uses the frozen shared-strength model on held-out REDS. The crop experiment uses the crop-adapted checkpoint, frozen per-domain strengths, and the 24 validation scenes, with one BCH codeword per scene. Marked and unmarked images share each random crop, which is then resized bilinearly. Main-paper Fig.~\ref{fig:robustness_results} uses a separately adapted checkpoint per transformation. The crop-adapted model has pre-transform TFP and BSF PSNR of 23.71 and 23.36\,dB.

\begin{table*}[!t]
{
\centering\small
\renewcommand{\arraystretch}{0.94}
\captionof{table}{\textbf{Test source attribution after JPEG compression and random cropping.} JPEG uses the frozen shared-strength model on held-out REDS. Each domain and setting uses 360 marked and 360 clean queries. Table~\ref{tab:supp_registry_outcomes} reports the untransformed results. Random cropping uses the crop-adapted model on validation REDS and follows main-paper Fig.~\ref{fig:robustness_results}. Each retained area uses 3,275 TFP and 288 BSF queries of each kind. Both use BCH payloads. Radius counts allowed bit mismatches. Correct, Wrong and Abstain count marked queries; Clean false accept counts clean queries assigned to any record.}\label{tab:supp_distribution_outcomes}
\begin{tabular*}{\linewidth}{@{\extracolsep{\fill}}lllrrrrrr@{}}
\toprule
\multicolumn{1}{@{\extracolsep{\fill}}c}{\textbf{Transform}} & \multicolumn{1}{c}{\textbf{Operating point}} & \multicolumn{1}{c}{\textbf{Input}} & \multicolumn{1}{c}{\textbf{Radius}} & \multicolumn{1}{c}{\textbf{Bit ACC\,\ensuremath{\uparrow}}} & \multicolumn{1}{c}{\textbf{Correct\,\ensuremath{\uparrow}}} & \multicolumn{1}{c}{\textbf{Wrong\,\ensuremath{\downarrow}}} & \multicolumn{1}{c}{\textbf{Abstain\,\ensuremath{\downarrow}}} & \multicolumn{1}{c@{}}{\textbf{Clean false accept\,\ensuremath{\downarrow}}} \\
\midrule
JPEG 70 & Reference & BSF~\cite{zhao2024bsf} & 3 & 71.72\% & 24 & 0 & 336 & 0\\
JPEG 70 & Reference & BSF & 5 & 71.72\% & 67 & 4 & 289 & 3\\
JPEG 70 & Reference & TFP~\cite{zhu2019retina} & 3 & 82.34\% & 118 & 0 & 242 & 0\\
JPEG 70 & Reference & TFP & 5 & 82.34\% & 201 & 0 & 159 & 0\\
JPEG 70 & Higher recovery & BSF & 3 & 78.25\% & 79 & 0 & 281 & 0\\
JPEG 70 & Higher recovery & BSF & 5 & 78.25\% & 148 & 2 & 210 & 3\\
JPEG 70 & Higher recovery & TFP & 3 & 89.05\% & 213 & 0 & 147 & 0\\
JPEG 70 & Higher recovery & TFP & 5 & 89.05\% & 292 & 0 & 68 & 0\\
\midrule
Crop 95\% & Crop-adapted & TFP & 5 & 92.33\% & 3072 & 0 & 203 & 2\\
Crop 95\% & Crop-adapted & BSF & 5 & 93.11\% & 276 & 0 & 12 & 2\\
Crop 90\% & Crop-adapted & TFP & 5 & 93.96\% & 3171 & 0 & 104 & 3\\
Crop 90\% & Crop-adapted & BSF & 5 & 94.16\% & 279 & 0 & 9 & 0\\
Crop 80\% & Crop-adapted & TFP & 5 & 84.54\% & 2206 & 10 & 1059 & 4\\
Crop 80\% & Crop-adapted & BSF & 5 & 84.56\% & 190 & 0 & 98 & 0\\
Crop 70\% & Crop-adapted & TFP & 5 & 77.34\% & 1218 & 13 & 2044 & 2\\
Crop 70\% & Crop-adapted & BSF & 5 & 76.56\% & 88 & 1 & 199 & 0\\
Crop 60\% & Crop-adapted & TFP & 5 & 67.48\% & 351 & 7 & 2917 & 5\\
Crop 60\% & Crop-adapted & BSF & 5 & 68.69\% & 32 & 0 & 256 & 0\\
Crop 50\% & Crop-adapted & TFP & 5 & 61.42\% & 82 & 6 & 3187 & 2\\
Crop 50\% & Crop-adapted & BSF & 5 & 61.93\% & 8 & 0 & 280 & 0\\
\bottomrule
\end{tabular*}
}

\end{table*}

\section{Local Artifacts and Temporal Phase}
\label{sec:supp_mechanism}
\begin{table*}[!t]
{\centering\small
\captionof{table}{\textbf{Quantify the effect of Artifact Loss on local distortion.} P95 and P99 average the per-image 95th and 99th percentiles of the local absolute error. Reconstructors include TFP~\cite{zhu2019retina} and BSF~\cite{zhao2024bsf}. Both variants use the same crops, payloads and windows at variant-specific frozen strengths. Local error is absolute intensity error averaged over a $7\times7$ neighborhood. Above tolerance is the fraction of pixels whose local error exceeds the texture-dependent threshold.}\label{tab:supp_artifact_metrics}
\begin{tabular*}{\linewidth}{@{\extracolsep{\fill}}llrrrrrrr@{}}\toprule
\multicolumn{1}{@{\extracolsep{\fill}}c}{\textbf{Domain}} & \multicolumn{1}{c}{\textbf{Model}} & \multicolumn{1}{c}{\textbf{Bit ACC\,\ensuremath{\uparrow} (\%)}} & \multicolumn{1}{c}{\textbf{PSNR\,\ensuremath{\uparrow}}} & \multicolumn{1}{c}{\textbf{SSIM\,\ensuremath{\uparrow}}} & \multicolumn{1}{c}{\textbf{LPIPS\,\ensuremath{\downarrow}}} & \multicolumn{1}{c}{\textbf{P95\,\ensuremath{\downarrow}}} & \multicolumn{1}{c}{\textbf{P99\,\ensuremath{\downarrow}}} & \multicolumn{1}{c@{}}{\textbf{Above tolerance\,\ensuremath{\downarrow} (\%)}} \\
\midrule
TFP~\cite{zhu2019retina} & w/o Artifact Loss & 95.08 & 38.92 & 0.9572 & 0.0234 & 0.0063 & 0.0110 & 1.233\\
\supphighlightrow TFP & SafeSpike (Ours) & 94.96 & 42.44 & 0.9823 & 0.0066 & 0.0035 & 0.0059 & 0.879\\
BSF~\cite{zhao2024bsf} & w/o Artifact Loss & 94.94 & 39.67 & 0.9548 & 0.0751 & 0.0120 & 0.0196 & 1.346\\
\supphighlightrow BSF & SafeSpike (Ours) & 94.95 & 44.47 & 0.9865 & 0.0242 & 0.0063 & 0.0101 & 0.417\\
\bottomrule\end{tabular*}}

\end{table*}

\begin{figure*}[!tp]
\section{Visual Evidence}

\subsection{Held-out REDS and operating points}
\noindent\begin{minipage}[t]{0.61\linewidth}
\vspace{0pt}
 \centering
 \includegraphics[width=\linewidth]{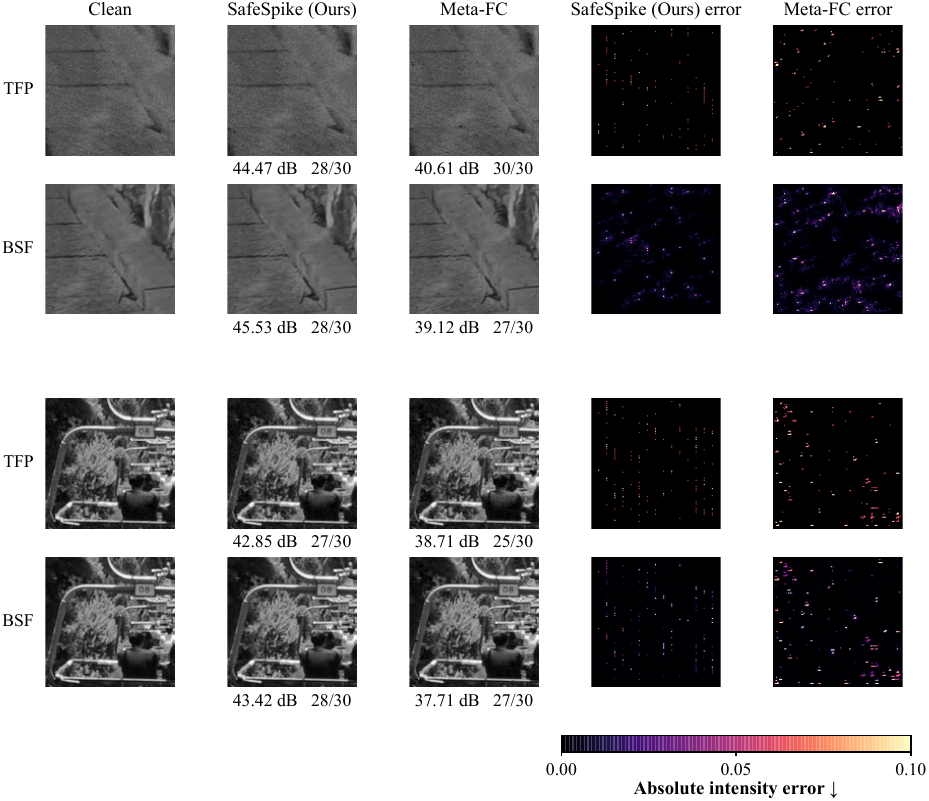}
 \caption{\textbf{Compare watermark distortion near 95\% image bit accuracy.}
 Each method uses a strength calibrated on validation for the displayed domain. The labels give PSNR \ensuremath{\uparrow} and correct bits \ensuremath{\uparrow} for each marked image. Both error columns use the shared absolute intensity error scale. \textcolor{blue!60!black}{\textbf{Higher PSNR and more recovered bits are better. Darker error maps indicate less distortion on the shared scale.}}}
 \label{fig:supp_reds_matched_a}
\par\smallskip
{\small\raggedright Fig.~\ref{fig:supp_reds_matched_a}. SafeSpike has higher PSNR in every displayed pair, with per-image recovery differences in both directions.\par}
\end{minipage}\hfill
\begin{minipage}[t]{0.36\linewidth}
\vspace{0pt}
\centering
\includegraphics[width=\linewidth]{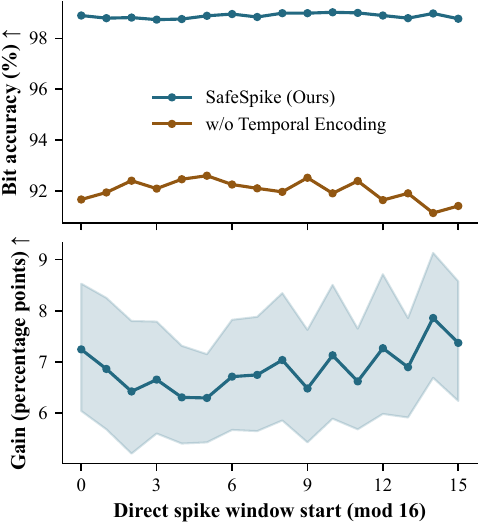}
\caption{\textbf{Test recovery stability as the spike window start changes.} Phase is the start frame of the 31-frame read window modulo 16. Both models use the training strength $\alpha=1$. The lower panel reports SafeSpike minus the variant without Temporal Encoding in percentage points. Shading gives the 95\% paired scene-bootstrap confidence interval.}\label{fig:supp_temporal_phase}
\par\smallskip
{\small\raggedright Fig.~\ref{fig:supp_temporal_phase}. Across all 16 phases, accuracy remains between 98.74\% and 99.03\% with SafeSpike and between 91.12\% and 92.59\% without Temporal Encoding. Each phase uses the nearest valid window to the center on the same 288 crops, yielding 8,640 bits per model. Intervals use 10,000 paired resamples of 24 validation scenes.\par}
\end{minipage}
\par\medskip
 \centering
 \includegraphics[width=.80\linewidth]{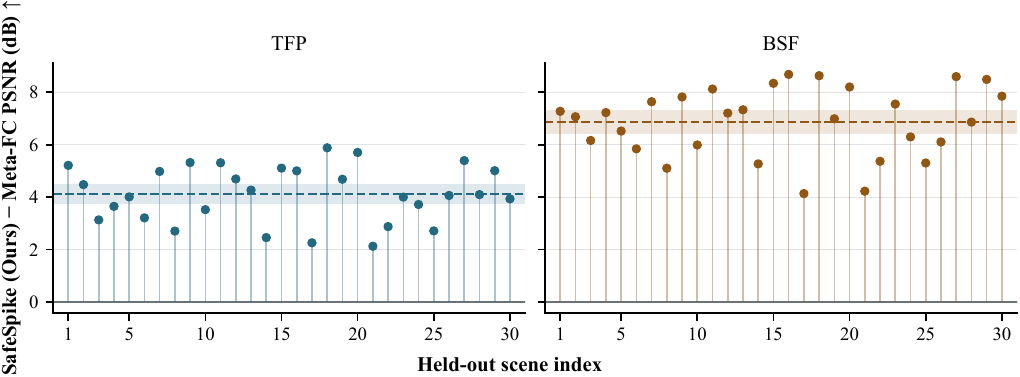}
 \caption{\textbf{Measure SafeSpike's PSNR gain on held-out scenes.}
 Each point is the difference between SafeSpike and Meta-FC in mean PSNR on one of the 30 scenes in Table~\ref{tab:supp_frozen_reds}. Both methods follow the original window selection protocols. Dashed lines and shading show the aggregate gains and 95\% scene-bootstrap intervals. \textcolor{blue!60!black}{\textbf{Positive differences favor SafeSpike. Larger positive values indicate a larger PSNR gain.}}}
 \label{fig:supp_heldout_scene_quality}
\par\smallskip
{\small\raggedright Fig.~\ref{fig:supp_heldout_scene_quality}. SafeSpike gains 4.12\,dB for TFP and 6.88\,dB for BSF relative to Meta-FC. The 95\% confidence intervals are $[3.73,4.49]$ and $[6.40,7.34]$\,dB, respectively.\par}
\end{figure*}

\begin{figure*}[!tp]
\subsection{Local artifacts and temporal phase}
\centering
\includegraphics[width=\linewidth]{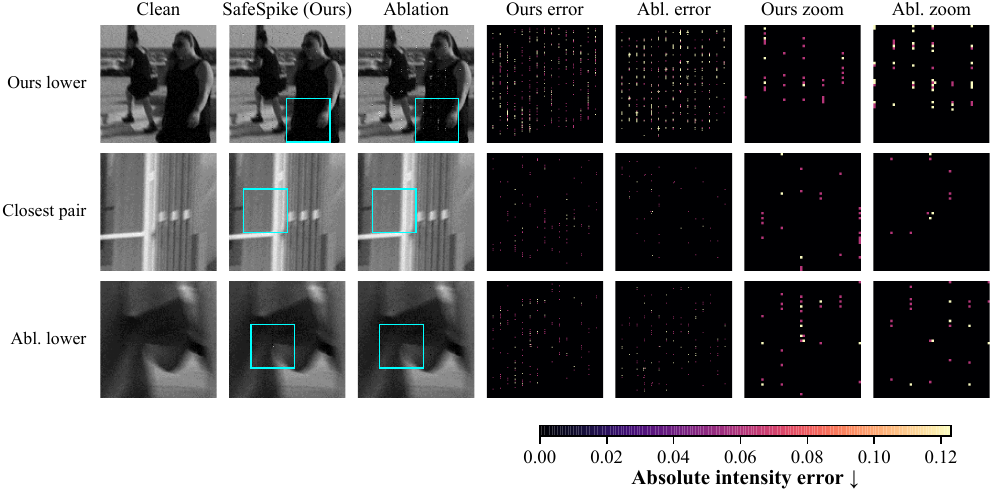}
\caption{\textbf{Compare local TFP distortion with and without Artifact Loss.} The top and bottom rows are the largest local-loss gains for SafeSpike and the ablation, respectively. The middle row is the closest pair. Boxes mark the shared region enlarged in the last two columns. Abl. denotes the variant without Artifact Loss. \textcolor{blue!60!black}{\textbf{Darker error maps indicate less watermark-induced distortion on the shared scale. Compare each marked image with the corresponding clean output.}}}\label{fig:supp_artifacts_tfp}
\end{figure*}

\begin{figure*}[!tp]
\centering
\includegraphics[width=\linewidth]{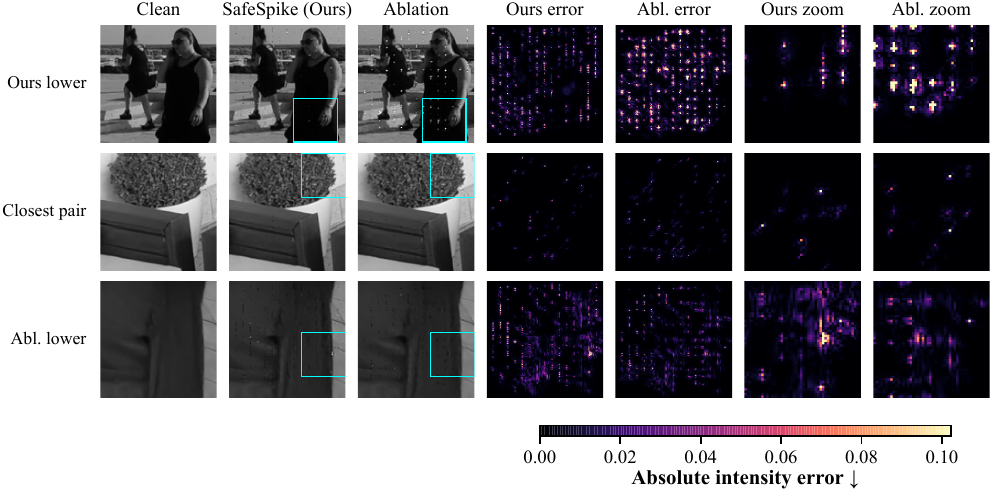}
\caption{\textbf{Compare local BSF distortion with and without Artifact Loss.} BSF local artifacts using the same paired selection and display protocol as Fig.~\ref{fig:supp_artifacts_tfp}. Rows show the largest local-loss advantage for SafeSpike, the closest pair, and the largest advantage for the variant without Artifact Loss. Boxes identify the same zoom region in both models. Abl. denotes the variant without Artifact Loss. \textcolor{blue!60!black}{\textbf{Darker error maps indicate less watermark-induced distortion on the shared scale. Compare each marked image with the corresponding clean output.}}}\label{fig:supp_artifacts_bsf}
\end{figure*}

Table~\ref{tab:supp_artifact_metrics} compares matched reconstruction windows with and without Artifact Loss at frozen calibrated strengths. Local error quantiles, area above tolerance, and counts of both edit directions decrease. Figures~\ref{fig:supp_artifacts_tfp} and~\ref{fig:supp_artifacts_bsf} include cases favoring each model. Figure~\ref{fig:supp_temporal_phase} reports direct recovery across all 16 window start phases.

\begin{table}[!t]
\centering\small
\caption{\textbf{Compare spike insertions and removals with and without Artifact Loss.} Reconstructors include TFP~\cite{zhu2019retina} and BSF~\cite{zhao2024bsf}. Insertions change a zero to a one. Removals change a one to a zero. Each row counts edits over 1,811,939,328 binary values at the frozen strengths of the main-paper ablation.}\label{tab:supp_directional_flips}
\begin{tabular*}{\linewidth}{@{\extracolsep{\fill}}llrr@{}}\toprule
\multicolumn{1}{@{\extracolsep{\fill}}c}{\textbf{Domain}} & \multicolumn{1}{c}{\textbf{Model}} & \multicolumn{1}{c}{\textbf{$0\to 1$\,\ensuremath{\downarrow}}} & \multicolumn{1}{c@{}}{\textbf{$1\to 0$\,\ensuremath{\downarrow}}} \\
\midrule
BSF~\cite{zhao2024bsf} & w/o Artifact Loss & 626,471 & 773,785\\
\supphighlightrow BSF & SafeSpike (Ours) & 100,590 & 498,879\\
TFP~\cite{zhu2019retina} & w/o Artifact Loss & 689,118 & 817,448\\
\supphighlightrow TFP & SafeSpike (Ours) & 138,217 & 599,894\\
\bottomrule\end{tabular*}
\end{table}

\FloatBarrier

\clearpage

\clearpage

\begin{figure*}[!tp]
\subsection{Registry queries and image distribution}
\centering
\includegraphics[width=\linewidth]{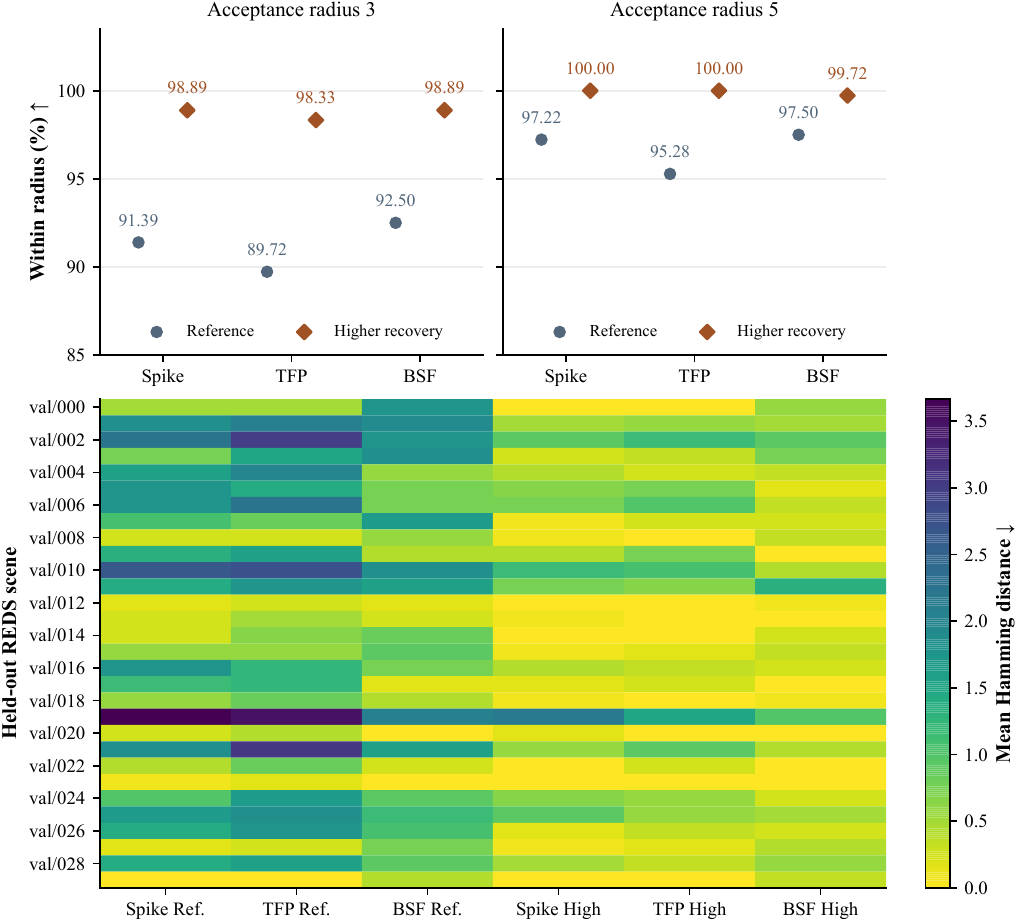}
\caption{\textbf{Test whether recovered watermarks identify the correct source.} The registry assigns one 30-bit codeword per held-out scene. A query returns the correct source when at most $r$ extracted bits differ from that codeword. The upper left panel shows the percentage of correct matches at $r=3$. The upper right panel shows the same rate at $r=5$. Both use 360 marked queries per input and setting. The heatmap shows the mean number of mismatched bits for each scene's 12 crops. Ref. and High denote the reference and higher-recovery settings. \textcolor{blue!60!black}{\textbf{Higher percentages above and smaller distances below are better. The upper panels describe marked queries only.}}}\label{fig:supp_registry_distances}
\par\smallskip
{\small\raggedright Fig.~\ref{fig:supp_registry_distances}. At radius 5, the higher-recovery setting improves correct matching for all three input types.\par}
\end{figure*}

\begin{figure*}[!tp]
\centering
\includegraphics[width=.98\linewidth]{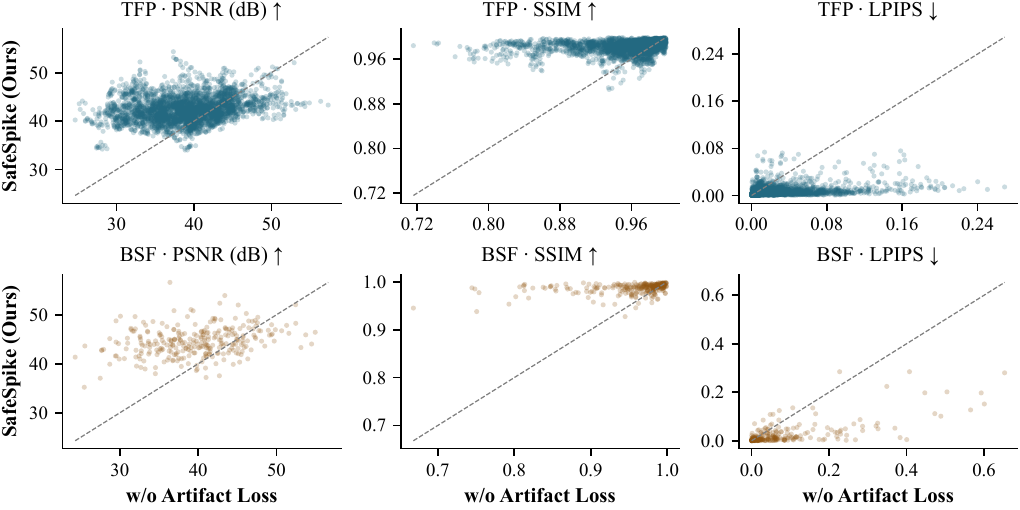}
\caption{\textbf{Compare paired reconstruction fidelity with and without Artifact Loss.} Each point represents a matched clean and marked reconstruction window. The dashed line indicates equal quality. The horizontal axis is the variant without Artifact Loss and the vertical axis is SafeSpike. PSNR and SSIM increase with fidelity; lower LPIPS means less perceptual distortion. \textcolor{blue!60!black}{\textbf{Above the diagonal favors SafeSpike for PSNR and SSIM. Below the diagonal favors SafeSpike for LPIPS.}}}\label{fig:supp_artifact_quality}
\par\smallskip
{\small\raggedright Fig.~\ref{fig:supp_artifact_quality}. At nearly matched bit ACC, SafeSpike gains 3.52\,dB in mean TFP PSNR and 4.80\,dB in mean BSF PSNR over the variant without Artifact Loss.\par}
\par\medskip
\includegraphics[width=.98\linewidth]{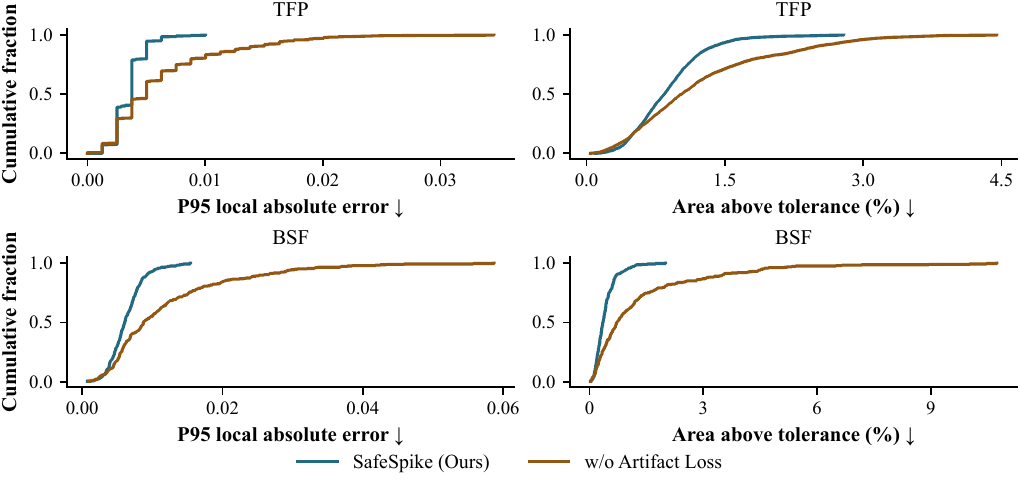}
\caption{\textbf{Test whether Artifact Loss reduces concentrated reconstruction errors.} Distributions of the per-image 95th percentile of local absolute error and the area above the texture-dependent tolerance. Local absolute error averages absolute intensity error over $7\times7$ neighborhoods. The right column measures the percentage of pixels above the texture-dependent tolerance. Each curve gives the fraction of images at or below the horizontal-axis value.}\label{fig:supp_artifact_quantiles}
\par\smallskip
{\small\raggedright Fig.~\ref{fig:supp_artifact_quantiles}. The mean per-image P95 decreases from 0.0063 to 0.0035 for TFP and from 0.0120 to 0.0063 for BSF when Artifact Loss is enabled.\par}
\end{figure*}

\newcommand{\suppcolumnwidth}{\dimexpr(\textwidth-\columnsep)/2\relax}
\onecolumn
\section{Detailed Numerical Results}
\Needspace{8\baselineskip}
\subsection{Quality and recovery sweep}
Table~\ref{tab:supp_tradeoff_core_en} shows that SafeSpike retains stronger recovery than Meta-FC at the 42\,dB TFP target. Table~\ref{tab:supp_tradeoff_quality_en} shows that SafeSpike edits fewer spikes at higher PSNR targets.

{
\small
\setlength{\tabcolsep}{2pt}
\renewcommand{\arraystretch}{0.90}
\begin{longtable}{@{\extracolsep{\fill}}lllrrrrrrrr@{}}
\caption{\textbf{Quantify recovery across target reconstruction qualities.} \textcolor{blue!60!black}{\textbf{Numerical data for main-paper Figure~\ref{fig:psnr_tradeoff}.}} All 128 measured operating points on the REDS validation split. Each method and domain was calibrated separately to the target PSNR. Reconstructors include TFP~\cite{zhu2019retina} and BSF~\cite{zhao2024bsf}. The calibration domain determines which reconstruction is used to meet the target PSNR. The same embedded stream then supplies all three bit-accuracy measurements. Bit ACC is reported in percent. PSNR in dB compares paired clean and marked reconstructions. The numbered columns are target PSNR values in dB in the calibration domain.}\label{tab:supp_tradeoff_core_en}\\
\toprule
\multicolumn{1}{@{\extracolsep{\fill}}c}{\textbf{Method}} & \multicolumn{1}{c}{\textbf{Cal. domain}} & \multicolumn{1}{c}{\textbf{Metric}} & \multicolumn{1}{c}{\textbf{28}} & \multicolumn{1}{c}{\textbf{30}} & \multicolumn{1}{c}{\textbf{32}} & \multicolumn{1}{c}{\textbf{34}} & \multicolumn{1}{c}{\textbf{36}} & \multicolumn{1}{c}{\textbf{38}} & \multicolumn{1}{c}{\textbf{40}} & \multicolumn{1}{c@{}}{\textbf{42}} \\
\midrule
\endfirsthead
\multicolumn{11}{c}{\textbf{\tablename\ \thetable\ (continued)}}\\
\toprule
\multicolumn{1}{@{\extracolsep{\fill}}c}{\textbf{Method}} & \multicolumn{1}{c}{\textbf{Cal. domain}} & \multicolumn{1}{c}{\textbf{Metric}} & \multicolumn{1}{c}{\textbf{28}} & \multicolumn{1}{c}{\textbf{30}} & \multicolumn{1}{c}{\textbf{32}} & \multicolumn{1}{c}{\textbf{34}} & \multicolumn{1}{c}{\textbf{36}} & \multicolumn{1}{c}{\textbf{38}} & \multicolumn{1}{c}{\textbf{40}} & \multicolumn{1}{c@{}}{\textbf{42}} \\
\midrule
\endhead
\midrule
\multicolumn{11}{r}{Continued on next page}\\
\endfoot
\bottomrule
\endlastfoot
HiDDeN~\cite{zhu2018hidden} & TFP~\cite{zhu2019retina} & Spike ACC\,\ensuremath{\uparrow} & 54.07 & 53.34 & 52.93 & 52.31 & 51.78 & 51.24 & 50.66 & 50.41 \\*
 &  & TFP ACC\,\ensuremath{\uparrow} & 56.25 & 55.38 & 54.62 & 54.05 & 53.33 & 52.68 & 52.25 & 51.72 \\*
 &  & BSF ACC\,\ensuremath{\uparrow} & 56.22 & 55.32 & 54.42 & 53.83 & 53.21 & 52.47 & 51.92 & 51.68 \\*
 &  & TFP PSNR\,\ensuremath{\uparrow} & 28.02 & 29.99 & 32.04 & 33.91 & 35.93 & 38.10 & 39.99 & 41.94 \\*
 &  & BSF PSNR\,\ensuremath{\uparrow} & 26.03 & 28.11 & 30.32 & 32.35 & 34.47 & 36.82 & 38.81 & 40.87 \\
\addlinespace[1pt]
HiDDeN~\cite{zhu2018hidden} & BSF~\cite{zhao2024bsf} & Spike ACC\,\ensuremath{\uparrow} & 53.43 & 52.99 & 52.41 & 51.92 & 51.33 & 50.88 & 50.58 & 50.34 \\*
 &  & TFP ACC\,\ensuremath{\uparrow} & 55.43 & 54.75 & 54.16 & 53.51 & 52.90 & 52.46 & 52.00 & 51.44 \\*
 &  & BSF ACC\,\ensuremath{\uparrow} & 55.29 & 54.33 & 53.92 & 53.31 & 52.60 & 52.06 & 51.83 & 51.45 \\*
 &  & TFP PSNR\,\ensuremath{\uparrow} & 29.87 & 31.77 & 33.55 & 35.43 & 37.40 & 39.26 & 40.91 & 42.90 \\*
 &  & BSF PSNR\,\ensuremath{\uparrow} & 27.99 & 30.03 & 31.95 & 33.94 & 36.06 & 38.06 & 39.90 & 41.92 \\
\addlinespace[1pt]
ADVISE~\cite{khant2026advise} & TFP & Spike ACC\,\ensuremath{\uparrow} & 73.39 & 66.90 & 62.27 & 58.94 & 56.42 & 54.80 & 53.55 & 52.67 \\*
 &  & TFP ACC\,\ensuremath{\uparrow} & 79.16 & 71.66 & 66.59 & 62.88 & 60.06 & 57.99 & 56.35 & 54.89 \\*
 &  & BSF ACC\,\ensuremath{\uparrow} & 77.97 & 70.39 & 65.64 & 61.71 & 59.19 & 57.22 & 55.87 & 54.57 \\*
 &  & TFP PSNR\,\ensuremath{\uparrow} & 27.99 & 30.03 & 31.99 & 33.98 & 35.99 & 37.98 & 39.90 & 42.04 \\*
 &  & BSF PSNR\,\ensuremath{\uparrow} & 26.40 & 28.65 & 30.88 & 33.20 & 35.55 & 37.88 & 40.11 & 42.60 \\
\addlinespace[1pt]
ADVISE~\cite{khant2026advise} & BSF & Spike ACC\,\ensuremath{\uparrow} & 68.21 & 63.87 & 60.64 & 58.10 & 56.09 & 54.77 & 53.61 & 52.89 \\*
 &  & TFP ACC\,\ensuremath{\uparrow} & 73.17 & 68.32 & 64.69 & 61.87 & 59.67 & 57.88 & 56.45 & 55.21 \\*
 &  & BSF ACC\,\ensuremath{\uparrow} & 72.20 & 67.51 & 63.65 & 60.86 & 58.82 & 57.16 & 55.93 & 54.85 \\*
 &  & TFP PSNR\,\ensuremath{\uparrow} & 29.54 & 31.25 & 32.96 & 34.63 & 36.34 & 38.11 & 39.76 & 41.56 \\*
 &  & BSF PSNR\,\ensuremath{\uparrow} & 28.09 & 30.03 & 32.00 & 33.96 & 35.96 & 38.03 & 39.95 & 42.03 \\
\addlinespace[1pt]
MBRS~\cite{jia2021mbrs} & TFP & Spike ACC\,\ensuremath{\uparrow} & 99.58 & 98.41 & 95.73 & 91.22 & 85.34 & 80.22 & 74.85 & 69.76 \\*
 &  & TFP ACC\,\ensuremath{\uparrow} & 99.67 & 98.69 & 96.59 & 92.65 & 88.03 & 83.29 & 77.91 & 74.10 \\*
 &  & BSF ACC\,\ensuremath{\uparrow} & 99.63 & 98.40 & 96.05 & 91.82 & 86.98 & 82.27 & 76.83 & 73.38 \\*
 &  & TFP PSNR\,\ensuremath{\uparrow} & 28.03 & 30.02 & 31.90 & 34.00 & 36.09 & 37.91 & 40.07 & 41.97 \\*
 &  & BSF PSNR\,\ensuremath{\uparrow} & 27.50 & 29.37 & 31.17 & 33.17 & 35.23 & 36.98 & 39.11 & 40.87 \\
\addlinespace[1pt]
MBRS~\cite{jia2021mbrs} & BSF & Spike ACC\,\ensuremath{\uparrow} & 99.33 & 97.72 & 94.07 & 89.03 & 82.82 & 77.52 & 72.15 & 68.21 \\*
 &  & TFP ACC\,\ensuremath{\uparrow} & 99.41 & 98.23 & 95.05 & 91.01 & 85.76 & 80.75 & 75.96 & 72.68 \\*
 &  & BSF ACC\,\ensuremath{\uparrow} & 99.32 & 97.85 & 94.41 & 89.88 & 84.59 & 79.80 & 75.05 & 72.18 \\*
 &  & TFP PSNR\,\ensuremath{\uparrow} & 28.66 & 30.59 & 32.74 & 34.79 & 36.97 & 38.93 & 40.95 & 42.88 \\*
 &  & BSF PSNR\,\ensuremath{\uparrow} & 28.09 & 29.93 & 31.96 & 33.94 & 36.08 & 37.97 & 39.99 & 42.03 \\
\addlinespace[1pt]
CIN~\cite{ma2022cin} & TFP & Spike ACC\,\ensuremath{\uparrow} & 99.43 & 97.04 & 91.91 & 84.03 & 77.62 & 71.44 & 65.83 & 61.10 \\*
 &  & TFP ACC\,\ensuremath{\uparrow} & 99.94 & 99.55 & 97.61 & 93.38 & 88.20 & 82.18 & 75.80 & 69.48 \\*
 &  & BSF ACC\,\ensuremath{\uparrow} & 99.53 & 98.36 & 95.30 & 90.79 & 85.20 & 78.53 & 72.45 & 66.33 \\*
 &  & TFP PSNR\,\ensuremath{\uparrow} & 27.90 & 30.06 & 32.01 & 34.00 & 35.96 & 38.04 & 40.01 & 42.00 \\*
 &  & BSF PSNR\,\ensuremath{\uparrow} & 25.07 & 27.65 & 29.98 & 32.34 & 34.72 & 37.23 & 39.65 & 42.02 \\
\addlinespace[1pt]
CIN~\cite{ma2022cin} & BSF & Spike ACC\,\ensuremath{\uparrow} & 96.45 & 91.91 & 85.38 & 79.49 & 74.46 & 69.24 & 65.15 & 61.10 \\*
 &  & TFP ACC\,\ensuremath{\uparrow} & 99.35 & 97.61 & 94.07 & 89.88 & 85.28 & 80.10 & 74.83 & 69.48 \\*
 &  & BSF ACC\,\ensuremath{\uparrow} & 98.00 & 95.30 & 91.48 & 87.09 & 81.86 & 76.67 & 71.39 & 66.33 \\*
 &  & TFP PSNR\,\ensuremath{\uparrow} & 30.42 & 32.01 & 33.72 & 35.37 & 36.99 & 38.69 & 40.32 & 42.00 \\*
 &  & BSF PSNR\,\ensuremath{\uparrow} & 28.07 & 29.98 & 32.00 & 33.99 & 35.97 & 38.03 & 40.02 & 42.02 \\
\addlinespace[1pt]
PixelSeal~\cite{soucek2025pixelseal} & TFP & Spike ACC\,\ensuremath{\uparrow} & 94.90 & 88.82 & 81.40 & 74.04 & 67.04 & 61.98 & 57.21 & 54.07 \\*
 &  & TFP ACC\,\ensuremath{\uparrow} & 91.54 & 82.29 & 72.51 & 64.76 & 58.93 & 55.38 & 52.60 & 50.98 \\*
 &  & BSF ACC\,\ensuremath{\uparrow} & 89.51 & 81.46 & 72.37 & 64.55 & 58.87 & 55.86 & 53.14 & 51.67 \\*
 &  & TFP PSNR\,\ensuremath{\uparrow} & 27.94 & 29.92 & 32.08 & 34.07 & 36.05 & 37.93 & 39.93 & 41.94 \\*
 &  & BSF PSNR\,\ensuremath{\uparrow} & 25.03 & 26.79 & 28.74 & 30.59 & 32.48 & 34.02 & 36.18 & 38.01 \\
\addlinespace[1pt]
PixelSeal~\cite{soucek2025pixelseal} & BSF & Spike ACC\,\ensuremath{\uparrow} & 84.07 & 76.16 & 69.05 & 61.98 & 57.52 & 54.07 & 51.86 & 51.05 \\*
 &  & TFP ACC\,\ensuremath{\uparrow} & 76.03 & 66.82 & 60.19 & 55.38 & 52.80 & 50.98 & 50.03 & 49.55 \\*
 &  & BSF ACC\,\ensuremath{\uparrow} & 75.41 & 66.90 & 60.38 & 55.86 & 53.31 & 51.67 & 50.68 & 50.13 \\*
 &  & TFP PSNR\,\ensuremath{\uparrow} & 31.29 & 33.48 & 35.54 & 37.93 & 39.77 & 41.94 & 43.98 & 45.17 \\*
 &  & BSF PSNR\,\ensuremath{\uparrow} & 28.01 & 30.03 & 31.94 & 34.02 & 35.93 & 38.01 & 40.04 & 42.01 \\
\addlinespace[1pt]
MaskWM~\cite{hu2025mask} & TFP & Spike ACC\,\ensuremath{\uparrow} & 97.63 & 95.36 & 92.14 & 88.75 & 84.78 & 81.23 & 78.26 & 75.83 \\*
 &  & TFP ACC\,\ensuremath{\uparrow} & 96.76 & 94.44 & 91.30 & 87.40 & 83.34 & 79.35 & 75.86 & 73.18 \\*
 &  & BSF ACC\,\ensuremath{\uparrow} & 95.60 & 93.23 & 89.70 & 85.56 & 80.50 & 77.03 & 73.63 & 70.82 \\*
 &  & TFP PSNR\,\ensuremath{\uparrow} & 28.02 & 29.94 & 32.00 & 34.06 & 35.96 & 38.09 & 39.99 & 42.09 \\*
 &  & BSF PSNR\,\ensuremath{\uparrow} & 27.74 & 29.63 & 31.67 & 33.72 & 35.63 & 37.82 & 39.44 & 41.59 \\
\addlinespace[1pt]
MaskWM~\cite{hu2025mask} & BSF & Spike ACC\,\ensuremath{\uparrow} & 97.27 & 95.00 & 91.40 & 88.45 & 83.96 & 80.82 & 77.16 & 75.15 \\*
 &  & TFP ACC\,\ensuremath{\uparrow} & 96.51 & 93.89 & 90.69 & 86.98 & 82.51 & 78.87 & 74.96 & 72.46 \\*
 &  & BSF ACC\,\ensuremath{\uparrow} & 95.23 & 92.69 & 88.97 & 85.36 & 80.07 & 76.47 & 72.66 & 70.12 \\*
 &  & TFP PSNR\,\ensuremath{\uparrow} & 28.27 & 30.30 & 32.33 & 34.25 & 36.40 & 38.33 & 40.63 & 42.68 \\*
 &  & BSF PSNR\,\ensuremath{\uparrow} & 27.98 & 29.99 & 32.00 & 33.92 & 36.05 & 38.05 & 40.09 & 42.08 \\
\addlinespace[1pt]
Meta-FC~\cite{li2026metafc} & TFP & Spike ACC\,\ensuremath{\uparrow} & 99.94 & 99.72 & 99.05 & 97.82 & 95.06 & 90.57 & 84.86 & 78.52 \\*
 &  & TFP ACC\,\ensuremath{\uparrow} & 99.97 & 99.95 & 99.74 & 99.14 & 97.58 & 94.61 & 89.89 & 84.17 \\*
 &  & BSF ACC\,\ensuremath{\uparrow} & 99.83 & 99.62 & 99.22 & 98.04 & 95.65 & 91.98 & 87.18 & 81.62 \\*
 &  & TFP PSNR\,\ensuremath{\uparrow} & 28.04 & 30.00 & 32.03 & 33.91 & 36.00 & 38.02 & 40.06 & 42.08 \\*
 &  & BSF PSNR\,\ensuremath{\uparrow} & 26.05 & 28.46 & 31.15 & 33.65 & 36.21 & 38.58 & 40.84 & 43.08 \\
\addlinespace[1pt]
Meta-FC~\cite{li2026metafc} & BSF & Spike ACC\,\ensuremath{\uparrow} & 99.77 & 99.49 & 98.81 & 97.64 & 95.41 & 91.85 & 86.83 & 81.88 \\*
 &  & TFP ACC\,\ensuremath{\uparrow} & 99.96 & 99.87 & 99.59 & 99.04 & 97.77 & 95.57 & 91.73 & 87.16 \\*
 &  & BSF ACC\,\ensuremath{\uparrow} & 99.70 & 99.49 & 98.90 & 97.84 & 96.02 & 93.23 & 88.92 & 84.19 \\*
 &  & TFP PSNR\,\ensuremath{\uparrow} & 29.63 & 31.18 & 32.67 & 34.13 & 35.79 & 37.48 & 39.35 & 41.07 \\*
 &  & BSF PSNR\,\ensuremath{\uparrow} & 27.99 & 30.00 & 32.03 & 33.93 & 35.97 & 37.98 & 40.06 & 41.97 \\
\addlinespace[1pt]
\supphighlightrow SafeSpike (Ours) & TFP & Spike ACC\,\ensuremath{\uparrow} & 99.95 & 99.92 & 99.90 & 99.86 & 99.76 & 99.40 & 98.51 & 96.41 \\*
\supphighlightrow  &  & TFP ACC\,\ensuremath{\uparrow} & 99.98 & 99.96 & 99.95 & 99.90 & 99.75 & 99.28 & 98.03 & 95.56 \\*
\supphighlightrow  &  & BSF ACC\,\ensuremath{\uparrow} & 99.86 & 99.83 & 99.83 & 99.78 & 99.66 & 99.43 & 98.65 & 96.63 \\*
\supphighlightrow  &  & TFP PSNR\,\ensuremath{\uparrow} & 28.05 & 30.01 & 31.92 & 34.02 & 35.99 & 38.07 & 40.09 & 42.08 \\*
\supphighlightrow  &  & BSF PSNR\,\ensuremath{\uparrow} & 26.89 & 28.81 & 30.89 & 33.31 & 35.66 & 38.19 & 40.58 & 42.85 \\
\addlinespace[1pt]
\supphighlightrow SafeSpike (Ours) & BSF & Spike ACC\,\ensuremath{\uparrow} & 99.94 & 99.90 & 99.88 & 99.87 & 99.76 & 99.40 & 98.72 & 97.22 \\*
\supphighlightrow  &  & TFP ACC\,\ensuremath{\uparrow} & 99.97 & 99.96 & 99.93 & 99.87 & 99.72 & 99.36 & 98.41 & 96.60 \\*
\supphighlightrow  &  & BSF ACC\,\ensuremath{\uparrow} & 99.87 & 99.85 & 99.79 & 99.77 & 99.69 & 99.42 & 98.87 & 97.56 \\*
\supphighlightrow  &  & TFP PSNR\,\ensuremath{\uparrow} & 29.17 & 31.11 & 32.86 & 34.65 & 36.23 & 37.85 & 39.64 & 41.42 \\*
\supphighlightrow  &  & BSF PSNR\,\ensuremath{\uparrow} & 27.96 & 30.00 & 31.96 & 34.05 & 35.95 & 37.92 & 40.07 & 42.08 \\
\end{longtable}
}
{
\small
\setlength{\tabcolsep}{2pt}
\renewcommand{\arraystretch}{0.90}
\begin{longtable}{@{\extracolsep{\fill}}lllrrrrrrrr@{}}
\caption{\textbf{Measure fidelity and spike edits across operating points.} Supplementary quality and pulse-edit metrics for the same 128 measured operating points. Reconstructors include TFP~\cite{zhu2019retina} and BSF~\cite{zhao2024bsf}. SSIM is structural similarity and LPIPS is learned perceptual image patch similarity, both measured against a matched clean reconstruction. Pulse edits are the percentage of binary spike values changed by embedding. The numbered columns are target PSNR values in dB in the calibration domain.}\label{tab:supp_tradeoff_quality_en}\\
\toprule
\multicolumn{1}{@{\extracolsep{\fill}}c}{\textbf{Method}} & \multicolumn{1}{c}{\textbf{Cal. domain}} & \multicolumn{1}{c}{\textbf{Metric}} & \multicolumn{1}{c}{\textbf{28}} & \multicolumn{1}{c}{\textbf{30}} & \multicolumn{1}{c}{\textbf{32}} & \multicolumn{1}{c}{\textbf{34}} & \multicolumn{1}{c}{\textbf{36}} & \multicolumn{1}{c}{\textbf{38}} & \multicolumn{1}{c}{\textbf{40}} & \multicolumn{1}{c@{}}{\textbf{42}} \\
\midrule
\endfirsthead
\multicolumn{11}{c}{\textbf{\tablename\ \thetable\ (continued)}}\\
\toprule
\multicolumn{1}{@{\extracolsep{\fill}}c}{\textbf{Method}} & \multicolumn{1}{c}{\textbf{Cal. domain}} & \multicolumn{1}{c}{\textbf{Metric}} & \multicolumn{1}{c}{\textbf{28}} & \multicolumn{1}{c}{\textbf{30}} & \multicolumn{1}{c}{\textbf{32}} & \multicolumn{1}{c}{\textbf{34}} & \multicolumn{1}{c}{\textbf{36}} & \multicolumn{1}{c}{\textbf{38}} & \multicolumn{1}{c}{\textbf{40}} & \multicolumn{1}{c@{}}{\textbf{42}} \\
\midrule
\endhead
\midrule
\multicolumn{11}{r}{Continued on next page}\\
\endfoot
\bottomrule
\endlastfoot
HiDDeN~\cite{zhu2018hidden} & TFP~\cite{zhu2019retina} & TFP SSIM\,\ensuremath{\uparrow} & 0.7965 & 0.8396 & 0.8736 & 0.8976 & 0.9170 & 0.9333 & 0.9446 & 0.9535 \\*
 &  & BSF SSIM\,\ensuremath{\uparrow} & 0.7281 & 0.7831 & 0.8294 & 0.8625 & 0.8890 & 0.9114 & 0.9277 & 0.9403 \\*
 &  & TFP LPIPS\,\ensuremath{\downarrow} & 0.1705 & 0.1319 & 0.1023 & 0.0821 & 0.0661 & 0.0530 & 0.0439 & 0.0367 \\*
 &  & BSF LPIPS\,\ensuremath{\downarrow} & 0.3444 & 0.2853 & 0.2297 & 0.1874 & 0.1531 & 0.1234 & 0.1022 & 0.0859 \\*
 &  & Pulse edits\,\ensuremath{\downarrow} & 1.207 & 0.862 & 0.625 & 0.475 & 0.362 & 0.271 & 0.211 & 0.169 \\
\addlinespace[1pt]
HiDDeN~\cite{zhu2018hidden} & BSF~\cite{zhao2024bsf} & TFP SSIM\,\ensuremath{\uparrow} & 0.8373 & 0.8695 & 0.8933 & 0.9128 & 0.9284 & 0.9406 & 0.9492 & 0.9572 \\*
 &  & BSF SSIM\,\ensuremath{\uparrow} & 0.7800 & 0.8238 & 0.8566 & 0.8832 & 0.9046 & 0.9218 & 0.9343 & 0.9456 \\*
 &  & TFP LPIPS\,\ensuremath{\downarrow} & 0.1340 & 0.1058 & 0.0857 & 0.0695 & 0.0569 & 0.0471 & 0.0401 & 0.0336 \\*
 &  & BSF LPIPS\,\ensuremath{\downarrow} & 0.2886 & 0.2364 & 0.1946 & 0.1606 & 0.1323 & 0.1102 & 0.0937 & 0.0789 \\*
 &  & Pulse edits\,\ensuremath{\downarrow} & 0.879 & 0.652 & 0.501 & 0.386 & 0.297 & 0.231 & 0.189 & 0.152 \\
\addlinespace[1pt]
ADVISE~\cite{khant2026advise} & TFP & TFP SSIM\,\ensuremath{\uparrow} & 0.7459 & 0.8140 & 0.8641 & 0.9023 & 0.9303 & 0.9502 & 0.9642 & 0.9752 \\*
 &  & BSF SSIM\,\ensuremath{\uparrow} & 0.6628 & 0.7468 & 0.8167 & 0.8736 & 0.9150 & 0.9431 & 0.9615 & 0.9752 \\*
 &  & TFP LPIPS\,\ensuremath{\downarrow} & 0.2759 & 0.2014 & 0.1427 & 0.0973 & 0.0648 & 0.0427 & 0.0280 & 0.0171 \\*
 &  & BSF LPIPS\,\ensuremath{\downarrow} & 0.4139 & 0.3287 & 0.2543 & 0.1912 & 0.1388 & 0.0980 & 0.0691 & 0.0457 \\*
 &  & Pulse edits\,\ensuremath{\downarrow} & 0.803 & 0.555 & 0.390 & 0.273 & 0.190 & 0.133 & 0.094 & 0.064 \\
\addlinespace[1pt]
ADVISE~\cite{khant2026advise} & BSF & TFP SSIM\,\ensuremath{\uparrow} & 0.7990 & 0.8468 & 0.8841 & 0.9123 & 0.9343 & 0.9513 & 0.9633 & 0.9730 \\*
 &  & BSF SSIM\,\ensuremath{\uparrow} & 0.7270 & 0.7917 & 0.8463 & 0.8887 & 0.9209 & 0.9446 & 0.9604 & 0.9726 \\*
 &  & TFP LPIPS\,\ensuremath{\downarrow} & 0.2183 & 0.1632 & 0.1188 & 0.0855 & 0.0602 & 0.0415 & 0.0289 & 0.0191 \\*
 &  & BSF LPIPS\,\ensuremath{\downarrow} & 0.3494 & 0.2815 & 0.2221 & 0.1728 & 0.1306 & 0.0957 & 0.0710 & 0.0505 \\*
 &  & Pulse edits\,\ensuremath{\downarrow} & 0.607 & 0.446 & 0.328 & 0.243 & 0.179 & 0.130 & 0.097 & 0.070 \\
\addlinespace[1pt]
MBRS~\cite{jia2021mbrs} & TFP & TFP SSIM\,\ensuremath{\uparrow} & 0.8614 & 0.9073 & 0.9369 & 0.9590 & 0.9732 & 0.9811 & 0.9875 & 0.9909 \\*
 &  & BSF SSIM\,\ensuremath{\uparrow} & 0.8324 & 0.8856 & 0.9210 & 0.9480 & 0.9657 & 0.9758 & 0.9839 & 0.9884 \\*
 &  & TFP LPIPS\,\ensuremath{\downarrow} & 0.2284 & 0.1836 & 0.1459 & 0.1090 & 0.0780 & 0.0567 & 0.0383 & 0.0276 \\*
 &  & BSF LPIPS\,\ensuremath{\downarrow} & 0.3267 & 0.2537 & 0.1984 & 0.1500 & 0.1111 & 0.0849 & 0.0610 & 0.0457 \\*
 &  & Pulse edits\,\ensuremath{\downarrow} & 0.280 & 0.177 & 0.115 & 0.072 & 0.046 & 0.031 & 0.020 & 0.015 \\
\addlinespace[1pt]
MBRS~\cite{jia2021mbrs} & BSF & TFP SSIM\,\ensuremath{\uparrow} & 0.8777 & 0.9175 & 0.9469 & 0.9652 & 0.9774 & 0.9845 & 0.9893 & 0.9920 \\*
 &  & BSF SSIM\,\ensuremath{\uparrow} & 0.8509 & 0.8980 & 0.9333 & 0.9555 & 0.9712 & 0.9801 & 0.9863 & 0.9898 \\*
 &  & TFP LPIPS\,\ensuremath{\downarrow} & 0.2138 & 0.1718 & 0.1305 & 0.0963 & 0.0672 & 0.0471 & 0.0326 & 0.0243 \\*
 &  & BSF LPIPS\,\ensuremath{\downarrow} & 0.3025 & 0.2356 & 0.1774 & 0.1342 & 0.0974 & 0.0729 & 0.0530 & 0.0409 \\*
 &  & Pulse edits\,\ensuremath{\downarrow} & 0.242 & 0.155 & 0.095 & 0.060 & 0.038 & 0.025 & 0.017 & 0.013 \\
\addlinespace[1pt]
CIN~\cite{ma2022cin} & TFP & TFP SSIM\,\ensuremath{\uparrow} & 0.7478 & 0.8173 & 0.8679 & 0.9072 & 0.9361 & 0.9585 & 0.9731 & 0.9824 \\*
 &  & BSF SSIM\,\ensuremath{\uparrow} & 0.6265 & 0.7245 & 0.8020 & 0.8637 & 0.9098 & 0.9445 & 0.9667 & 0.9796 \\*
 &  & TFP LPIPS\,\ensuremath{\downarrow} & 0.1932 & 0.1344 & 0.0940 & 0.0625 & 0.0403 & 0.0242 & 0.0147 & 0.0089 \\*
 &  & BSF LPIPS\,\ensuremath{\downarrow} & 0.4407 & 0.3423 & 0.2653 & 0.2033 & 0.1519 & 0.1080 & 0.0735 & 0.0494 \\*
 &  & Pulse edits\,\ensuremath{\downarrow} & 0.886 & 0.570 & 0.372 & 0.241 & 0.159 & 0.103 & 0.068 & 0.045 \\
\addlinespace[1pt]
CIN~\cite{ma2022cin} & BSF & TFP SSIM\,\ensuremath{\uparrow} & 0.8275 & 0.8679 & 0.9023 & 0.9283 & 0.9482 & 0.9640 & 0.9748 & 0.9824 \\*
 &  & BSF SSIM\,\ensuremath{\uparrow} & 0.7397 & 0.8020 & 0.8559 & 0.8973 & 0.9288 & 0.9529 & 0.9692 & 0.9796 \\*
 &  & TFP LPIPS\,\ensuremath{\downarrow} & 0.1264 & 0.0940 & 0.0664 & 0.0461 & 0.0314 & 0.0205 & 0.0136 & 0.0089 \\*
 &  & BSF LPIPS\,\ensuremath{\downarrow} & 0.3276 & 0.2653 & 0.2111 & 0.1665 & 0.1287 & 0.0957 & 0.0690 & 0.0494 \\*
 &  & Pulse edits\,\ensuremath{\downarrow} & 0.528 & 0.372 & 0.256 & 0.180 & 0.128 & 0.090 & 0.064 & 0.045 \\
\addlinespace[1pt]
PixelSeal~\cite{soucek2025pixelseal} & TFP & TFP SSIM\,\ensuremath{\uparrow} & 0.8475 & 0.8758 & 0.8970 & 0.9116 & 0.9225 & 0.9289 & 0.9345 & 0.9387 \\*
 &  & BSF SSIM\,\ensuremath{\uparrow} & 0.7954 & 0.8287 & 0.8552 & 0.8754 & 0.8909 & 0.9003 & 0.9089 & 0.9151 \\*
 &  & TFP LPIPS\,\ensuremath{\downarrow} & 0.2026 & 0.1545 & 0.1206 & 0.0992 & 0.0843 & 0.0756 & 0.0686 & 0.0635 \\*
 &  & BSF LPIPS\,\ensuremath{\downarrow} & 0.3449 & 0.2909 & 0.2478 & 0.2142 & 0.1887 & 0.1727 & 0.1585 & 0.1477 \\*
 &  & Pulse edits\,\ensuremath{\downarrow} & 5.954 & 4.734 & 3.782 & 3.053 & 2.484 & 2.129 & 1.816 & 1.590 \\
\addlinespace[1pt]
PixelSeal~\cite{soucek2025pixelseal} & BSF & TFP SSIM\,\ensuremath{\uparrow} & 0.8898 & 0.9077 & 0.9200 & 0.9289 & 0.9341 & 0.9387 & 0.9422 & 0.9441 \\*
 &  & BSF SSIM\,\ensuremath{\uparrow} & 0.8458 & 0.8699 & 0.8871 & 0.9003 & 0.9083 & 0.9151 & 0.9198 & 0.9224 \\*
 &  & TFP LPIPS\,\ensuremath{\downarrow} & 0.1320 & 0.1047 & 0.0878 & 0.0756 & 0.0691 & 0.0635 & 0.0596 & 0.0577 \\*
 &  & BSF LPIPS\,\ensuremath{\downarrow} & 0.2625 & 0.2234 & 0.1953 & 0.1727 & 0.1596 & 0.1477 & 0.1395 & 0.1350 \\*
 &  & Pulse edits\,\ensuremath{\downarrow} & 4.114 & 3.253 & 2.620 & 2.129 & 1.836 & 1.590 & 1.427 & 1.343 \\
\addlinespace[1pt]
MaskWM~\cite{hu2025mask} & TFP & TFP SSIM\,\ensuremath{\uparrow} & 0.9224 & 0.9449 & 0.9621 & 0.9739 & 0.9816 & 0.9866 & 0.9897 & 0.9916 \\*
 &  & BSF SSIM\,\ensuremath{\uparrow} & 0.9126 & 0.9373 & 0.9565 & 0.9695 & 0.9782 & 0.9841 & 0.9878 & 0.9901 \\*
 &  & TFP LPIPS\,\ensuremath{\downarrow} & 0.3189 & 0.2625 & 0.2055 & 0.1542 & 0.1159 & 0.0871 & 0.0681 & 0.0561 \\*
 &  & BSF LPIPS\,\ensuremath{\downarrow} & 0.2537 & 0.2093 & 0.1649 & 0.1268 & 0.0987 & 0.0779 & 0.0627 & 0.0523 \\*
 &  & Pulse edits\,\ensuremath{\downarrow} & 0.296 & 0.200 & 0.133 & 0.090 & 0.063 & 0.046 & 0.035 & 0.029 \\
\addlinespace[1pt]
MaskWM~\cite{hu2025mask} & BSF & TFP SSIM\,\ensuremath{\uparrow} & 0.9257 & 0.9484 & 0.9643 & 0.9748 & 0.9828 & 0.9871 & 0.9905 & 0.9921 \\*
 &  & BSF SSIM\,\ensuremath{\uparrow} & 0.9161 & 0.9413 & 0.9588 & 0.9704 & 0.9797 & 0.9847 & 0.9887 & 0.9907 \\*
 &  & TFP LPIPS\,\ensuremath{\downarrow} & 0.3115 & 0.2519 & 0.1968 & 0.1502 & 0.1091 & 0.0841 & 0.0635 & 0.0532 \\*
 &  & BSF LPIPS\,\ensuremath{\downarrow} & 0.2484 & 0.2008 & 0.1585 & 0.1239 & 0.0935 & 0.0755 & 0.0591 & 0.0503 \\*
 &  & Pulse edits\,\ensuremath{\downarrow} & 0.281 & 0.186 & 0.125 & 0.087 & 0.059 & 0.044 & 0.033 & 0.027 \\
\addlinespace[1pt]
Meta-FC~\cite{li2026metafc} & TFP & TFP SSIM\,\ensuremath{\uparrow} & 0.8013 & 0.8584 & 0.9027 & 0.9315 & 0.9534 & 0.9680 & 0.9779 & 0.9843 \\*
 &  & BSF SSIM\,\ensuremath{\uparrow} & 0.7318 & 0.8115 & 0.8796 & 0.9220 & 0.9496 & 0.9670 & 0.9782 & 0.9854 \\*
 &  & TFP LPIPS\,\ensuremath{\downarrow} & 0.2921 & 0.2271 & 0.1656 & 0.1203 & 0.0826 & 0.0557 & 0.0350 & 0.0211 \\*
 &  & BSF LPIPS\,\ensuremath{\downarrow} & 0.4026 & 0.3147 & 0.2259 & 0.1575 & 0.1100 & 0.0786 & 0.0567 & 0.0400 \\*
 &  & Pulse edits\,\ensuremath{\downarrow} & 0.520 & 0.357 & 0.234 & 0.154 & 0.100 & 0.067 & 0.046 & 0.033 \\
\addlinespace[1pt]
Meta-FC~\cite{li2026metafc} & BSF & TFP SSIM\,\ensuremath{\uparrow} & 0.8486 & 0.8860 & 0.9139 & 0.9342 & 0.9516 & 0.9647 & 0.9749 & 0.9815 \\*
 &  & BSF SSIM\,\ensuremath{\uparrow} & 0.7972 & 0.8536 & 0.8967 & 0.9255 & 0.9474 & 0.9631 & 0.9749 & 0.9822 \\*
 &  & TFP LPIPS\,\ensuremath{\downarrow} & 0.2391 & 0.1900 & 0.1485 & 0.1158 & 0.0859 & 0.0622 & 0.0415 & 0.0273 \\*
 &  & BSF LPIPS\,\ensuremath{\downarrow} & 0.3313 & 0.2628 & 0.1991 & 0.1511 & 0.1136 & 0.0857 & 0.0637 & 0.0478 \\*
 &  & Pulse edits\,\ensuremath{\downarrow} & 0.385 & 0.280 & 0.203 & 0.147 & 0.104 & 0.074 & 0.052 & 0.038 \\
\addlinespace[1pt]
\supphighlightrow SafeSpike (Ours) & TFP & TFP SSIM\,\ensuremath{\uparrow} & 0.7879 & 0.8373 & 0.8778 & 0.9134 & 0.9390 & 0.9587 & 0.9721 & 0.9810 \\*
\supphighlightrow  &  & BSF SSIM\,\ensuremath{\uparrow} & 0.7390 & 0.7948 & 0.8445 & 0.8907 & 0.9254 & 0.9524 & 0.9700 & 0.9810 \\*
\supphighlightrow  &  & TFP LPIPS\,\ensuremath{\downarrow} & 0.1105 & 0.0789 & 0.0562 & 0.0386 & 0.0266 & 0.0172 & 0.0111 & 0.0072 \\*
\supphighlightrow  &  & BSF LPIPS\,\ensuremath{\downarrow} & 0.3107 & 0.2586 & 0.2069 & 0.1549 & 0.1131 & 0.0770 & 0.0510 & 0.0341 \\*
\supphighlightrow  &  & Pulse edits\,\ensuremath{\downarrow} & 0.464 & 0.349 & 0.260 & 0.185 & 0.132 & 0.091 & 0.063 & 0.044 \\
\addlinespace[1pt]
\supphighlightrow SafeSpike (Ours) & BSF & TFP SSIM\,\ensuremath{\uparrow} & 0.8173 & 0.8615 & 0.8948 & 0.9224 & 0.9416 & 0.9569 & 0.9695 & 0.9784 \\*
\supphighlightrow  &  & BSF SSIM\,\ensuremath{\uparrow} & 0.7717 & 0.8243 & 0.8662 & 0.9028 & 0.9290 & 0.9500 & 0.9668 & 0.9778 \\*
\supphighlightrow  &  & TFP LPIPS\,\ensuremath{\downarrow} & 0.0913 & 0.0651 & 0.0476 & 0.0344 & 0.0254 & 0.0181 & 0.0123 & 0.0083 \\*
\supphighlightrow  &  & BSF LPIPS\,\ensuremath{\downarrow} & 0.2812 & 0.2283 & 0.1836 & 0.1406 & 0.1084 & 0.0805 & 0.0561 & 0.0391 \\*
\supphighlightrow  &  & Pulse edits\,\ensuremath{\downarrow} & 0.394 & 0.295 & 0.224 & 0.167 & 0.127 & 0.095 & 0.068 & 0.049 \\
\end{longtable}
}
\Needspace{16\baselineskip}
\subsection{Real recordings and aligned reconstruction}
Tables~\ref{tab:supp_pku_quality_en} and~\ref{tab:supp_pku_acc_en} report fidelity and recovery for each recording. For Office, BSF achieves 47.40\,dB PSNR and 92.15\% watermark bit accuracy. Tables~\ref{tab:supp_recon_quality_en} and~\ref{tab:supp_tfp_multi_en} separate common-center fidelity from multi-window TFP recovery. For the latter, TFP normalization gives slightly higher ACC at both operating points.

\noindent\begin{minipage}{\linewidth}
{
\centering\footnotesize
\setlength{\tabcolsep}{1pt}
\captionof{table}{\textbf{Measure watermark-induced distortion for each real recording.} PKU recording-level watermark-induced quality difference, averaged over five messages and 32 windows per message. Reconstructors include TFP~\cite{zhu2019retina} and BSF~\cite{zhao2024bsf}. Each score compares the marked reconstruction with the clean reconstruction from the same method and temporal window. PSNR is peak signal-to-noise ratio in dB, SSIM is structural similarity, and LPIPS is learned perceptual image patch similarity.}\label{tab:supp_pku_quality_en}
\begin{tabular*}{\linewidth}{@{\extracolsep{\fill}}llrrrrrr@{}}
\toprule
\multicolumn{1}{@{\extracolsep{\fill}}c}{\multirow{2}{*}{Recording}} &
\multicolumn{1}{c}{\multirow{2}{*}{Speed}} &
\multicolumn{3}{c}{TFP~\cite{zhu2019retina}} &
\multicolumn{3}{c@{}}{BSF~\cite{zhao2024bsf}} \\
\cmidrule(lr){3-5}\cmidrule(l){6-8}
 & & \multicolumn{1}{c}{\textbf{PSNR}\,\ensuremath{\uparrow}}
 & \multicolumn{1}{c}{\textbf{SSIM}\,\ensuremath{\uparrow}}
 & \multicolumn{1}{c}{\textbf{LPIPS}\,\ensuremath{\downarrow}}
 & \multicolumn{1}{c}{\textbf{PSNR}\,\ensuremath{\uparrow}}
 & \multicolumn{1}{c}{\textbf{SSIM}\,\ensuremath{\uparrow}}
 & \multicolumn{1}{c@{}}{\textbf{LPIPS}\,\ensuremath{\downarrow}} \\
\midrule
Car & High & 37.76 & 0.9474 & 0.0337 & 37.07 & 0.9292 & 0.0666 \\
Flower & Normal & 41.14 & 0.9753 & 0.0146 & 41.70 & 0.9684 & 0.0202 \\
Gallery & Normal & 41.07 & 0.9632 & 0.0134 & 42.29 & 0.9541 & 0.0662 \\
Lake & Normal & 40.84 & 0.9660 & 0.0132 & 42.09 & 0.9592 & 0.0507 \\
Office & Normal & 44.14 & 0.9820 & 0.0056 & 47.40 & 0.9864 & 0.0066 \\
Rotation 1 & High & 41.72 & 0.9731 & 0.0072 & 43.01 & 0.9730 & 0.0188 \\
Rotation 2 & High & 41.36 & 0.9804 & 0.0045 & 42.79 & 0.9872 & 0.0040 \\
Train & High & 39.53 & 0.9563 & 0.0216 & 40.74 & 0.9509 & 0.0640 \\
\bottomrule
\end{tabular*}
}

\end{minipage}\par
\medskip
\noindent\begin{minipage}{\linewidth}
{
\centering\footnotesize
\setlength{\tabcolsep}{2pt}
\captionof{table}{\textbf{Measure watermark recovery for each real recording.} PKU recording-level mean over five messages and 32 windows per message. All metrics are percentages. Reconstructors include TFP~\cite{zhu2019retina} and BSF~\cite{zhao2024bsf}. Spike denotes direct extraction. TFP and BSF denote extraction from reconstructed images. Pulse edits are the percentage of changed binary spike values.}\label{tab:supp_pku_acc_en}
\begin{tabular*}{\linewidth}{@{\extracolsep{\fill}}llrrrr@{}}
\toprule
\multicolumn{1}{@{\extracolsep{\fill}}c}{\textbf{Recording}} & \multicolumn{1}{c}{\textbf{Speed}} & \multicolumn{1}{c}{\textbf{Spike ACC\,\ensuremath{\uparrow}}} & \multicolumn{1}{c}{\textbf{TFP~\cite{zhu2019retina} ACC\,\ensuremath{\uparrow}}} & \multicolumn{1}{c}{\textbf{BSF~\cite{zhao2024bsf} ACC\,\ensuremath{\uparrow}}} & \multicolumn{1}{c@{}}{\textbf{Pulse edits\,\ensuremath{\downarrow}}} \\
\midrule
Car & High-speed & 95.54 & 94.35 & 95.23 & 0.237 \\
Flower & Normal-speed & 98.15 & 97.79 & 99.79 & 0.046 \\
Gallery & Normal-speed & 99.77 & 99.81 & 100.00 & 0.056 \\
Lake & Normal-speed & 99.52 & 99.48 & 99.98 & 0.057 \\
Office & Normal-speed & 90.56 & 91.23 & 92.15 & 0.028 \\
Rotation 1 & High-speed & 97.85 & 98.62 & 99.33 & 0.048 \\
Rotation 2 & High-speed & 98.25 & 98.54 & 94.81 & 0.046 \\
Train & High-speed & 98.87 & 98.90 & 98.29 & 0.188 \\
\bottomrule
\end{tabular*}
}

\end{minipage}\par
\medskip
\noindent\begin{minipage}{\linewidth}
{
\centering\footnotesize
\setlength{\tabcolsep}{2pt}
\captionof{table}{\textbf{Compare fidelity across reconstructors at the same temporal center.} Same-centre watermarked-to-clean quality by reconstructor on the 288-source validation split. Reconstructors include TFP~\cite{zhu2019retina}, BSF~\cite{zhao2024bsf}, TFI~\cite{zhu2019retina}, Spk2ImgNet~\cite{zhao2021spk2imgnet}, and WGSE~\cite{zhang2023wgse}. Calibration identifies the reconstruction domain used to select embedding strength. Each reconstructor uses one common center per source. SSIM measures structural similarity, and LPIPS measures learned perceptual distance.}\label{tab:supp_recon_quality_en}
\begin{tabular*}{\linewidth}{@{\extracolsep{\fill}}llrrrr@{}}
\toprule
\multicolumn{1}{@{\extracolsep{\fill}}c}{\textbf{Calibration}} & \multicolumn{1}{c}{\textbf{Reconstructor}} & \multicolumn{1}{c}{\textbf{PSNR\,\ensuremath{\uparrow} (dB)}} & \multicolumn{1}{c}{\textbf{SSIM\,\ensuremath{\uparrow}}} & \multicolumn{1}{c}{\textbf{LPIPS\,\ensuremath{\downarrow}}} & \multicolumn{1}{c@{}}{\textbf{Images}} \\
\midrule
TFP & TFP~\cite{zhu2019retina} & 42.45 & 0.982 & 0.006 & 288 \\
TFP & BSF~\cite{zhao2024bsf} & 43.26 & 0.982 & 0.030 & 288 \\
TFP & TFI~\cite{zhu2019retina} & 39.54 & 0.982 & 0.011 & 288 \\
TFP & Spk2ImgNet~\cite{zhao2021spk2imgnet} & 45.35 & 0.991 & 0.013 & 288 \\
TFP & WGSE~\cite{zhang2023wgse} & 43.20 & 0.986 & 0.021 & 288 \\
BSF & TFP & 43.53 & 0.985 & 0.005 & 288 \\
BSF & BSF & 44.47 & 0.986 & 0.024 & 288 \\
BSF & TFI & 40.59 & 0.985 & 0.008 & 288 \\
BSF & Spk2ImgNet & 46.48 & 0.993 & 0.010 & 288 \\
BSF & WGSE & 44.24 & 0.989 & 0.017 & 288 \\
\bottomrule
\end{tabular*}
}

\end{minipage}\par
\medskip
\noindent\begin{minipage}{\linewidth}
{
\centering\footnotesize
\setlength{\tabcolsep}{0.8pt}
\captionof{table}{\textbf{Check extraction branches across multiple TFP windows.} Both batch normalization (BN) branches read the same TFP images. We use 31-frame windows with stride 31 and a fixed per-crop offset. Cal. gives the calibration domain. BN columns give bit ACC (\%). PSNR, SSIM and LPIPS use matched clean TFP images.}\label{tab:supp_tfp_multi_en}
\begin{tabular*}{\linewidth}{@{\extracolsep{\fill}}lrrrrrr@{}}
\toprule
\multicolumn{1}{@{\extracolsep{\fill}}c}{\textbf{Cal.}} & \multicolumn{1}{c}{\textbf{Windows}} & \multicolumn{1}{c}{\textbf{TFP BN\,\ensuremath{\uparrow}}} & \multicolumn{1}{c}{\textbf{BSF BN\,\ensuremath{\uparrow}}} & \multicolumn{1}{c}{\textbf{PSNR\,\ensuremath{\uparrow} (dB)}} & \multicolumn{1}{c}{\textbf{SSIM\,\ensuremath{\uparrow}}} & \multicolumn{1}{c@{}}{\textbf{LPIPS\,\ensuremath{\downarrow}}} \\
\midrule
TFP~\cite{zhu2019retina} & 3275 & 94.96 & 94.68 & 42.44 & 0.9823 & 0.0066\\
BSF~\cite{zhao2024bsf} & 3275 & 92.76 & 92.40 & 43.55 & 0.9857 & 0.0052\\
\bottomrule
\end{tabular*}
}

\end{minipage}\par

{
\setlength{\tabcolsep}{0.8pt}
\renewcommand{\arraystretch}{0.90}
\noindent\begin{minipage}{\linewidth}
\subsection{Noise-adapted checkpoints}
Table~\ref{tab:supp_noise_acc_en} shows that strong spatial transforms depress ACC more than the tested additive noise. Table~\ref{tab:supp_noise_quality_en} shows the largest pre-transform PSNR loss for crop adaptation. Table~\ref{tab:supp_decoder_details} shows that keeping all 31 input frames raises decoder cost from 1.61 to 1.76 GMAC relative to pool-1.

\centering\footnotesize
\captionof{table}{\textbf{Measure bit recovery as transformation strength changes.} \textcolor{blue!60!black}{\textbf{Numerical data for the left panels of main-paper Figure~\ref{fig:robustness_results}.}} Bit accuracy for the noise-adapted models at all 48 evaluated transformation levels. Reconstructors include TFP~\cite{zhu2019retina} and BSF~\cite{zhao2024bsf}. The level denotes Gaussian noise standard deviation, salt-and-pepper corruption probability, JPEG quality factor, blur standard deviation in pixels, resize side-length ratio, crop area ratio, additive brightness offset, or contrast gain about the mean, respectively. Correct/bits gives the numerator and denominator of bit ACC.}\label{tab:supp_noise_acc_en}
\begin{tabular*}{\linewidth}{@{\extracolsep{\fill}}llrrrr@{}}
\toprule
\multicolumn{1}{@{\extracolsep{\fill}}c}{\textbf{Attack}} & \multicolumn{1}{c}{\textbf{Level}} & \multicolumn{1}{c}{\textbf{TFP~\cite{zhu2019retina} correct/bits\,\ensuremath{\uparrow}}} & \multicolumn{1}{c}{\textbf{TFP ACC\,\ensuremath{\uparrow} (\%)}} & \multicolumn{1}{c}{\textbf{BSF~\cite{zhao2024bsf} correct/bits\,\ensuremath{\uparrow}}} & \multicolumn{1}{c@{}}{\textbf{BSF ACC\,\ensuremath{\uparrow} (\%)}} \\
\midrule
Gauss. noise & 0.005 & 98032/98250 & 99.78 & 8549/8640 & 98.95 \\
Gauss. noise & 0.01 & 98006/98250 & 99.75 & 8556/8640 & 99.03 \\
Gauss. noise & 0.02 & 97944/98250 & 99.69 & 8505/8640 & 98.44 \\
Gauss. noise & 0.03 & 97809/98250 & 99.55 & 8445/8640 & 97.74 \\
Gauss. noise & 0.04 & 97572/98250 & 99.31 & 8288/8640 & 95.93 \\
Gauss. noise & 0.05 & 97224/98250 & 98.96 & 8140/8640 & 94.21 \\
Salt \& pepper & 0.005 & 97693/98250 & 99.43 & 8558/8640 & 99.05 \\
Salt \& pepper & 0.01 & 97659/98250 & 99.40 & 8543/8640 & 98.88 \\
Salt \& pepper & 0.02 & 97566/98250 & 99.30 & 8490/8640 & 98.26 \\
Salt \& pepper & 0.03 & 97451/98250 & 99.19 & 8445/8640 & 97.74 \\
Salt \& pepper & 0.04 & 97298/98250 & 99.03 & 8386/8640 & 97.06 \\
Salt \& pepper & 0.05 & 97083/98250 & 98.81 & 8316/8640 & 96.25 \\
JPEG & 95 & 97842/98250 & 99.58 & 8511/8640 & 98.51 \\
JPEG & 90 & 97688/98250 & 99.43 & 8443/8640 & 97.72 \\
JPEG & 80 & 97185/98250 & 98.92 & 8245/8640 & 95.43 \\
JPEG & 70 & 96271/98250 & 97.99 & 8070/8640 & 93.40 \\
JPEG & 60 & 95299/98250 & 97.00 & 7803/8640 & 90.31 \\
JPEG & 50 & 94333/98250 & 96.01 & 7610/8640 & 88.08 \\
Gauss. blur & 0.25 & 94870/98250 & 96.56 & 8355/8640 & 96.70 \\
Gauss. blur & 0.5 & 95265/98250 & 96.96 & 8358/8640 & 96.74 \\
Gauss. blur & 0.75 & 94978/98250 & 96.67 & 8212/8640 & 95.05 \\
Gauss. blur & 1 & 92965/98250 & 94.62 & 7848/8640 & 90.83 \\
Gauss. blur & 1.25 & 88293/98250 & 89.87 & 7344/8640 & 85.00 \\
Gauss. blur & 1.5 & 81483/98250 & 82.93 & 6799/8640 & 78.69 \\
\bottomrule
\end{tabular*}
\end{minipage}\par\smallskip
\noindent\begin{minipage}{\linewidth}
\centering\footnotesize
\textbf{Table~\ref{tab:supp_noise_acc_en} (continued)}\par\smallskip
\begin{tabular*}{\linewidth}{@{\extracolsep{\fill}}llrrrr@{}}
\toprule
\multicolumn{1}{@{\extracolsep{\fill}}c}{\textbf{Attack}} & \multicolumn{1}{c}{\textbf{Level}} & \multicolumn{1}{c}{\textbf{TFP~\cite{zhu2019retina} correct/bits\,\ensuremath{\uparrow}}} & \multicolumn{1}{c}{\textbf{TFP ACC\,\ensuremath{\uparrow} (\%)}} & \multicolumn{1}{c}{\textbf{BSF~\cite{zhao2024bsf} correct/bits\,\ensuremath{\uparrow}}} & \multicolumn{1}{c@{}}{\textbf{BSF ACC\,\ensuremath{\uparrow} (\%)}} \\
\midrule
Resize & 0.875 & 93106/98250 & 94.76 & 8123/8640 & 94.02 \\
Resize & 0.75 & 93372/98250 & 95.04 & 8031/8640 & 92.95 \\
Resize & 0.625 & 91279/98250 & 92.90 & 7816/8640 & 90.46 \\
Resize & 0.5 & 88685/98250 & 90.26 & 7402/8640 & 85.67 \\
Resize & 0.375 & 80512/98250 & 81.95 & 6620/8640 & 76.62 \\
Resize & 0.25 & 74457/98250 & 75.78 & 6118/8640 & 70.81 \\
CropResize & 0.95 & 91176/98250 & 92.80 & 8091/8640 & 93.65 \\
CropResize & 0.9 & 92721/98250 & 94.37 & 8192/8640 & 94.81 \\
CropResize & 0.8 & 83693/98250 & 85.18 & 7349/8640 & 85.06 \\
CropResize & 0.7 & 76387/98250 & 77.75 & 6712/8640 & 77.69 \\
CropResize & 0.6 & 66736/98250 & 67.92 & 5816/8640 & 67.31 \\
CropResize & 0.5 & 60965/98250 & 62.05 & 5286/8640 & 61.18 \\
Brightness & -0.1 & 86255/98250 & 87.79 & 7425/8640 & 85.94 \\
Brightness & -0.05 & 88186/98250 & 89.76 & 7670/8640 & 88.77 \\
Brightness & -0.02 & 88652/98250 & 90.23 & 7729/8640 & 89.46 \\
Brightness & 0.02 & 88325/98250 & 89.90 & 7716/8640 & 89.31 \\
Brightness & 0.05 & 88025/98250 & 89.59 & 7670/8640 & 88.77 \\
Brightness & 0.1 & 87233/98250 & 88.79 & 7559/8640 & 87.49 \\
Contrast & 0.5 & 96379/98250 & 98.10 & 8418/8640 & 97.43 \\
Contrast & 0.75 & 96470/98250 & 98.19 & 8438/8640 & 97.66 \\
Contrast & 0.9 & 96498/98250 & 98.22 & 8449/8640 & 97.79 \\
Contrast & 1.1 & 96376/98250 & 98.09 & 8436/8640 & 97.64 \\
Contrast & 1.25 & 95991/98250 & 97.70 & 8381/8640 & 97.00 \\
Contrast & 1.5 & 94967/98250 & 96.66 & 8234/8640 & 95.30 \\
\bottomrule
\end{tabular*}
\end{minipage}
}

\par\medskip
\noindent\begin{minipage}{\linewidth}
{
\centering\footnotesize
\setlength{\tabcolsep}{1.1pt}
\captionof{table}{\textbf{Measure how noise adaptation affects reconstruction fidelity.} Quality metrics compare paired clean and marked TFP~\cite{zhu2019retina} and BSF~\cite{zhao2024bsf} reconstructions before image transformations. $\Delta$PSNR is the adapted model's PSNR minus the original SafeSpike model's PSNR, in dB. SSIM measures structural similarity, and LPIPS measures learned perceptual distance.}\label{tab:supp_noise_quality_en}
\begin{tabular*}{\linewidth}{@{\extracolsep{\fill}}llrrrr@{}}
\toprule
\multicolumn{1}{@{\extracolsep{\fill}}c}{\textbf{Transform}} & \multicolumn{1}{c}{\textbf{Domain}} & \multicolumn{1}{c}{\textbf{PSNR\,\ensuremath{\uparrow} (dB)}} & \multicolumn{1}{c}{\textbf{SSIM\,\ensuremath{\uparrow}}} & \multicolumn{1}{c}{\textbf{LPIPS\,\ensuremath{\downarrow}}} & \multicolumn{1}{c@{}}{\textbf{$\Delta$PSNR\,\ensuremath{\uparrow} (dB)}} \\
\midrule
GaussianNoise & TFP~\cite{zhu2019retina} & 35.63 & 0.9368 & 0.0293 & -6.81\\
GaussianNoise & BSF~\cite{zhao2024bsf} & 36.87 & 0.9407 & 0.0904 & -7.60\\
SaltPepper & TFP & 37.79 & 0.9532 & 0.0184 & -4.65\\
SaltPepper & BSF & 39.31 & 0.9597 & 0.0657 & -5.15\\
JPEG & TFP & 36.73 & 0.9504 & 0.0319 & -5.70\\
JPEG & BSF & 38.21 & 0.9552 & 0.0768 & -6.26\\
GaussianBlur & TFP & 39.51 & 0.9695 & 0.0261 & -2.92\\
GaussianBlur & BSF & 40.33 & 0.9697 & 0.0677 & -4.13\\
Resize & TFP & 38.38 & 0.9612 & 0.0392 & -4.06\\
Resize & BSF & 39.54 & 0.9637 & 0.0695 & -4.93\\
CropResize & TFP & 23.71 & 0.7117 & 0.3297 & -18.73\\
CropResize & BSF & 23.36 & 0.6892 & 0.3843 & -21.11\\
Brightness & TFP & 43.54 & 0.9853 & 0.0086 & +1.10\\
Brightness & BSF & 45.05 & 0.9862 & 0.0288 & +0.58\\
Contrast & TFP & 40.89 & 0.9762 & 0.0086 & -1.55\\
Contrast & BSF & 42.92 & 0.9819 & 0.0338 & -1.55\\
\bottomrule
\end{tabular*}
}

\end{minipage}\par
\medskip
\noindent\begin{minipage}{\suppcolumnwidth}
{
\centering
\small
\captionof{table}{\textbf{Compare the computational cost of decoder inputs.} SafeSpike retains all 31 ordered spike frames as input channels. pool-16 pools the same window into 16 channels, and pool-1 averages the window into one channel. Parameters counts the decoder's learned scalar parameters. GMAC counts billions of multiply--accumulate operations in the convolutional and linear layers for one $128\times128$ input.}
\label{tab:supp_decoder_details}
\begin{tabular*}{\linewidth}{@{\extracolsep{\fill}}lrr@{}}
\hline
\multicolumn{1}{@{\extracolsep{\fill}}c}{\textbf{Strategy}} & \multicolumn{1}{c}{\textbf{Parameters\,\ensuremath{\downarrow}}} & \multicolumn{1}{c@{}}{\textbf{GMAC\,\ensuremath{\downarrow}}} \\
\hline
pool-16 & 2,813,647 & 1.69\\
pool-1 & 2,809,327 & 1.61\\
\supphighlightrow SafeSpike (Ours) & 2,817,967 & 1.76\\
\hline
\end{tabular*}
}

\end{minipage}\par

\twocolumn

\end{document}